\documentclass{article}
\usepackage[T1]{fontenc}
\usepackage{graphicx}
\usepackage{amsmath,amssymb}
\usepackage{booktabs}
\usepackage{multirow}
\usepackage{array}
\usepackage{xcolor}
\usepackage{colortbl}
\usepackage{enumitem}
\usepackage{tikz}
\usetikzlibrary{positioning,calc}
\usepackage{subcaption}
\usepackage{wrapfig}
\usepackage{float}
\usepackage[most]{tcolorbox}
\usepackage{url}
\usepackage{hyperref}
\usepackage[preprint]{icml2027}
\makeatletter\renewcommand{\ICML@preprint}{\textit{Preprint.}}\makeatother
\newcommand{\method}{ToDA}

\newcommand{\ours}{\method{} (Ours)}
\newcommand{\glot}{GLOT}
\newcommand{\adapool}{AdaPool}
\newcommand{\lmmean}{Layer mix + mean}
\newcommand{\lmada}{Layer mix + \adapool{}}
\newcommand{\lmglot}{Non-adaptive \method{}}
\newcommand{\sstagg}{SST-2 paragraphs}

\newcommand{\tablegroup}[2]{\rowcolor{gray!12}\multicolumn{#1}{l}{\textsc{#2}}\\}
\newcommand{\tablemethod}[1]{\hspace{0.6em}#1}
\definecolor{exampleblue}{HTML}{173F5F}
\definecolor{exampleinput}{HTML}{EFF5FA}
\definecolor{exampleanswer}{HTML}{E7F3EF}
\definecolor{examplepositive}{HTML}{17613A}
\definecolor{examplenegative}{HTML}{A32632}
\definecolor{exampleneutral}{HTML}{59636E}
\definecolor{todablue}{HTML}{2FA39A}
\definecolor{todapink}{HTML}{E07A9B}
\definecolor{todafrozen}{HTML}{D9A62E}
\definecolor{questionbox}{HTML}{2FA39A}

\icmltitlerunning{Token-Depth Aggregation: Reading Task Information from Intermediate Layers}

\begin{document}
\twocolumn[
\icmltitle{Token-Depth Aggregation: Reading Task Information from the\\Intermediate Layers of Frozen Language Models}
\begin{icmlauthorlist}
\icmlauthor{Yosef Yehoshua}{ru}
\icmlauthor{Moshe Eliasof}{bgu}
\end{icmlauthorlist}
\icmlaffiliation{ru}{Reichman University, Israel}
\icmlaffiliation{bgu}{Faculty of Computer and Information Science, Ben-Gurion University of the Negev, Israel}
\icmlcorrespondingauthor{Yosef Yehoshua}{yosef.yehoshua@post.runi.ac.il}
\vskip 0.3in
]
\printAffiliationsAndNotice{}

\begin{abstract}
Aggregation modules combine the token representations of a frozen language model into one text vector, typically from its final layer. However, when a label is built from local information that is composed and aggregated across a text, this information is often accessible at intermediate layers but not at the final one. We propose Token-Depth Aggregation (\method{}), in which each token attends over its own representations at all layers before a token graph relates the tokens. Across six frozen backbones, final-layer methods can remain close to chance level on our composition and aggregation tasks, whereas \method{} is above every baseline trained on all backbones in all 18 controlled settings and the highest in all twelve natural-text settings.
These results suggest that where an aggregation method reads in depth is a central design choice.
\end{abstract}

\section{Introduction}\label{sec:intro}
Frozen language models (LMs) are commonly used as text encoders. A small trainable module aggregates the contextual token representations of a transformer \citep{vaswani2017attention} into one vector, which is then passed to a classifier or used for retrieval and semantic similarity \citep{conneau2017infersent,reimers2019sbert,kashyap2024survey}. Existing aggregation methods average or max-pool the tokens, read a special token such as [CLS] \citep{devlin2019bert}, learn attention weights over tokens \citep{brothers2025adapool}, or relate the tokens through a graph before readout \citep{mantri2026glot}. These methods typically read the final layer of the LM, and in text they are commonly evaluated on benchmarks such as GLUE \citep{wang2018glue} and MTEB \citep{muennighoff2023mteb}, where each label is assigned to a whole text or a pair of texts.

Many uses of a text representation ask for more. The answer may depend on \emph{composing} local meaning, as when a negator reverses an opinion or two family relations combine into a third, and on \emph{aggregating} local judgments across a text, as when one predicts the majority opinion about a business among reviews of several, or counts how many reviews are positive. Layerwise studies show that different linguistic properties are most accessible at different depths of an LM \citep{tenney2019pipeline,jawahar2019bert,liu2019linguistic}, and we observe the same for composition: on a controlled task in which negators reverse the polarity of opinion units, a linear probe on an early layer of a LM can be considerably more accurate than on its final layer (Figure~\ref{fig:layers_probe}). A readout on one selected intermediate layer can recover this information (Appendix~\ref{app:h_layer}), but the informative layer differs between backbones and tasks and must be found by a search.

Previous works have taken important steps toward using several layers and the interactions between tokens. ELMo learns a scalar mixture of layers \citep{peters2018elmo}, SBERT-WK combines the representations of each word across the layers of BERT \citep{wang2020sbertwk}, GLOT relates tokens through a similarity graph before readout \citep{mantri2026glot}, and HistoGraph reads the layer history of graph neural network activations \citep{galron2026histograph}. Nonetheless, the\ learned layer mixtures are shared by all tokens, the token graphs are built from a single layer, and the evaluations focus on labels that reflect the overall content of a sentence. It is therefore not yet known how aggregation methods behave when the label requires composition and aggregation, and whether different tokens benefit from different depths.

\noindent\begin{minipage}{\linewidth}
We therefore ask:
\begin{tcolorbox}[colback=questionbox!6,colframe=questionbox!80,boxrule=0.7pt,arc=2pt,left=4pt,right=4pt,top=2pt,bottom=2pt]
\centering\emph{When a label is built from local information that is composed and aggregated, how should the representations of a frozen language model be combined across depth and across tokens?}
\end{tcolorbox}
\end{minipage}

\begin{figure*}[t]
\centering
\resizebox{\linewidth}{!}{%
\begin{tikzpicture}[
    >=stealth, x=1cm, y=1cm,
    font=\scriptsize,
    panel/.style={rounded corners=4pt, fill=black!2.5, draw=black!12},
    ptitle/.style={font=\small\bfseries, anchor=west},
    fcell/.style={rectangle, rounded corners=1pt, minimum width=0.42cm, minimum height=0.30cm,
                  fill=todafrozen!25, draw=todafrozen!80, inner sep=0pt},
    tcell/.style={rectangle, rounded corners=1pt, minimum width=0.42cm, minimum height=0.30cm,
                  fill=todablue!14, draw=todablue!70, inner sep=0pt},
    bar/.style={fill=todablue!75, draw=none},
    node/.style={circle, minimum size=0.46cm, inner sep=0pt, fill=todablue!14, draw=todablue!80, semithick},
    hnode/.style={node, fill=todablue!45},
    edge/.style={draw=todapink!80, semithick},
    arr/.style={->, semithick, black!70},
    word/.style={font=\scriptsize\itshape, text=black!70, inner sep=1pt},
]
\fill[panel] (-0.82,-0.80) rectangle (3.32,3.12);
\node[ptitle] at (-0.72,2.86) {(a) Frozen LM};
\foreach \y/\l in {0/0, 0.5/1, 1.5/L\!-\!1, 2.0/L} {
  \fill[todafrozen!8, rounded corners=1.5pt] (0.1,\y-0.21) rectangle (3.1,\y+0.21);
  \node[anchor=east, text=black!65] at (0.08,\y) {$\l$};
}
\node[text=black!55] at (-0.12,1.03) {$\vdots$};
\foreach \i/\w in {1/thanks, 2/for, 3/the, 4/fish} {
  \pgfmathsetmacro{\x}{0.75*\i-0.05}
  \foreach \y in {0, 0.5, 1.5, 2.0} { \node[fcell] at (\x,\y) {}; }
  \node[text=black!55] at (\x,1.03) {$\vdots$};
  \node[font=\scriptsize\itshape, text=black!75] at (\x,-0.48) {\w};
  \draw[->, black!35] (\x,-0.37) -- (\x,-0.25);
}
\draw[todablue, thick, rounded corners=2pt] (2.69,-0.20) rectangle (3.21,2.22);
\node[font=\scriptsize, text=todablue] at (2.95,2.46) {$\mathbf h_{t,\ell}$};

\fill[panel] (3.50,-0.80) rectangle (8.47,3.12);
\node[ptitle] at (3.60,2.86) {(b) Adaptive layer aggregation};
\draw[arr, todablue] (3.21,1.0) -- (4.18,1.0);
\foreach \y in {0, 0.5, 1.5} { \node[tcell] (c\y) at (4.45,\y) {}; }
\node[tcell, fill=todablue!45, draw=todablue, thick] (cL) at (4.45,2.0) {};
\node[text=todablue!80] at (4.45,1.03) {$\vdots$};
\node[font=\scriptsize, text=todablue] at (3.93,0.25) {$\mathbf c_{t,\ell}$};
\node[circle, draw=todablue, fill=white, inner sep=1pt, font=\scriptsize] (q) at (5.3,2.36) {$\mathbf q$};
\draw[arr, todablue, thick] (cL.north) |- (q.west);
\draw[todablue, thick] (q.south) -- (5.3,0);
\foreach \y in {0, 0.5, 1.5, 2.0} {
  \draw[todablue!60, densely dotted, semithick] (4.68,\y) -- (5.3,\y);
  \fill[todablue] (5.3,\y) circle (1.3pt);
  \draw[->, todablue!70] (5.3,\y) -- (5.6,\y);
}
\foreach \y/\a in {0/0.18, 0.5/0.95, 1.5/0.62, 2.0/0.30} {
  \fill[todablue!12] (5.62,\y-0.13) rectangle (6.62,\y+0.13);
  \fill[bar] (5.62,\y-0.13) rectangle (5.62+\a*0.95,\y+0.13);
}
\node[text=todablue!80] at (6.1,1.03) {$\vdots$};
\node[font=\scriptsize, text=todablue] at (6.12,2.40) {$\alpha_{t,\ell}$};
\node[circle, draw=todablue, fill=white, inner sep=0.5pt, font=\small] (sum) at (6.98,1.0) {$\Sigma$};
\foreach \y in {0, 0.5, 1.5, 2.0} { \draw[todablue!60] (6.64,\y) -- (sum); }
\foreach \i in {0,...,3} {
  \fill[todablue!14, draw=todablue!60, rounded corners=0.6pt] (7.42+0.17*\i,0.45) rectangle ++(0.13,1.1);
}
\fill[todablue!45, draw=todablue, thick, rounded corners=0.6pt] (8.1,0.45) rectangle ++(0.13,1.1);
\node[font=\scriptsize, text=todablue] at (8.17,1.72) {$\mathbf g_t$};
\node[font=\scriptsize, text=todablue] at (7.82,0.22) {$G$};
\draw[arr, todablue] (sum) -- (7.38,1.0);

\fill[panel] (8.67,-0.80) rectangle (13.90,3.12);
\node[ptitle] at (8.77,2.86) {(c) Relational token aggregation};
\draw[arr, todablue] (8.27,1.0) -- (9.05,1.0);
\node[node,  label={[word]left:thanks}] (n1) at (10.0,1.60) {};
\node[node,  label={[word]above:for}]   (n2) at (10.75,2.05) {};
\node[node,  label={[word]below:the}]   (n3) at (10.35,0.40) {};
\node[hnode, label={[word]above:fish}]  (n5) at (11.45,1.30) {};
\foreach \a/\b in {n1/n2, n1/n5, n2/n5, n3/n5} { \draw[edge] (\a) -- (\b); }
\node[rectangle, rounded corners=2pt, fill=todablue!14, draw=todablue!80, align=center,
      minimum height=0.75cm, font=\scriptsize] (ro) at (12.62,1.2) {readout};
\draw[->, todablue!50] (n5) -- ($(ro.west)+(0,0.12)$);
\draw[->, todablue!50] (n3) -- ($(ro.west)+(0,-0.16)$);
\node[font=\small, text=todablue] (z) at (13.55,1.2) {$\mathbf z$};
\draw[arr, todablue] (ro) -- (z);
\end{tikzpicture}}
\caption{\textbf{\method{} combines each token's representations across depth, then aggregates across tokens.}
(a) A frozen language model (yellow) produces a representation $\mathbf h_{t,\ell}$ of each token $t$ at every
accessed layer $\ell\in\mathcal S$. (b) The representations are normalized and compressed to $\mathbf c_{t,\ell}$;
the final-layer state of the token gives the query $\mathbf q$, every layer gives a key, and the resulting
token-specific weights $\alpha_{t,\ell}$ combine the layers into the fused vector $\mathbf g_t$, one column of
$G$. (c) The fused vectors are the nodes of a token graph whose edges (pink) connect similar tokens; a graph
neural network updates the tokens and an attention readout combines them into the text vector $\mathbf z$,
which is passed to the task head. Trainable components are shown in turquoise; weights and edges are
illustrative.}
\label{fig:arch}
\end{figure*}
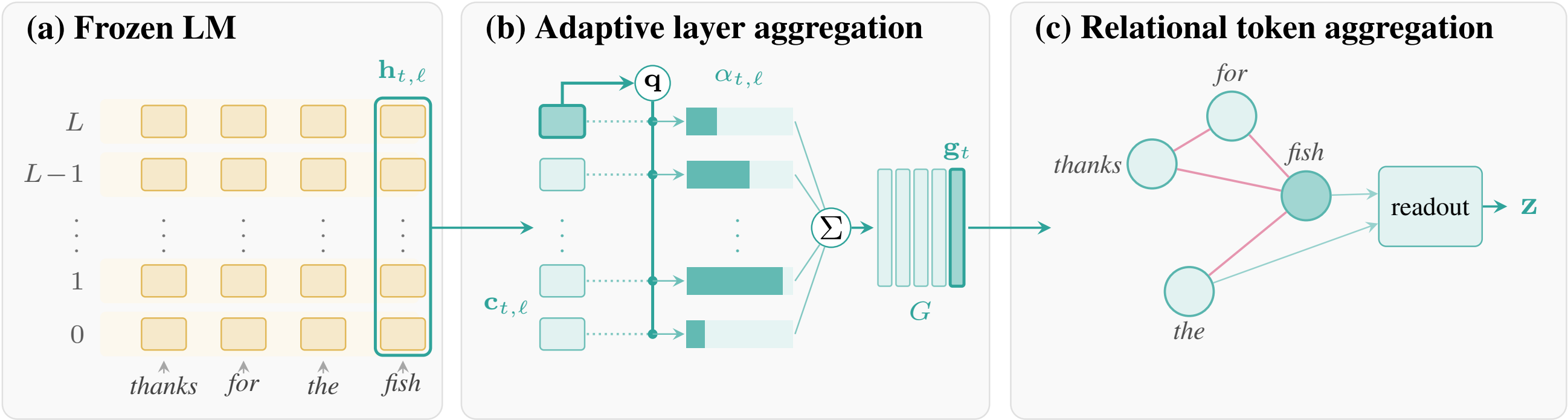

\clearpage
\textbf{Our approach.} We seek an aggregation method that reads the depth at which the task information is accessible, without selecting a layer in advance. Intuitively, if the aggregation can draw on every layer, then a negated opinion can be read after the negation is composed, a review can be tied to the business named before it, and the relations between tokens can be formed from these features instead of the final layer alone. Guided by this, we introduce \textbf{\method{}} (\textbf{To}ken-\textbf{D}epth \textbf{A}ggregation, Figure~\ref{fig:arch}). For each token, \method{} uses its final-layer representation as a query over its own representations at all accessed layers, and combines them with token-specific weights into one fused vector, so that tokens with different roles, such as business names and opinion words, may draw on different depths. The fused vectors then become the nodes of a token graph, a graph neural network relates them, and an attention readout aggregates them into the text vector. To evaluate this design, we build a suite of composition and aggregation tasks from controlled text and from existing datasets. Their labels are built from local judgments, and global cues, such as the overall sentiment of a text or its length, are balanced so that they do not reveal the answer. The suite contains query-free and query-conditioned tasks (Section~\ref{sec:tasks}); general-purpose embeddings are evaluated separately on MTEB.

\textbf{Our main contributions are as follows:}
\begin{itemize}[leftmargin=2em,itemsep=2pt,topsep=2pt]
\item We show that, when a label is built from local judgments that are composed and aggregated, the information it requires is accessible at intermediate layers of a frozen LM, while final-layer methods can remain close to chance level. We introduce seven such tasks, from controlled composed polarity to target-specific reviews, aspect majority, multi-hop kinship and review counting (Section~\ref{sec:tasks}).
\item We introduce \method{}, which combines the representations of each token across depth with token-specific attention before relational aggregation over a token graph, with a number of trainable parameters that does not grow with the number of accessed layers (Section~\ref{sec:method}).
\item We conduct an extensive empirical study with six frozen encoder and decoder backbones (Section~\ref{sec:experiments}). \method{} is above every baseline trained on every backbone in all settings of composed polarity and achieves the highest accuracy in all twelve natural-text settings, without the search over layers that a readout on a single layer requires. On target-specific reviews, access to all layers gives the largest gain, and token-specific weights and the token graph each add a further improvement on the three larger decoders.\ Importantly, the same design carries over to standard benchmarks, where \method{} achieves the highest average GLUE and IMDB score on five of six backbones and improves retrieval and semantic similarity on MTEB over mean aggregation on every evaluated backbone.
\end{itemize}

\section{Related Work}\label{sec:related}
\textbf{Text representations from frozen language models.} Sentence encoders read a special token, average the tokens, or learn attention weights over them \citep{devlin2019bert,reimers2019sbert,brothers2025adapool}, often with contrastive objectives \citep{gao2021simcse}. GLOT adds message passing over a similarity graph of the final-layer tokens before readout \citep{mantri2026glot}, and parameter-efficient methods instead adapt the backbone through low-rank updates, prompts or adapters \citep{hu2022lora,lester2021prompt,houlsby2019adapters}. These methods are evaluated mainly on GLUE, IMDB and MTEB \citep{wang2018glue,maas2011imdb,muennighoff2023mteb}. In this work, the backbone stays frozen, and we study how its representations should be combined when the label is composed and aggregated from local information.

\textbf{Reading several layers.} Probing studies find that different linguistic properties are most accessible at different depths \citep{tenney2019pipeline,jawahar2019bert,liu2019linguistic}. ELMo learns a scalar mixture of layers \citep{peters2018elmo}, SBERT-WK combines each word's representations across BERT layers without training \citep{wang2020sbertwk}, jumping knowledge combines the layers of a graph neural network \citep{xu2018jk}, and HistoGraph attends over the layer history of node activations with weights shared across nodes \citep{galron2026histograph}. Previous works share the\ learned layer weights among tokens, while in this work each token computes its own weights, and the fused tokens then determine the token graph.

\textbf{Dynamic layer aggregation.} Inside networks that are trained end to end, \citet{dou2018exploiting} aggregate the layers of a neural machine translation model with learned functions and with attention over several layers, and \citet{dou2019dynamic} make the aggregation depend on the hidden states through routing-by-agreement. DenseFormer \citep{pagliardini2024denseformer} adds learned, static weighted averages of the earlier layers after each block, and Hyper-Connections \citep{zhu2025hyperconnections} learn the strength of the connections across depth, with an input-dependent variant. MUDDFormer \citep{xiao2025muddformer} generates the cross-layer weights from the hidden state at each position, which resembles the first stage of \method{}. In all of these works the cross-layer connections are part of the network and are trained with all of its parameters; none of them is applied to a frozen model. For frozen LMs, \citet{skean2025layer} show that intermediate layers often give better embeddings than the final layer, and SBERT-WK \citep{wang2020sbertwk} computes word-dependent layer weights from a fixed geometric rule, without training. The contribution of this work is the learned, token-specific depth attention over a frozen LM and its integration with the token graph, next to the task suite and the controls that measure what each part adds.

\textbf{Composition and aggregation in text.} Sentiment composition under negation is a classical test of compositional models \citep{socher2013recursive}, MAMS pairs sentences with several aspects of different polarities \citep{jiang2019mams}, and CLUTRR requires chaining kinship relations \citep{sinha2019clutrr}. These datasets are typically used to evaluate fine-tuned or prompted models. In contrast, we use them, together with constructed labels over Yelp reviews and SST-2 sentences, to evaluate how the representations of a frozen LM are aggregated into one vector.

\section{Method}\label{sec:method}
A text representation for composition and aggregation can benefit from letting each token use the depth at which its own information is most accessible, and from letting the tokens interact through these fused features before they are combined. \method{} provides both in two stages, illustrated in Figure~\ref{fig:arch}. First, each token attends over its own representations at all accessed layers, using its final-layer representation as the query. Second, the fused vectors form a graph, a graph neural network (GNN) propagates information between related tokens, and an attention readout combines them. We define the problem in Section~\ref{sec:setup_method} and describe the two stages in Section~\ref{sec:toda}.

\subsection{Problem Setup}\label{sec:setup_method}
Given a text $x$ with $T$ tokens, a frozen LM with $L$ layers produces a representation $\mathbf h_{t,\ell}\in\mathbb R^D$ of every token $t\in\{1,\ldots,T\}$ at every layer $\ell\in\{0,\ldots,L\}$, where $D$ is the hidden width; layer $0$ is the output of the embedding layer, before any transformer layer, and layers $1$ to $L$ are the outputs of the transformer layers. We access a set of layers $\mathcal S\subseteq\{1,\ldots,L\}$ of size $M=|\mathcal S|$ that includes the final layer $L$. An aggregation method $\Phi_\theta$ with trainable parameters $\theta$ maps these representations to one text vector,
\begin{equation}\label{eq:aggregation}
\mathbf z=\Phi_\theta\!\left(\{\mathbf h_{t,\ell}\}_{t=1,\ldots,T;\ \ell\in\mathcal S}\right),
\end{equation}
which is passed to a task-specific classifier or embedding projection. The LM stays frozen, and we train $\Phi_\theta$ together with the task-specific head. The existing aggregation methods that we compare in Section~\ref{sec:experiments} use $\mathcal S=\{L\}$.

\subsection{\method{}}\label{sec:toda}
\textbf{Adaptive layer aggregation.} Each token has a sequence of representations across depth, which we combine into one vector per token. Every accessed layer is first compressed by a LayerNorm (LN) and a projection $W_{\downarrow}\in\mathbb R^{r\times D}$, both shared by all layers, $\mathbf c_{t,\ell}=W_{\downarrow}\mathrm{LN}(\mathbf h_{t,\ell})\in\mathbb R^{r}$, where $r< D$ is the latent width. For each of $H$ attention heads, indexed by $h$, the query comes from the final layer and every accessed layer supplies a key, $\mathbf q^{(h)}_t=W^{(h)}_Q(\mathbf c_{t,L}+\mathbf p_L)$ and $\mathbf k^{(h)}_{t,\ell}=W^{(h)}_K(\mathbf c_{t,\ell}+\mathbf p_\ell)$, with $W^{(h)}_Q,W^{(h)}_K\in\mathbb R^{d_k\times r}$ for a query and key width $d_k$. Here $\mathbf p_\ell\in\mathbb R^{r}$ is a fixed sinusoidal encoding \citep{vaswani2017attention} of the position of layer $\ell$ among the accessed layers, so that each key also carries the depth of its layer. The value $\mathbf v^{(h)}_{t,\ell}\in\mathbb R^{r/H}$ is the $h$-th of $H$ equal slices of $\mathbf c_{t,\ell}$, without the encoding. The scores, the layer weights and the output of head $h$ are
\begin{equation}\label{eq:attn}
\begin{gathered}
\gamma^{(h)}_{t,\ell}=\frac{\mathbf q^{(h)\top}_t\mathbf k^{(h)}_{t,\ell}}{\sqrt{d_k}},\\
\boldsymbol\alpha^{(h)}_{t}=\mathcal N\big(\boldsymbol\gamma^{(h)}_{t};\tau_s\big)\in\mathbb R^{M},\\
\mathbf o^{(h)}_t=\sum_{\ell\in\mathcal S}\alpha^{(h)}_{t,\ell}\,\mathbf v^{(h)}_{t,\ell},
\end{gathered}
\end{equation}
where $\boldsymbol\gamma^{(h)}_t\in\mathbb R^M$ collects the scores of token $t$ over the accessed layers and $\mathcal N$ normalizes them into weights with a learned temperature $\tau_s>0$. We used $\mathcal N(\boldsymbol\gamma;\tau_s)=\mathrm{softmax}(\boldsymbol\gamma/\tau_s)$, additional details are given in Appendix~\ref{app:implementation}). The query therefore determines how much each layer contributes, and the values supply the features that are combined. The head outputs are concatenated ($\|$) and projected back to width $D$, giving $\tilde{\mathbf g}_t=W_{\uparrow}[\mathbf o_t^{(1)}\|\cdots\|\mathbf o_t^{(H)}]\in\mathbb R^D$ with $W_{\uparrow}\in\mathbb R^{D\times r}$. An optional residual gate additionally mixes in the weighted uncompressed representations $\mathbf b_t=\sum_{\ell\in\mathcal S}\bar\alpha_{t,\ell}\mathbf h_{t,\ell}$, where $\bar\alpha_{t,\ell}=\frac1H\sum_{h}\alpha^{(h)}_{t,\ell}$:
\begin{equation}\label{eq:gate}
\begin{gathered}
\mathbf g_t=\boldsymbol\sigma_t\odot\tilde{\mathbf g}_t+(\mathbf 1-\boldsymbol\sigma_t)\odot\mathbf b_t,\\
\boldsymbol\sigma_t=\mathrm{sigmoid}\big(W_g\tilde{\mathbf g}_t\big),
\end{gathered}
\end{equation}
with $W_g\in\mathbb R^{D\times D}$, $\odot$ the elementwise product and $\mathbf 1$ the all-ones vector; without the gate, $\mathbf g_t=\tilde{\mathbf g}_t$. Bias terms are omitted for brevity. Because each query is computed from the token's own final-layer representation, the weights $\alpha^{(h)}_{t,\ell}$ can vary from token to token and from input to input. In contrast, the layer-mix baselines in Section~\ref{sec:experiments} combine the layers with weights shared by all tokens and inputs.

\textbf{Relational token aggregation.} The fused vectors form the matrix $G=[\mathbf g_1,\ldots,\mathbf g_T]$, whose columns are the node features of a token graph. Its adjacency matrix $A(G)\in\{0,1\}^{T\times T}$ connects tokens $i\neq j$ whenever the cosine similarity of their edge features exceeds a threshold $\tau$. The edge features, of width $d_e$, are either the fused vectors themselves ($d_e=D$) or a fixed random Gaussian projection of them ($d_e=64$) \citep{johnson1984jl}, which is used only to build the edges. A graph attention network \citep{velickovic2018gat} with $J$ layers and jumping knowledge \citep{xu2018jk} updates the tokens, and a learned attention readout combines them into the text vector:
\begin{equation}\label{eq:readout}
\mathbf z=\mathrm{Readout}\!\left(\mathrm{GNN}\big(G,A(G)\big)\right).
\end{equation}
The readout computes $\mathbf z=\sum_{t=1}^{T}\beta_t\,\hat{\mathbf g}_t$, where $\hat{\mathbf g}_t$ is the output of the GNN for token $t$ and $\beta_t\propto\exp\big(\mathbf w_\beta^\top\tanh(W_\beta\hat{\mathbf g}_t)\big)$ with learned parameters $W_\beta$ and $\mathbf w_\beta$; the sigmoid variant uses $\beta_t=\mathrm{sigmoid}\big(\mathbf w_\beta^\top\tanh(W_\beta\hat{\mathbf g}_t)\big)$ without normalization. Because the edges are computed from the fused vectors, these vectors determine both the token features and the relations between tokens, so the depth that each token draws on also shapes the graph: two tokens can be connected in the fused space even when their final-layer representations are not similar.

\textbf{Computational complexity.} At fixed $D$, $r$, $H$ and $d_k$, the number of trainable parameters of \method{} does not grow with the number of accessed layers $M$, because the compression, query, key and output projections are shared across layers. The computation grows linearly with $M$: the compression costs $O(TMDr)$, the keys cost $O(TMHd_kr)$, the representations of the accessed layers occupy $O(TMD)$ memory, and the gate adds $O(TMD+TD^2)$. Building the token graph costs $O(T^2d_e)$, as for the token-graph baselines. Appendix~\ref{app:results} reports the parameter counts of every method (Table~\ref{tab:app_params}).

\section{Composition and Aggregation Tasks}\label{sec:tasks}
To study the question in Section~\ref{sec:intro}, we build tasks in which the label is determined by local judgments that are first formed and then combined. We construct them from controlled text and from existing datasets and summarize them in Table~\ref{tab:tasks}; Appendix~\ref{app:tasks} gives each construction with a worked example.

\textbf{Labels built from local judgments.} Most of the tasks combine $N$ text units, each with a polarity $s_i\in\{-1,0,+1\}$ and relevance $\rho_i\in\{0,1\}$, into the binary label
\begin{equation}\label{eq:aggregation_label}
y=\mathbf 1\!\left[\textstyle\sum_{i=1}^{N} \rho_i\,s_i>0\right],
\end{equation}
where inputs with a zero sum are excluded. In \emph{composed polarity}, each unit is a sentiment word that may be preceded by a negator, so $s_i\in\{-1,+1\}$ is the polarity after negation and $\rho_i=1$. In \emph{target-specific reviews}, $2K$ Yelp reviews about two businesses, each preceded by the name of its business, are shuffled after a query naming one of them; $s_i\in\{-1,+1\}$ is the polarity of review $i$, and $\rho_i=1$ for the $K$ reviews of the queried business and $\rho_i=0$ otherwise. \emph{Aspect majority} sums the polarities of all annotated aspects in $K$ MAMS sentences, with $s_i=0$ for neutral aspects and $\rho_i=1$, and \emph{SST-2 paragraphs} take the majority over $K$ SST-2 sentences. Three tasks use other labels: \emph{review counting} predicts how many of at most $K$ reviews are positive, \emph{aspect sentiment} predicts the polarity of a queried aspect in a MAMS sentence, and \emph{kinship} predicts one of 18 relations between two people in a CLUTRR story by chaining two to four stated relations. The polarities and relevance indicators define $y$ and are not given to the model.

\textbf{Query-free and query-conditioned tasks.} The suite contains \emph{query-free} tasks, whose input consists only of the text units, and \emph{query-conditioned} tasks, whose input starts with a short query that names what to judge. On the latter, the text vector answers the stated query and is specific to it; reusable text embeddings are evaluated on MTEB (Section~\ref{sec:standard}).

\textbf{Global cues are balanced.} Each construction removes a shortcut that would otherwise reveal the label. In target-specific reviews, exactly $K$ reviews are positive and $K$ are negative, and the other business has the opposite majority, so the overall sentiment of the text is balanced and the answer depends on associating reviews with businesses. In composed polarity, each unit is negated with probability 0.5, so counting positive words does not give the majority. In review counting, the number of reviews varies, so the fraction of positive reviews does not determine the count.

\textbf{The proposed tasks leave a large gap for aggregation methods.} Before training any method, we check how much of each task the simplest aggregation already solves. We average the frozen token representations, fit a linear probe at every layer, and compare the most accurate layer with a reference accuracy that is known to be reachable: a classifier applied to each review separately, followed by the label rule, for the review tasks; the annotated polarities themselves (100\%) for aspect majority; and the fine-tuned BERT of \citet{jiang2019mams} for aspect sentiment. A small gap means that averaging already keeps what the label needs, so the task says little about aggregation. This holds for plain majority over Yelp reviews without a queried business, where the gap is at most 5.90 points on all six backbones and for every number of reviews, so we do not use this task. In contrast, the gap is 22.20 to 40.70 points on target-specific reviews and 14.40 to 31.02 points on the aspect tasks (Table~\ref{tab:app_probe} in Appendix~\ref{app:protocol}).

\begin{table*}[t]
\centering\small\setlength{\tabcolsep}{2.4pt}
\caption{\textbf{The composition and aggregation tasks.} $u$ and $K$ give the number of units in one input: opinion units, sentences, reviews per business for target-specific reviews, and the maximum number of reviews for counting. Query-free inputs contain only the text units, and query-conditioned inputs also contain a query that names what to judge, at the start by default.}
\label{tab:tasks}
\begin{tabular}{lllllll}
\toprule
Task & Operation & Input & Query & Label & Settings & App. \\
\midrule
\tablegroup{7}{Query-free}
Composed polarity & compose, aggregate & negated opinion units & none & majority & $u\in\{3,5,9\}$ & \ref{app:controlled} \\
SST-2 paragraphs & aggregate & SST-2 sentences & none & majority & $K\in\{3,5,9\}$ & \ref{app:sst2agg} \\
Aspect majority & aggregate & MAMS sentences & none & majority & $K\in\{1,3,5\}$ & \ref{app:mams} \\
Review counting & aggregate & Yelp reviews & none & positive count & $K\in\{5,9\}$ & \ref{app:count} \\
\midrule
\tablegroup{7}{Query-conditioned}
Target-specific reviews & select, aggregate & reviews, two businesses & business name & query majority & $K\in\{3,5,7\}$ & \ref{app:yelp} \\
Aspect sentiment & select & aspect, MAMS sentence & aspect term & 3 polarities & one sentence & \ref{app:mams} \\
Kinship & compose & CLUTRR story & two names & 18 relations & 2--4 hops & \ref{app:kinship} \\
\bottomrule
\end{tabular}
\end{table*}

\section{Experiments}\label{sec:experiments}
\method{} gives each token its own access to depth and then lets the fused tokens interact through a graph. The natural alternatives either keep the final layer or combine the layers with weights shared by all tokens. We compare these designs on the tasks of Section~\ref{sec:tasks}, add the components of \method{} one at a time, and finally evaluate \method{} on the standard benchmarks for text representations. Specifically, our experiments address the following questions:
\begin{enumerate}[leftmargin=*,itemsep=1pt,topsep=2pt,label=\textbf{(RQ\arabic*)}]
\item How do existing aggregation methods, natural multilayer baselines and \method{} compare when the label requires composition and aggregation?
\item How do the components of \method{} contribute to its accuracy, and how does it weight the layers?
\item How does \method{} perform on standard text classification and sentence-embedding benchmarks, and at what parameter cost?
\end{enumerate}

\subsection{Experimental Setup}\label{sec:setup}
\textbf{Backbones.} We use two encoders, BERT-base \citep{devlin2019bert} and RoBERTa-base \citep{liu2019roberta}, and four decoders of increasing size, SmolLM2-135M \citep{smollm2}, TinyLlama-1.1B \citep{zhang2024tinyllama}, LLaMA-3.2-3B \citep{grattafiori2024llama3} and Mistral-7B \citep{jiang2023mistral}. The controlled task uses all six backbones, the natural-text tasks use BERT and the three larger decoders, SST-2 paragraphs use these three decoders, and the standard benchmarks use BERT, TinyLlama and Mistral-7B. The backbones stay frozen, and we train the aggregation method together with its task head.

\textbf{Compared methods.} \emph{Existing aggregation methods} read the final layer: mean and max aggregation, the [CLS] token of encoders or the last token of decoders ([CLS]/last token), the learned attention readout \adapool{} \citep{brothers2025adapool}, and \glot{} \citep{mantri2026glot}. \emph{Natural baselines} combine these methods with access to several layers, and test whether that access alone accounts for the improvements of \method{}. \emph{Layer mix} combines the layers with learned weights shared by all tokens and inputs \citep{peters2018elmo}, followed by mean aggregation (\lmmean{}) or \adapool{} (\lmada{}). All relational methods share the same graph network, with four graph attention layers of width 256.

\textbf{Training and evaluation.} On the natural-text tasks, each result is the mean test accuracy over eight data seeds, taken at the epoch with the highest validation accuracy, and each method selects its training configuration among a small set of candidates by mean validation accuracy. Differences between methods come with paired bootstrap intervals over the seeds. On composed polarity, every method is scored on a held-out test split, averaged over 16 seeds, at the epoch with the highest validation accuracy. Appendix~\ref{app:protocol} gives the search spaces, training constants and selection procedure, and Appendix~\ref{app:organization} gives an overview of all supplementary results.

\subsection{Composition and Aggregation}\label{sec:composition}
We first address RQ1 on the controlled task, where negation and majority are known exactly, and then on the natural-text tasks.

\begin{table*}[t]
\centering\scriptsize\setlength{\tabcolsep}{2.4pt}
\caption{\textbf{\method{} is above every baseline trained on all backbones in all 18 settings of composed polarity.} Test accuracy on a held-out split (\%) $\uparrow$ with $u$ opinion units, mean over 16 seeds; the epoch and, for \glot{} and \method{}, the relation threshold are selected on validation data (protocol in Appendix~\ref{app:protocol}; searched baselines in Table~\ref{tab:app_h_search_polarity}). \method{} uses softmax normalization of the layer scores and latent width 64. The highest result in each column is shown in \textbf{bold} and the second highest is \underline{underlined}.}
\label{tab:controlled}
\begin{tabular}{@{}l*{18}{c}@{}}
\toprule
Backbone $\rightarrow$ & \multicolumn{3}{c}{BERT} & \multicolumn{3}{c}{RoBERTa} & \multicolumn{3}{c}{SmolLM2} & \multicolumn{3}{c}{TinyLlama} & \multicolumn{3}{c}{LLaMA-3B} & \multicolumn{3}{c}{Mistral-7B} \\
\cmidrule(lr){2-4} \cmidrule(lr){5-7} \cmidrule(lr){8-10} \cmidrule(lr){11-13} \cmidrule(lr){14-16} \cmidrule(lr){17-19}
Method $\downarrow$ / $u\rightarrow$ & 3 & 5 & 9 & 3 & 5 & 9 & 3 & 5 & 9 & 3 & 5 & 9 & 3 & 5 & 9 & 3 & 5 & 9 \\
\midrule
\tablegroup{19}{Existing Aggregation Methods}
\tablemethod{Mean} & 62.81 & 62.06 & 60.34 & 59.09 & 60.19 & 59.81 & 57.81 & 54.47 & 51.91 & 72.81 & 68.88 & 62.78 & 74.38 & 68.94 & 65.94 & 78.47 & 71.59 & 68.59 \\
\tablemethod{Max} & 61.53 & 59.56 & 55.69 & 59.91 & 58.91 & 58.22 & 55.25 & 52.72 & 51.44 & 69.97 & 63.31 & 55.06 & 69.91 & 64.78 & 60.69 & 73.75 & 67.22 & 63.84 \\
\tablemethod{[CLS]/last token} & 65.09 & 64.88 & 59.88 & 51.25 & 50.06 & 53.06 & 57.69 & 55.59 & 53.00 & 72.44 & 64.22 & 63.09 & 75.78 & 70.09 & 66.69 & 77.34 & 71.06 & 66.44 \\
\tablemethod{\adapool{}} & 72.84 & 72.13 & 67.97 & 70.31 & 71.38 & 70.31 & 64.00 & 60.59 & 59.31 & 77.25 & 68.44 & 66.41 & 76.78 & 71.44 & 68.13 & 84.88 & 74.66 & \underline{71.94} \\
\tablemethod{\glot{}} & \underline{80.63} & \underline{78.38} & \underline{76.81} & \underline{79.38} & \underline{78.03} & \underline{77.28} & \underline{72.56} & \underline{64.75} & \underline{64.66} & \underline{83.94} & \underline{75.78} & \underline{69.81} & \underline{83.97} & 73.94 & 68.09 & \underline{91.22} & \underline{77.34} & 70.97 \\
\midrule
\tablegroup{19}{Natural Baselines}
\tablemethod{\lmada{}} & 73.91 & 71.28 & 64.69 & 76.44 & 72.41 & 65.94 & 59.53 & 56.50 & 57.88 & 71.84 & 68.66 & 62.78 & 79.47 & \underline{74.25} & \underline{70.31} & 78.78 & 71.78 & 70.19 \\
\midrule
\tablemethod{\ours{}} & \textbf{98.91} & \textbf{96.84} & \textbf{90.56} & \textbf{93.00} & \textbf{92.31} & \textbf{87.81} & \textbf{84.81} & \textbf{80.84} & \textbf{73.19} & \textbf{99.63} & \textbf{99.22} & \textbf{98.56} & \textbf{99.72} & \textbf{99.94} & \textbf{99.78} & \textbf{99.47} & \textbf{99.97} & \textbf{99.47} \\
\bottomrule
\end{tabular}
\end{table*}

\textbf{On composed polarity, \method{} is above the six baselines trained on every backbone in all 18 settings} (Table~\ref{tab:controlled}). On the three larger decoders, its advantage over \glot{} grows with the number of units and reaches 28.50 to 31.69 points at $u=9$, where \method{} attains 98.56 to 99.78\%. Over all 18 settings, against the methods without a token graph (max aggregation, [CLS]/last token and \adapool{}), the improvements are 13.88 to 43.50 points, and \method{} improves over \lmada{} by 15.31 to 35.78 points. The gated layer mix + \adapool{}, searched and trained only on TinyLlama, is level with \method{} there at $u=3$ and $u=5$ and below it at $u=9$ (Appendix~\ref{app:added}).

\begin{table*}[t]
\centering\small\setlength{\tabcolsep}{2.4pt}
\caption{\textbf{\method{} achieves the highest accuracy in every natural-text setting.} Test accuracy (\%) $\uparrow$, averaged over the settings of each task: $K\in\{3,5,7\}$ reviews per business, $K\in\{1,3,5\}$ sentences, $2$ to $4$ hops, and at most $K\in\{5,9\}$ reviews to count; each setting is a mean over eight data seeds (Appendix~\ref{app:results}). The highest result in each column is shown in \textbf{bold} and the second highest is \underline{underlined}.}
\label{tab:natural}
\begin{tabular}{l*{12}{c}}
\toprule
Task $\rightarrow$ & \multicolumn{3}{c}{\shortstack{target-specific\\reviews}} & \multicolumn{3}{c}{\shortstack{Aspect\\majority}} & \multicolumn{3}{c}{\shortstack{\strut\\Kinship}} & \multicolumn{3}{c}{\shortstack{Review\\counting}} \\
\cmidrule(lr){2-4} \cmidrule(lr){5-7} \cmidrule(lr){8-10} \cmidrule(lr){11-13}
Method $\downarrow$ / Backbone $\rightarrow$ & Tiny & 3B & 7B & Tiny & 3B & 7B & Tiny & 3B & 7B & Tiny & 3B & 7B \\
\midrule
\tablegroup{13}{Existing Aggregation Methods}
\tablemethod{Mean} & 50.94 & 50.35 & 52.97 & 80.49 & 80.54 & \underline{80.10} & 48.98 & 51.29 & 63.67 & 37.46 & 38.63 & 42.19 \\
\tablemethod{Max} & 50.05 & 49.36 & 50.53 & 75.90 & 77.13 & 78.04 & 33.97 & 47.15 & 50.76 & 28.24 & 31.89 & 31.04 \\
\tablemethod{[CLS]/last token} & 50.18 & 49.95 & 51.45 & 76.85 & 77.52 & 75.35 & 42.40 & 45.75 & 50.71 & 32.35 & 34.09 & 34.79 \\
\tablemethod{\adapool{}} & 50.29 & 49.96 & 50.99 & 79.50 & 80.43 & 78.91 & 78.13 & 83.19 & 91.13 & 41.94 & 46.31 & 38.91 \\
\tablemethod{\glot{}} & \underline{71.25} & 53.42 & 51.74 & \underline{80.64} & \underline{80.90} & 79.96 & \underline{88.09} & \underline{88.05} & \underline{92.76} & 41.61 & 44.56 & 43.31 \\
\midrule
\tablegroup{13}{Natural Baselines}
\tablemethod{\lmada{}} & 59.51 & \underline{73.96} & \underline{81.57} & 78.96 & 79.80 & 80.07 & 75.24 & 53.68 & 82.45 & \underline{46.37} & \underline{47.78} & \underline{47.66} \\
\midrule
\tablemethod{\ours{}} & \textbf{88.28} & \textbf{92.39} & \textbf{93.94} & \textbf{82.37} & \textbf{82.98} & \textbf{82.91} & \textbf{93.74} & \textbf{95.95} & \textbf{97.38} & \textbf{51.63} & \textbf{54.21} & \textbf{54.65} \\
\bottomrule
\end{tabular}
\end{table*}

\textbf{On natural text, \method{} achieves the highest accuracy in all twelve task and backbone pairs} of Table~\ref{tab:natural}. Target-specific reviews show the largest differences between methods. On LLaMA-3B and Mistral-7B, the existing aggregation methods remain close to chance level in the configurations of Table~\ref{tab:app_yelp}, as expected when the overall sentiment of each input is balanced, whereas \method{} reaches 92.04 to 94.13\% in every setting. After searches over 8 to 96 configurations per baseline (32 for \method{}), \method{} remains above every searched baseline in every setting (Table~\ref{tab:retuned}): \glot{} then reaches 64.55 and 68.43\% on Mistral-7B at $K=5$ and $7$, and the closest baseline on the two larger decoders, the gated layer mix + \adapool{}, is 2.54 to 5.59 points below \method{}. On kinship, \method{} reaches 92.67 to 99.01\% and improves over \glot{} by 2.26 to 13.21 points in all twelve settings, and on review counting it achieves the highest accuracy in all eight settings. On aspect majority, where each aspect states its polarity locally, \method{} improves over every existing aggregation method and over \lmada{}. Aspect sentiment (Table~\ref{tab:app_atsa}) and SST-2 paragraphs (Table~\ref{tab:app_sst2agg}) show the same trend, and Appendix~\ref{app:results} reports every setting and backbone, including BERT.\ Kinship measures same-hop classification from a frozen representation: training and test use different stories with the same number of hops (Appendix~\ref{app:kinship}). Section~\ref{sec:ablation} reports per task what token-specific weights add.

\subsection{Components and Learned Layer Weights}\label{sec:ablation}
\begin{figure*}[t]
\centering
\begin{subfigure}{0.25\textwidth}\centering
\includegraphics[width=\linewidth]{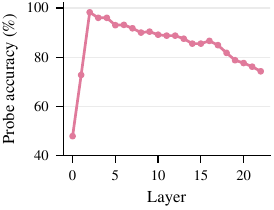}
\caption{Probe, TinyLlama}\label{fig:layers_probe}
\end{subfigure}\hspace{0.04\textwidth}
\begin{subfigure}{0.25\textwidth}\centering
\includegraphics[width=\linewidth]{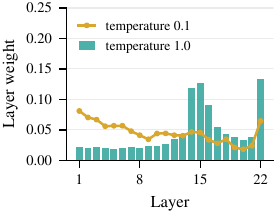}
\caption{\method{} weights, TinyLlama}\label{fig:layers_tiny}
\end{subfigure}\hspace{0.04\textwidth}
\begin{subfigure}{0.25\textwidth}\centering
\includegraphics[width=\linewidth]{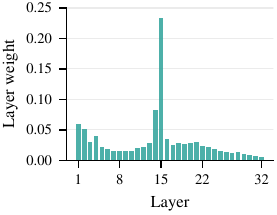}
\caption{\method{} weights, Mistral-7B}\label{fig:layers_mistral}
\end{subfigure}
\caption{\textbf{Task information is most accessible at intermediate layers, and \method{} learns to weight them.} (a) Accuracy of a linear probe on mean-aggregated TinyLlama representations for composed polarity with $u=9$ units, by layer. (b, c) Layer weights $\bar\alpha_{t,\ell}$ of \method{} on target-specific reviews with $K=3$, averaged over tokens and seeds. In (b), the line shows the weights obtained with the initial layer-weighting temperature of 0.1.}
\label{fig:layers}
\end{figure*}

To address RQ2, we add the components of \method{} one at a time on an encoder and a decoder (Table~\ref{tab:ablation}), including \lmglot{}, which applies \glot{} to the layer mixture, and we inspect the layer weights that \method{} learns (Figure~\ref{fig:layers}).

\begin{table*}[t]
\centering\small\setlength{\tabcolsep}{4pt}
\caption{\textbf{Each component of \method{} contributes; on target-specific reviews, access to all layers gives the largest gain.} Accuracy (\%) $\uparrow$ on an encoder (BERT) and a decoder (Mistral-7B), at the largest setting of each task: aspect sentiment, aspect majority with $K=5$ sentences and target-specific reviews with $K=7$ reviews per business (eight seeds). The columns on the left mark access to all layers, token-specific layer weights instead of weights shared by all tokens, relational aggregation over a token graph, and an attention readout instead of the mean. The highest result in each column is shown in \textbf{bold} and the second highest is \underline{underlined}.}
\label{tab:ablation}
\begin{tabular}{lcccccccccc}
\toprule
& & & & & \multicolumn{2}{c}{Aspect sent.} & \multicolumn{2}{c}{Aspect maj.} & \multicolumn{2}{c}{Reviews} \\
\cmidrule(lr){6-7} \cmidrule(lr){8-9} \cmidrule(lr){10-11}
Method & \shortstack{All\\layers} & \shortstack{Per\\token} & Graph & \shortstack{Attn.\\readout} & BERT & 7B & BERT & 7B & BERT & 7B \\
\midrule
Mean & -- & -- & -- & -- & 56.49 & 64.98 & 76.58 & 78.08 & 50.43 & 52.56 \\
\adapool{} & -- & -- & -- & \checkmark & 72.22 & 70.11 & 74.61 & 76.05 & \underline{50.50} & 50.04 \\
\glot{} & -- & -- & \checkmark & \checkmark & 72.79 & 69.66 & \underline{78.11} & 77.50 & 50.06 & 53.59 \\
\midrule
\lmmean{} & \checkmark & -- & -- & -- & 57.82 & 65.70 & 76.08 & 79.25 & 49.78 & 51.85 \\
\lmada{} & \checkmark & -- & -- & \checkmark & \underline{75.51} & 76.20 & 73.68 & 78.38 & \textbf{50.98} & 83.54 \\
\lmglot{} & \checkmark & -- & \checkmark & \checkmark & 74.48 & \underline{77.73} & 77.28 & \underline{80.83} & 49.99 & \underline{90.09} \\
\midrule
\ours{} & \checkmark & \checkmark & \checkmark & \checkmark & \textbf{77.49} & \textbf{79.88} & \textbf{79.83} & \textbf{80.89} & 49.18 & \textbf{94.13} \\
\bottomrule
\end{tabular}
\end{table*}

\textbf{Each component adds accuracy, and on target-specific reviews access to all layers adds the most} (Table~\ref{tab:ablation}). \method{} is the highest in five of the six columns of this table; in the sixth, BERT on target-specific reviews, every method is at random guessing. Access to all layers with shared weights is most helpful on target-specific reviews, where \lmada{} reaches 83.54\% on Mistral-7B compared with 50.04\% for \adapool{} on the final layer, and adding the token graph to the layer mixture further improves aspect majority and target-specific reviews. Over all natural-text settings, \method{} improves over \lmglot{} with positive paired intervals in all nine target-specific review settings of the three larger decoders and on five of the six backbones for aspect sentiment, and it performs on par with \lmglot{} on aspect majority (Table~\ref{tab:app_diff_static} in Appendix~\ref{app:ablation}). On target-specific reviews, token-specific weights add a consistent improvement of 0.75 to 3.06 points over \method{} with shared weights in all nine settings of the three larger decoders (one learned weight vector per head replaces the token-specific weights inside the module, Appendix~\ref{app:h_stages}). An \adapool{} readout instead of the token graph lowers accuracy by 2.16 to 4.04 points on LLaMA-3B and Mistral-7B, and to 54.66 to 67.39\% on TinyLlama, where training becomes unreliable (Table~\ref{tab:app_h_stages}). On the aspect tasks, where each unit states its polarity locally, \method{} without the graph is at the level of \method{} (Appendix~\ref{app:h_stages}).

\begin{table*}[t]
\centering\footnotesize\setlength{\tabcolsep}{2.4pt}
\caption{\textbf{\method{} achieves the highest GLUE and IMDB average on five of six backbones.} Left: average score $\uparrow$ over nine GLUE tasks and IMDB (0 to 100), mean of three seeds; a development split held out from the training data selects the configuration and the epoch, and the official validation split (the test split for IMDB) is scored once. Right: average MTEB score $\uparrow$ ($\times100$) over 44 evaluation categories after training on MS MARCO, mean over three training seeds, for the methods trained under this protocol (Appendices~\ref{app:mteb} and~\ref{app:h_mteb}; standard deviations in Table~\ref{tab:app_h_mteb}). The highest result in each column is shown in \textbf{bold} and the second highest is \underline{underlined}.}
\label{tab:standard}
\begin{tabular}[t]{@{}l*{6}{c}@{}}
\toprule
 & \multicolumn{6}{c}{GLUE and IMDB} \\
\cmidrule(l){2-7}
Method $\downarrow$ / Backbone $\rightarrow$ & BERT & RoBERTa & SmolLM2 & Tiny & 3B & 7B \\
\midrule
\tablegroup{7}{Existing Aggregation Methods}
\tablemethod{Mean} & 64.18 & 65.59 & 62.21 & 66.67 & 67.56 & 66.51 \\
\tablemethod{Max} & 63.34 & 62.25 & 58.96 & 62.68 & 63.68 & 64.07 \\
\tablemethod{[CLS]/last token} & 63.47 & 57.86 & 61.88 & 64.32 & 66.32 & 65.43 \\
\tablemethod{\adapool{}} & 65.78 & 68.53 & 64.71 & 66.97 & 67.25 & 67.88 \\
\tablemethod{\glot{}} & \underline{66.44} & \underline{69.43} & 64.39 & 66.46 & 67.80 & 67.29 \\
\midrule
\tablemethod{\lmada{}} & 66.00 & 68.61 & \textbf{66.55} & \underline{68.15} & \underline{69.43} & \underline{69.71} \\
\midrule
\tablemethod{\ours{}} & \textbf{67.96} & \textbf{70.20} & \underline{66.06} & \textbf{69.15} & \textbf{70.89} & \textbf{70.56} \\
\bottomrule
\end{tabular}\hspace{1.2em}%
\begin{tabular}[t]{@{}l*{3}{c}@{}}
\toprule
 & \multicolumn{3}{c}{MTEB} \\
\cmidrule(l){2-4}
Method & BERT & Tiny & 7B \\
\midrule
\tablegroup{4}{Existing Aggregation Methods}
\tablemethod{Mean} & 42.18 & \underline{46.74} & \textbf{48.66} \\
\tablemethod{Max} & 39.58 & 43.14 & 43.15 \\
\tablemethod{[CLS]/last token} & 37.89 & 35.97 & 39.63 \\
\tablemethod{\glot{}} & \underline{43.24} & 45.22 & 46.77 \\
\midrule
\tablemethod{\ours{}} & \textbf{44.47} & \textbf{48.58} & \underline{48.20} \\
\bottomrule
\end{tabular}
\end{table*}

\textbf{\method{} concentrates its weights where the task information is accessible.} On composed polarity, the probe on TinyLlama peaks at layer 2 and declines toward the output (Figure~\ref{fig:layers_probe}), in agreement with the gains of \method{} over final-layer methods. On target-specific reviews, the weights learned by \method{} on Mistral-7B peak at layer 15, with about seven times the uniform weight, where a linear probe separates the classes almost as accurately as at its best layer, layer 14 (68.40\% and 68.50\%; Figure~\ref{fig:layers_mistral}). On TinyLlama, the weights concentrate on layers 14 and 15, next to the probe peak at layer 16, and on the final layer, which also supplies the query (Figure~\ref{fig:layers_tiny}). With the initial layer-weighting temperature, the weights stay close to uniform and accuracy is 65.65\% instead of 87.58\% in the same runs; the higher temperature is selected on validation data in every decoder setting of target-specific reviews. Therefore, the accuracy of \method{} comes with a layer preference that matches where the relevant information is accessible (Appendix~\ref{app:ablation}).\ Figure~\ref{fig:tokens} and Appendix~\ref{app:ablation} describe the learned layer weights.

\subsection{Standard Benchmarks and Parameter Cost}\label{sec:standard}
To address RQ3, we evaluate \method{} on the benchmarks used by \glot{}: supervised GLUE tasks and IMDB, and sentence-embedding transfer to MTEB after training on MS MARCO \citep{bajaj2016msmarco}.\ These benchmarks compare aggregation methods on a frozen backbone; dedicated embedding models such as EmbeddingGemma \citep{vera2025embeddinggemma} are trained end to end and are a complementary direction.

\textbf{On standard benchmarks, \method{} is above \glot{} on every backbone, but not above every baseline.} Averaged over nine GLUE tasks and IMDB, \method{} is above \glot{} on all six backbones, by 0.77 to 3.27 points, and has the highest average on five of them (Table~\ref{tab:standard}; task scores in Appendix~\ref{app:h_glue}). On SmolLM2, \lmada{} is higher, with 66.55 compared with 66.06 for \method{}. On MTEB, \method{} is highest on BERT and TinyLlama, while on Mistral-7B, where it is also above \glot{}, mean aggregation is higher, with 48.66 compared with 48.20 for \method{}. On all three backbones, \method{} is above mean aggregation on retrieval and semantic similarity (STS) and below it on clustering; on classification, it is below on TinyLlama and Mistral-7B (Table~\ref{tab:app_h_mteb_family}).

\textbf{Parameter cost.} With Mistral-7B on CoLA, \method{} reaches 62.57 MCC with 18.61M trainable parameters and \glot{} reaches 53.29 with 14.37M, both on the frozen backbone and under one protocol with three seeds (Table~\ref{tab:app_h_cola}). For reference, \citet{mantri2026glot} report 48.23 MCC for LoRA with 167.8M parameters and 49.63 for full fine-tuning of all 7.11B parameters (Table~\ref{tab:app_cola}).\ With the backbone included, a training step of \method{} takes 10\% longer than one of \glot{} and inference 3.8\% longer (Appendix~\ref{app:h_cost}).

\section{Conclusion}\label{sec:conclusion}
We asked how the representations of a frozen language model should be combined when the label is built from local information that is composed and aggregated. On the tasks we study, this information is accessible at intermediate layers, final-layer methods can remain close to chance level, and \method{}, which lets each token read all layers before relational aggregation, achieves the highest accuracy in the natural-text comparison without a search over layers. These results suggest that aggregation over a frozen language model should read across depth as well as across tokens.

\break
\section*{Acknowledgements}
ME acknowledges support from the Israel Science Foundation through a personal grant (ISF 3062/26) and an equipment grant (ISF 3066/26), as well as support from the Israeli Ministry of Innovation, Science \& Technology.

\section*{Impact Statement}
This work uses publicly available datasets (GLUE, IMDB, MTEB, MS MARCO, SST-2, Yelp reviews, MAMS and CLUTRR) and pretrained language models under their respective licenses. The business names in the target-specific review task are fictitious and assigned at random. We do not foresee specific ethical risks beyond those of the underlying models and datasets.

\section*{AI Disclosure Statement}
In the preparation of this paper, generative AI tools were utilized exclusively to support language editing, manuscript formatting, and literature surveying. We emphasize that all core scientific contributions, including experimental designs, mathematical formulations, methodological choices, and data interpretations, are entirely the authors' own work. All AI-assisted text was rigorously reviewed for correctness, and the authors bear complete responsibility for all claims, artifacts, and final content presented in this paper.

\clearpage
\appendix
\onecolumn
\raggedbottom
\setcounter{topnumber}{4}
\renewcommand{\topfraction}{0.95}
\renewcommand{\textfraction}{0.05}
\section{Organization of the Appendix}\label{app:organization}
Table~\ref{tab:app_org} lists the content of each appendix and the part of the main text it supports.

\begin{table}[H]
\centering\small\setlength{\tabcolsep}{5pt}
\caption{\textbf{Organization of the appendix.}}
\label{tab:app_org}
\begin{tabular}{lll}
\toprule
Appendix & Content & Supports \\
\midrule
\ref{app:tasks} & Construction of every task, with worked examples & Section~\ref{sec:tasks} \\
\ref{app:protocol} & Training, model selection, uncertainty and the probe comparison & Sections~\ref{sec:tasks} and~\ref{sec:setup} \\
\ref{app:results} & Full results for SST-2 paragraphs and the natural-text tasks; parameter counts & RQ1, Table~\ref{tab:natural} \\
\ref{app:ablation} & Component comparisons over all settings; layer weights & RQ2, Table~\ref{tab:ablation}, Figure~\ref{fig:layers} \\
\ref{app:standard} & GLUE, IMDB and MTEB per task; CoLA parameter comparison & RQ3, Table~\ref{tab:standard} \\
\ref{app:implementation} & Layer-weight normalization and configurations of \method{} & Section~\ref{sec:method} \\
\ref{app:added} & Searches and capacity of the baselines & RQ1, Table~\ref{tab:natural} \\
\ref{app:added_components} & Components of \method{}, single-layer readouts and input formats & RQ2, Table~\ref{tab:ablation} \\
\ref{app:added_protocols} & Training seeds, development split, common batch size and initializations & RQ1 and RQ3, Tables~\ref{tab:controlled} and~\ref{tab:standard} \\
\ref{app:h_cost} & End-to-end cost & RQ3 \\
\ref{app:h_prompted} & A prompted model & Section~\ref{sec:tasks} \\
\bottomrule
\end{tabular}
\end{table}

\section*{Reproducibility Statement}
Section~\ref{sec:setup} and Appendix~\ref{app:protocol} describe the backbones, methods, training configurations, search spaces, model selection and uncertainty estimates. Appendix~\ref{app:tasks} specifies the construction of every task with a worked example, and Appendix~\ref{app:implementation} gives the configuration of \method{} used in each study. We will publish the full code, including the data construction and the scripts that produce every table and figure, upon publication.
\section{Composition and Aggregation Tasks}\label{app:tasks}
This appendix supports Section~\ref{sec:tasks}. In every task, the language model is frozen and supplies a representation of each token at each accessed layer; a trainable aggregation method combines them into one vector, and a classifier predicts the label. The aggregation methods do not receive the unit labels or target annotations used to construct the answer. Each subsection below gives one worked example of its task (Tables~\ref{tab:example_controlled}, \ref{tab:example_sst2}, \ref{tab:example_yelp}, \ref{tab:example_mams}, \ref{tab:example_atsa}, \ref{tab:example_kinship} and~\ref{tab:example_count}). Pale blue rows contain the model input and pale green rows the expected answer; colors and underlining inside the input explain the example and are not given to the model.

\subsection{Composed-polarity majority}\label{app:controlled}
Each input contains $u\in\{3,5,9\}$ opinion units. A unit samples a positive or negative sentiment word with equal probability, giving a base polarity $p_i\in\{-1,+1\}$, and is preceded by ``not'' or ``never'' with probability $0.5$. With $n_i\in\{0,1\}$ indicating the negator, the composed polarity is $s_i=(-1)^{n_i}p_i$, and the label follows Eq.~\ref{eq:aggregation_label} with $N=u$ and $\rho_i=1$; an odd $u$ excludes ties. The input consists of the units alone, without filler words or markers between units. Each run trains for five epochs on 1{,}000 generated examples and is evaluated on 200 generated validation examples after every epoch. Table~\ref{tab:example_controlled} shows an example with $u=3$.
\begin{table}[H]\centering\small
\caption{\textbf{Composed-polarity majority ($u=3$).} Example following the generator; the input consists of the units alone. Colors, underlining and explanations are explanatory annotations; the model receives plain text.}\label{tab:example_controlled}
\setlength{\tabcolsep}{6pt}\renewcommand{\arraystretch}{1.25}
\begin{tabular}{@{}p{.16\linewidth}p{\dimexpr.84\linewidth-2\tabcolsep\relax}@{}}
\rowcolor{exampleblue}\multicolumn{2}{l}{\color{white}\textbf{Composed-polarity majority ($u=3$).}}\\
\rowcolor{exampleinput}\textbf{Model input} & \textcolor{examplenegative}{\underline{\textbf{not}} good} \textcolor{examplenegative}{bad} \textcolor{examplepositive}{\underline{\textbf{never}} awful} \\
\rowcolor{exampleanswer}\textbf{Answer} & \textbf{Negative (0)} \\
\textbf{Color key} & \textcolor{examplenegative}{Red: negative}; \textcolor{examplepositive}{green: positive}. Colors show polarity after negation; underlined words reverse the following sentiment word. \\
\textbf{Why} & ``not good'' is negative, ``bad'' is negative, and ``never awful'' is positive. Two negative units outvote one positive unit. The input contains no unit-boundary markers. \\
\bottomrule\end{tabular}\end{table}

\subsection{Majority over SST-2 sentences}\label{app:sst2agg}
We deduplicate the labeled sentences of the official SST-2 training split \citep{socher2013recursive} after whitespace normalization and case folding, and partition them once into 80/10/10 train, validation and test sentence banks. Each input joins $K\in\{3,5,9\}$ distinct sentences from one bank; the source labels $y_i\in\{0,1\}$ define $s_i=2y_i-1$ with $\rho_i=1$, and rejection sampling balances the two classes. A sentence can appear in several inputs of the same split but does not cross splits, and sequence length alone does not predict the label (area under the curve at most 0.55). This task aggregates the source annotations and is distinct from standard single-sentence SST-2; Table~\ref{tab:example_sst2} shows an example with $K=3$.
\begin{table}[H]\centering\small
\caption{\textbf{\sstagg{} ($K=3$).} Example built from the saved SST-2 source dataset. Line breaks separate texts for readability; the model receives their concatenation. Colors, underlining and explanations are explanatory annotations; the model receives plain text.}\label{tab:example_sst2}
\setlength{\tabcolsep}{6pt}\renewcommand{\arraystretch}{1.25}
\begin{tabular}{@{}p{.16\linewidth}p{\dimexpr.84\linewidth-2\tabcolsep\relax}@{}}
\rowcolor{exampleblue}\multicolumn{2}{l}{\color{white}\textbf{\sstagg{} ($K=3$).}}\\
\rowcolor{exampleinput}\textbf{Model input} & \textcolor{examplenegative}{this too-long , spoofy update of shakespeare 's macbeth does n't sustain a high enough level of invention .}\newline \textcolor{examplepositive}{labute continues to improve .}\newline \textcolor{examplepositive}{a fascinating case study of flower-power liberation -- and the price that was paid for it .} \\
\rowcolor{exampleanswer}\textbf{Answer} & \textbf{Positive (1)} \\
\textbf{Color key} & \textcolor{examplenegative}{Red: negative}; \textcolor{examplepositive}{green: positive}. \\
\textbf{Why} & The three source texts have labels negative, positive and positive, respectively. Each text gets one vote, so the majority is positive, regardless of text length. \\
\bottomrule\end{tabular}\end{table}

\subsection{Target-specific reviews}\label{app:yelp}
The source bank contains 27{,}586 deduplicated Yelp reviews \citep{yelpfull} of 5 to 20 words: 9{,}666 negative (one or two stars) and 17{,}920 positive (four or five stars); three-star reviews are excluded. A fixed partition assigns the reviews to disjoint train, validation and test banks in an 80/10/10 ratio. For each example, two fictitious business names are drawn from a common pool. We sample $K$ positive and $K$ negative reviews, assign a majority of the requested polarity to the queried business and the rest to the distractor, prefix each review with its business name, and shuffle all $2K$ reviews after the query ``Reviews of [target].'' Writing each review as $(e_i,s_i)$ with business $e_i$ and polarity $s_i\in\{-1,+1\}$, the label is
\begin{equation}\label{eq:yelp_label}
y=\mathbf 1\!\left[\textstyle\sum_{i=1}^{2K}\mathbf 1[e_i=e^\star]\,s_i>0\right],\qquad
\textstyle\sum_{i=1}^{2K}\mathbf 1[e_i=e^\star]=K,\qquad \sum_{i=1}^{2K}s_i=0,
\end{equation}
where $e^\star$ is the queried business, so that $\rho_i=\mathbf 1[e_i=e^\star]$ in Eq.~\ref{eq:aggregation_label}. For a positive example, the number of positive reviews of the queried business is drawn uniformly from $\{(K+1)/2,\ldots,K\}$, and for a negative example from $\{0,\ldots,(K-1)/2\}$; the distractor receives the complementary reviews. We use $K\in\{3,5,7\}$; at $K=9$, the 99th percentile of the input length on TinyLlama exceeds 512 tokens. Table~\ref{tab:example_yelp} shows an example with $K=3$.
\begin{table}[H]\centering\small
\caption{\textbf{Target-specific review aggregation ($K=3$).} Example from the saved Yelp construction. Business names are assigned by the task; source spelling is retained. Line breaks separate reviews for readability; the model receives their concatenation. Colors, underlining and explanations are explanatory annotations; the model receives plain text.}\label{tab:example_yelp}
\setlength{\tabcolsep}{6pt}\renewcommand{\arraystretch}{1.25}
\begin{tabular}{@{}p{.16\linewidth}p{\dimexpr.84\linewidth-2\tabcolsep\relax}@{}}
\rowcolor{exampleblue}\multicolumn{2}{l}{\color{white}\textbf{Target-specific review aggregation ($K=3$).}}\\
\rowcolor{exampleinput}\textbf{Model input} & Reviews of \underline{\textbf{Maple House}}.\newline Blue Heron: \textcolor{examplenegative}{Everything is bad but the \$2 Miller lites}\newline \underline{\textbf{Maple House}}: \textcolor{examplenegative}{Rude Representative on the phone!!! I can't believe that she hang up on me!!}\newline \underline{\textbf{Maple House}}: \textcolor{examplepositive}{Awsome good, the bread and herbs rock, and I love the steak marsala. Great service!}\newline Blue Heron: \textcolor{examplenegative}{Very dishonest people and terrible workmanship would never take my vehicle here!}\newline \underline{\textbf{Maple House}}: \textcolor{examplepositive}{Nothing negative about this place!}\newline Blue Heron: \textcolor{examplepositive}{I love this neighborhood gem!} \\
\rowcolor{exampleanswer}\textbf{Answer} & \textbf{Positive (1)} \\
\textbf{Color key} & \textcolor{examplenegative}{Red: negative}; \textcolor{examplepositive}{green: positive}. Underlined business names identify the query and the reviews that count. \\
\textbf{Why} & The Maple House reviews count: two are positive and one is negative. Blue Heron has the opposite majority. Counting all reviews would give a tie, so the model has to associate each review with the queried business. \\
\bottomrule\end{tabular}\end{table}

\subsection{Aspect majority and aspect sentiment}\label{app:mams}
\textbf{Aspect majority.} We join $K\in\{1,3,5\}$ distinct MAMS sentences \citep{jiang2019mams} and predict whether their annotated aspects are mostly positive or mostly negative. With $a_{ij}\in\{-1,0,+1\}$ the polarity of aspect $j$ in sentence $i$, the label is $y=\mathbf 1[\sum_i\sum_j a_{ij}>0]$ and ties are excluded. Neutral aspects stay in the text but do not vote, and every aspect votes separately, so even $K=1$ can require combining several opinions. Examples are balanced between the two classes and drawn from the official sentence splits (Table~\ref{tab:example_mams}).
\begin{table}[H]\centering\small
\caption{\textbf{MAMS aspect majority ($K=3$).} Example from the saved MAMS construction. Line breaks separate sentences for readability. Colors, underlining and explanations are explanatory annotations; the model receives plain text.}\label{tab:example_mams}
\setlength{\tabcolsep}{6pt}\renewcommand{\arraystretch}{1.25}
\begin{tabular}{@{}p{.16\linewidth}p{\dimexpr.84\linewidth-2\tabcolsep\relax}@{}}
\rowcolor{exampleblue}\multicolumn{2}{l}{\color{white}\textbf{MAMS aspect majority ($K=3$).}}\\
\rowcolor{exampleinput}\textbf{Model input} & The \textcolor{examplenegative}{\textbf{atmosphere}}'s a bit grungy, yes, but the \textcolor{examplepositive}{\textbf{music}} and the \textcolor{examplepositive}{\textbf{coffee}} are good.\newline For the \textcolor{exampleneutral}{\textbf{main course}}, try out the \textcolor{examplepositive}{\textbf{Beef Negimaki}}.\newline Tried it again for \textcolor{exampleneutral}{\textbf{brunch}}, when the \textcolor{examplenegative}{\textbf{service}} was worse. \\
\rowcolor{exampleanswer}\textbf{Answer} & \textbf{Positive (1)} \\
\textbf{Color key} & \textcolor{examplenegative}{Red: negative}; \textcolor{examplepositive}{green: positive}. \textcolor{exampleneutral}{Gray: neutral (no vote).} Each bold aspect is one unit. \\
\textbf{Why} & Music, coffee and Beef Negimaki are positive; atmosphere and service are negative. Main course and brunch are neutral and do not vote. Three positive aspects outvote two negative aspects; sentences do not receive one vote each. \\
\bottomrule\end{tabular}\end{table}

\textbf{Aspect sentiment.} The model predicts the positive, negative or neutral polarity of one queried aspect, which is placed before the original sentence. We use all examples of the official aspect-term splits (Table~\ref{tab:example_atsa}).
\begin{table}[H]\centering\small
\caption{\textbf{MAMS aspect-term sentiment.} Source sentence and aspect annotation from MAMS. Colors, underlining and explanations are explanatory annotations; the model receives plain text.}\label{tab:example_atsa}
\setlength{\tabcolsep}{6pt}\renewcommand{\arraystretch}{1.25}
\begin{tabular}{@{}p{.16\linewidth}p{\dimexpr.84\linewidth-2\tabcolsep\relax}@{}}
\rowcolor{exampleblue}\multicolumn{2}{l}{\color{white}\textbf{MAMS aspect-term sentiment.}}\\
\rowcolor{exampleinput}\textbf{Model input} & Aspect: \textcolor{examplenegative}{\underline{\textbf{atmosphere}}}. The \textcolor{examplenegative}{\underline{\textbf{atmosphere}}}'s a bit grungy, yes, but the \textcolor{examplepositive}{\textbf{music}} and the \textcolor{examplepositive}{\textbf{coffee}} are good. \\
\rowcolor{exampleanswer}\textbf{Answer} & \textbf{Negative} \\
\textbf{Color key} & \textcolor{examplenegative}{Red: negative}; \textcolor{examplepositive}{green: positive}. The underlined aspect is the prediction target; other aspects provide context. \\
\textbf{Why} & The queried aspect is atmosphere, described as grungy. Music and coffee are positive, but they are not the target. Changing the prefix to ``Aspect: coffee.'' changes the answer to positive while leaving the sentence unchanged. \\
\bottomrule\end{tabular}\end{table}

\subsection{Kinship}\label{app:kinship}
We use CLUTRR v1 \citep{sinha2019clutrr}. Given a story and two queried names, the model predicts one of 18 kinship relations, which requires chaining two, three or four stated relations (hops). We place the two names before the story, combine the training and validation stories of the CLUTRR v1 release whose training stories require two to four hops, and create separate 80/10/10 splits for each hop count: 4{,}050/506/507 stories for two hops, 3{,}997/500/499 for three and 4{,}019/502/503 for four. Models are trained and tested at the same hop count on different stories. Uniform guessing gives an accuracy of $1/18\approx5.6\%$, and Table~\ref{tab:example_kinship} shows an example with two hops.
\begin{table}[H]\centering\small
\caption{\textbf{Kinship classification (two hops).} Source story, query and label from CLUTRR. Colors, underlining and explanations are explanatory annotations; the model receives plain text.}\label{tab:example_kinship}
\setlength{\tabcolsep}{6pt}\renewcommand{\arraystretch}{1.25}
\begin{tabular}{@{}p{.16\linewidth}p{\dimexpr.84\linewidth-2\tabcolsep\relax}@{}}
\rowcolor{exampleblue}\multicolumn{2}{l}{\color{white}\textbf{Kinship classification (two hops).}}\\
\rowcolor{exampleinput}\textbf{Model input} & \underline{\textbf{Dale}} and \underline{\textbf{Rosetta}}: Tony is \textcolor{examplenegative}{husband of Rosetta} and \textcolor{examplepositive}{son of Dale}. \\
\rowcolor{exampleanswer}\textbf{Answer} & \textbf{Daughter-in-law} \\
\textbf{Color key} & \textcolor{examplenegative}{Red: spouse relationship}; \textcolor{examplepositive}{green: parent--child relationship}. Underlined names form the query. Colors distinguish the two links, not sentiment. \\
\textbf{Why} & The query asks how Rosetta is related to Dale. Tony is Dale's son, and Rosetta is Tony's wife. Combining these two relationships makes Rosetta Dale's daughter-in-law; this relation is not stated directly. \\
\bottomrule\end{tabular}\end{table}

\subsection{Review counting}\label{app:count}
The input is a sequence of Yelp reviews from the splits of Appendix~\ref{app:yelp}, and the label is the number of positive reviews. With at most $K\in\{5,9\}$ reviews, the counts $y\in\{0,\ldots,K\}$ are balanced: for label $y$, the number of reviews is drawn uniformly from $\{\max(2,y),\ldots,K\}$, and $y$ positive reviews are shuffled with the remaining negative ones. The fraction of positive reviews therefore does not determine the label. The two settings have six and ten classes, so uniform guessing gives 16.7\% and 10.0\%; Table~\ref{tab:example_count} shows an example.
\begin{table}[H]\centering\small
\caption{\textbf{Counting positive reviews ($K=5$).} Example built from the saved Yelp source dataset. Here the maximum is five reviews, but the input contains three. Line breaks are for readability. Colors, underlining and explanations are explanatory annotations; the model receives plain text.}\label{tab:example_count}
\setlength{\tabcolsep}{6pt}\renewcommand{\arraystretch}{1.25}
\begin{tabular}{@{}p{.16\linewidth}p{\dimexpr.84\linewidth-2\tabcolsep\relax}@{}}
\rowcolor{exampleblue}\multicolumn{2}{l}{\color{white}\textbf{Counting positive reviews ($K=5$).}}\\
\rowcolor{exampleinput}\textbf{Model input} & \textcolor{examplenegative}{Terrible service. The water tastes like dirt.}\newline \textcolor{examplepositive}{Good bartenders, good people, good times. EBs is where its at.}\newline \textcolor{examplepositive}{Freshest fish in the east valley!} \\
\rowcolor{exampleanswer}\textbf{Answer} & \textbf{2} \\
\textbf{Color key} & \textcolor{examplenegative}{Red: negative}; \textcolor{examplepositive}{green: positive}. \\
\textbf{Why} & The first review is negative; the second and third are positive. The target is the number of positive reviews, so the answer is 2, rather than a majority-sentiment label. \\
\bottomrule\end{tabular}\end{table}

\clearpage
\section{Training and Evaluation Protocol}\label{app:protocol}
This appendix supports Sections~\ref{sec:tasks} and~\ref{sec:setup}. Appendix~\ref{app:protocol_natural} covers the natural-text tasks and Appendix~\ref{app:protocol_controlled} the controlled task and SST-2 paragraphs.

\subsection{Natural-text tasks}\label{app:protocol_natural}
\textbf{Data.} The constructed tasks use 2{,}000/500/1{,}000 training, validation and test examples per data seed, drawn from disjoint source banks; aspect sentiment and kinship use their full splits. Data seeds 42 to 49 change the sampled examples of the constructed tasks and the example order of the full-split tasks, while the parameter initialization is fixed. Inputs are truncated at 256, 384 and 512 tokens for target-specific reviews with $K=3,5,7$; at 128, 256 and 320 for aspect majority with $K=1,3,5$; at 128 for aspect sentiment; at 128, 160 and 192 for kinship with two to four hops; and at 192 and 320 for counting with $K=5,9$. A length audit finds that at most 0.16\% of the inputs of any setting exceed these limits (17 of 10{,}500 target-specific review inputs with $K=5$ on TinyLlama); aspect sentiment and kinship with three or four hops have none.

\textbf{Training.} We train the aggregation method and the classifier with Adam, no learning-rate schedule and no weight decay, for 20 epochs (10 for aspect sentiment). The batch size is 16, reduced to 8 on LLaMA-3B and 4 on Mistral-7B. Decoder weights are loaded in float16 and trained with bfloat16 mixed precision; BERT uses float32. Within a training run, all methods on one backbone share the frozen forward pass and the batch order. The multilayer methods access layers 1 to 12 of BERT, 1 to 22 of TinyLlama, 1 to 28 of LLaMA-3B and 1 to 32 of Mistral-7B. Each run uses a single NVIDIA RTX 6000 Pro, NVIDIA RTX 6000, RTX 3090 or RTX 4090 GPU. 

\textbf{Configurations and selection.} Every method has an initial configuration: learning rate $2\times10^{-4}$ and, for \method{}, latent width 64, initial layer-weighting temperature 0.1, four heads with query and key width 16, the residual gate and softmax normalization. The relational methods use four graph attention layers of width 256 with max jumping knowledge, and relation thresholds $\{0.5,0.9\}$. Tuned configurations were searched on target-specific reviews with $K=3$ on TinyLlama and Mistral-7B with three seeds. \method{} searched 32 configurations (learning rate $\{5\times10^{-5},10^{-4},2\times10^{-4},5\times10^{-4}\}$, gate bias $\{0,-2\}$, latent width $\{64,256\}$ and two thresholds), and a separate diagnostic added layer-weighting temperature 1.0; \lmada{} searched eight configurations (four learning rates and scorer widths $\{128,256\}$). Every other method has a tuned candidate with learning rate $5\times10^{-5}$. BERT and LLaMA-3B reuse the configurations selected on Mistral-7B, and kinship and counting reuse the tuned configurations without a new search. Within each run, we keep the epoch with the highest validation accuracy; among the candidates of a method, we select the one with the highest mean validation accuracy over the eight seeds, and report its mean test accuracy. A candidate is eligible when all eight seeds are complete. The search spaces differ across methods, and the tuned configurations also benefit the baselines, for example raising \lmada{} by 26.06 points on Mistral-7B at $K=3$.

\textbf{Probe comparison.} Before training, a logistic-regression classifier (L2 regularization, $C=1$, standardized features) on mean-aggregated representations was fitted at every layer on 2{,}000 training examples, and its most accurate layer was compared with a task-specific reference: a per-review probe followed by the label rule for the Yelp tasks, the annotation ceiling for aspect majority and the published fine-tuned BERT result of \citet{jiang2019mams} for aspect sentiment. A task was used when the reference exceeded the most accurate probe layer by at least 10 points. The probes used for these decisions were scored on 1{,}000 validation examples (all validation stories for kinship), and Table~\ref{tab:app_probe} reports the validation scores.

\begin{table}[t]
\centering\scriptsize\setlength{\tabcolsep}{2.5pt}
\caption{\textbf{The proposed tasks leave a large gap for aggregation methods, whereas plain review majority leaves little room.} Gap in percentage points between a reference accuracy and the accuracy of a linear probe on mean-pooled representations at its most accurate layer, measured on validation examples; each cell gives the smallest and largest gap over the settings of the task ($K$), and aspect sentiment has a single setting. Plain review majority did not reach the threshold of 10 points in any setting and was not used.}
\label{tab:app_probe}
\begin{tabular}{l*{6}{c}}
\toprule
Task $\downarrow$ / Backbone $\rightarrow$ & BERT & RoBERTa & SmolLM2 & TinyLlama & LLaMA-3B & Mistral-7B \\
\midrule
Plain review majority & 1.00 to 3.60 & 1.40 to 5.90 & 1.20 to 3.70 & 2.30 to 5.90 & 2.90 to 5.30 & 2.50 to 5.40 \\
Target-specific reviews & 36.20 to 38.00 & 36.20 to 40.70 & 34.20 to 38.00 & 34.20 to 36.80 & 27.50 to 30.00 & 22.20 to 27.00 \\
Aspect majority & 20.00 to 28.50 & 17.20 to 25.60 & 16.00 to 26.10 & 14.50 to 23.00 & 14.40 to 22.60 & 14.70 to 22.20 \\
Aspect sentiment & 31.02 & 30.72 & 28.52 & 24.92 & 23.12 & 20.12 \\
\bottomrule
\end{tabular}
\end{table}

\textbf{Uncertainty.} Standard deviations are computed over the eight seeds. Paired intervals are 95\% percentile intervals of 10{,}000 bootstrap resamples of the seed-matched differences between two selected methods; they condition on the selected configurations.

\subsection{Controlled task and SST-2 paragraphs}\label{app:protocol_controlled}
On the controlled task, every method uses the same 16 seeds (42 to 57), 1{,}000 training and 200 validation examples, and five epochs. Each run is scored on validation data after every epoch and keeps its highest-scoring epoch; relational methods additionally select the relation threshold from $\{0.3,0.5,0.7,0.9\}$ by the 16-seed mean. Table~\ref{tab:controlled} reports the accuracy on a held-out test split at the epoch and threshold selected on validation data, as the mean over the 16 seeds; paired intervals resample the 16 seeds with these choices fixed. For each seed, the held-out test split is a separate draw of 200 examples, generated in the same way as the training and validation examples; it is not used to select the epoch, the relation threshold or the searched configuration. Majority over SST-2 sentences uses 16 data draws, 30 epochs and 256 tokens, and reports test accuracy at the epoch with the highest validation accuracy. In both studies, every method is trained with Adam at learning rate $2\times10^{-4}$, without a learning-rate schedule or weight decay; the gated layer mix + \adapool{} of Table~\ref{tab:controlled} uses the learning rate of its searched configuration, $5\times10^{-4}$. The batch size is 32, except on LLaMA-3B and Mistral-7B: on the controlled task, every method uses 16 and 8, respectively; on SST-2 paragraphs, \method{}, \glot{} and mean aggregation use 64 and 32, respectively, whereas the remaining methods, which were trained on GPUs with less memory, use 32 and 16. In both studies, \method{} uses four heads with query and key width 16 and initial layer-weighting temperature 0.1.

\clearpage
\section{Full Results on the Composition and Aggregation Tasks}\label{app:results}
This appendix supports RQ1 and complements Table~\ref{tab:natural} with every setting, standard deviations and parameter counts. Methods are named as in Section~\ref{sec:setup}. For SST-2 paragraphs (Table~\ref{tab:app_sst2agg}), we additionally report BERT, RoBERTa and SmolLM2, and for the natural-text tasks (Tables~\ref{tab:app_yelp} to~\ref{tab:app_count}), RoBERTa and SmolLM2, all trained and selected with the same protocol.

\textbf{Controlled composition.} Table~\ref{tab:controlled} reports every backbone and number of opinion units. \method{} improves over the six baselines trained on every backbone in all 18 settings, by 8.25 points or more, with every paired interval above zero.

\textbf{SST-2 paragraphs.} \method{} achieves the highest accuracy in 16 of the 18 settings (Table~\ref{tab:app_sst2agg}), shared with \lmada{} on SmolLM2 at $K=5$. On TinyLlama, LLaMA-3B and Mistral-7B, it improves over \glot{} by 2.10 to 6.66 points with positive paired intervals throughout, and it improves over max aggregation, the last token, \adapool{} and \lmada{} in all 36 comparisons with positive intervals. On BERT, RoBERTa and SmolLM2, it improves over the same four methods with positive intervals in 33 of 36 comparisons. The two remaining settings are on BERT, where \glot{} at $K=3$ and mean aggregation at $K=5$ are slightly more accurate, with paired intervals that include zero.

\begin{table}[t]
\centering\small\setlength{\tabcolsep}{5pt}
\caption{\textbf{Majority over $K$ SST-2 sentences.} Test accuracy (\%) $\uparrow$, mean and standard deviation over 16 data draws; for \glot{} and \method{}, at the relation threshold selected on validation data. Within each backbone, methods are listed as existing aggregation methods, natural baselines and \method{}; the highest result in each column of a backbone is shown in \textbf{bold} and the second highest is \underline{underlined}.}
\label{tab:app_sst2agg}
\begin{tabular}{llccc}
\toprule
Backbone & Method $\downarrow$ / $K$ $\rightarrow$ & 3 & 5 & 9 \\
\midrule
\multirow{7}{*}{BERT} & Mean & \underline{73.70}{\footnotesize$\pm$1.8} & \textbf{72.00}{\footnotesize$\pm$2.5} & 69.89{\footnotesize$\pm$2.4} \\
 & Max & 68.73{\footnotesize$\pm$2.0} & 64.98{\footnotesize$\pm$2.0} & 59.53{\footnotesize$\pm$2.3} \\
 & [CLS]/last token & 72.59{\footnotesize$\pm$1.8} & 69.85{\footnotesize$\pm$2.2} & 66.54{\footnotesize$\pm$1.4} \\
 & \adapool{} & 71.04{\footnotesize$\pm$2.0} & 68.78{\footnotesize$\pm$2.8} & 64.89{\footnotesize$\pm$2.8} \\
 & \glot{} & \textbf{74.25}{\footnotesize$\pm$1.8} & 71.46{\footnotesize$\pm$2.9} & \underline{69.95}{\footnotesize$\pm$1.9} \\
\cmidrule(l){2-5}
 & \lmada{} & 71.46{\footnotesize$\pm$1.4} & 67.30{\footnotesize$\pm$2.0} & 64.66{\footnotesize$\pm$1.8} \\
\cmidrule(l){2-5}
 & \ours{} & 73.66{\footnotesize$\pm$2.4} & \underline{71.54}{\footnotesize$\pm$2.0} & \textbf{71.43}{\footnotesize$\pm$2.0} \\
\midrule
\multirow{7}{*}{RoBERTa} & Mean & \underline{73.55}{\footnotesize$\pm$2.7} & \underline{73.08}{\footnotesize$\pm$2.0} & \underline{70.84}{\footnotesize$\pm$2.8} \\
 & Max & 65.14{\footnotesize$\pm$2.5} & 62.70{\footnotesize$\pm$3.0} & 59.08{\footnotesize$\pm$3.0} \\
 & [CLS]/last token & 70.98{\footnotesize$\pm$2.4} & 70.66{\footnotesize$\pm$1.9} & 69.34{\footnotesize$\pm$3.4} \\
 & \adapool{} & 69.43{\footnotesize$\pm$3.4} & 68.19{\footnotesize$\pm$1.9} & 65.61{\footnotesize$\pm$2.3} \\
 & \glot{} & 73.41{\footnotesize$\pm$1.9} & 71.60{\footnotesize$\pm$2.3} & 69.83{\footnotesize$\pm$2.5} \\
\cmidrule(l){2-5}
 & \lmada{} & 71.05{\footnotesize$\pm$2.2} & 70.30{\footnotesize$\pm$2.5} & 67.64{\footnotesize$\pm$2.6} \\
\cmidrule(l){2-5}
 & \ours{} & \textbf{75.28}{\footnotesize$\pm$2.0} & \textbf{75.01}{\footnotesize$\pm$2.3} & \textbf{73.08}{\footnotesize$\pm$2.4} \\
\midrule
\multirow{7}{*}{SmolLM2} & Mean & 70.44{\footnotesize$\pm$2.6} & 69.35{\footnotesize$\pm$2.1} & 69.03{\footnotesize$\pm$2.0} \\
 & Max & 60.95{\footnotesize$\pm$2.8} & 58.04{\footnotesize$\pm$2.8} & 55.34{\footnotesize$\pm$1.8} \\
 & [CLS]/last token & 68.46{\footnotesize$\pm$2.0} & 66.24{\footnotesize$\pm$2.5} & 63.19{\footnotesize$\pm$2.7} \\
 & \adapool{} & 66.73{\footnotesize$\pm$2.5} & 63.73{\footnotesize$\pm$2.9} & 62.14{\footnotesize$\pm$2.7} \\
 & \glot{} & 69.31{\footnotesize$\pm$2.7} & 69.91{\footnotesize$\pm$2.7} & \underline{69.96}{\footnotesize$\pm$2.4} \\
\cmidrule(l){2-5}
 & \lmada{} & \underline{72.88}{\footnotesize$\pm$2.1} & \underline{70.78}{\footnotesize$\pm$2.4} & 68.60{\footnotesize$\pm$3.2} \\
\cmidrule(l){2-5}
 & \ours{} & \textbf{72.99}{\footnotesize$\pm$1.7} & \textbf{70.80}{\footnotesize$\pm$2.8} & \textbf{70.59}{\footnotesize$\pm$2.6} \\
\midrule
\multirow{7}{*}{TinyLlama} & Mean & \underline{74.58}{\footnotesize$\pm$1.9} & \underline{73.64}{\footnotesize$\pm$1.9} & \underline{72.18}{\footnotesize$\pm$1.6} \\
 & Max & 66.96{\footnotesize$\pm$1.9} & 63.35{\footnotesize$\pm$2.3} & 60.39{\footnotesize$\pm$2.2} \\
 & [CLS]/last token & 69.73{\footnotesize$\pm$1.7} & 65.81{\footnotesize$\pm$2.8} & 64.25{\footnotesize$\pm$2.3} \\
 & \adapool{} & 68.59{\footnotesize$\pm$2.1} & 66.89{\footnotesize$\pm$1.7} & 65.23{\footnotesize$\pm$4.5} \\
 & \glot{} & 74.19{\footnotesize$\pm$1.7} & 72.78{\footnotesize$\pm$1.8} & 71.13{\footnotesize$\pm$2.0} \\
\cmidrule(l){2-5}
 & \lmada{} & 71.91{\footnotesize$\pm$2.8} & 69.14{\footnotesize$\pm$2.2} & 68.00{\footnotesize$\pm$2.3} \\
\cmidrule(l){2-5}
 & \ours{} & \textbf{76.54}{\footnotesize$\pm$2.1} & \textbf{74.88}{\footnotesize$\pm$1.9} & \textbf{74.61}{\footnotesize$\pm$1.8} \\
\midrule
\multirow{7}{*}{LLaMA-3B} & Mean & \underline{74.75}{\footnotesize$\pm$1.7} & \underline{73.83}{\footnotesize$\pm$2.0} & \underline{72.55}{\footnotesize$\pm$1.9} \\
 & Max & 69.23{\footnotesize$\pm$2.0} & 66.95{\footnotesize$\pm$2.1} & 63.15{\footnotesize$\pm$2.9} \\
 & [CLS]/last token & 70.81{\footnotesize$\pm$1.7} & 67.00{\footnotesize$\pm$2.2} & 64.64{\footnotesize$\pm$2.4} \\
 & \adapool{} & 71.91{\footnotesize$\pm$2.0} & 69.74{\footnotesize$\pm$2.9} & 68.65{\footnotesize$\pm$3.0} \\
 & \glot{} & 73.93{\footnotesize$\pm$2.0} & 72.54{\footnotesize$\pm$2.7} & 70.30{\footnotesize$\pm$2.6} \\
\cmidrule(l){2-5}
 & \lmada{} & 73.89{\footnotesize$\pm$2.7} & 70.81{\footnotesize$\pm$2.5} & 68.83{\footnotesize$\pm$2.3} \\
\cmidrule(l){2-5}
 & \ours{} & \textbf{77.65}{\footnotesize$\pm$2.7} & \textbf{76.26}{\footnotesize$\pm$2.1} & \textbf{74.84}{\footnotesize$\pm$1.6} \\
\midrule
\multirow{7}{*}{Mistral-7B} & Mean & \underline{74.29}{\footnotesize$\pm$1.4} & \underline{73.20}{\footnotesize$\pm$1.8} & \underline{71.89}{\footnotesize$\pm$2.1} \\
 & Max & 67.64{\footnotesize$\pm$1.8} & 66.43{\footnotesize$\pm$2.4} & 63.14{\footnotesize$\pm$2.4} \\
 & [CLS]/last token & 68.14{\footnotesize$\pm$2.1} & 64.94{\footnotesize$\pm$2.5} & 62.04{\footnotesize$\pm$2.8} \\
 & \adapool{} & 73.35{\footnotesize$\pm$1.6} & 72.20{\footnotesize$\pm$2.1} & 68.48{\footnotesize$\pm$2.2} \\
 & \glot{} & 73.08{\footnotesize$\pm$1.6} & 69.93{\footnotesize$\pm$1.7} & 67.93{\footnotesize$\pm$2.2} \\
\cmidrule(l){2-5}
 & \lmada{} & 74.19{\footnotesize$\pm$2.0} & 70.89{\footnotesize$\pm$2.0} & 70.24{\footnotesize$\pm$2.8} \\
\cmidrule(l){2-5}
 & \ours{} & \textbf{77.85}{\footnotesize$\pm$2.4} & \textbf{76.54}{\footnotesize$\pm$2.3} & \textbf{74.59}{\footnotesize$\pm$2.2} \\
\bottomrule
\end{tabular}
\end{table}

\textbf{Target-specific reviews.} On TinyLlama, LLaMA-3B and Mistral-7B, \method{} achieves the highest accuracy in all nine settings (Table~\ref{tab:app_yelp}). On BERT, RoBERTa and SmolLM2, this task remains challenging for all compared methods, which stay close to chance level (at most 57.41\%); we therefore view target-specific reviews as an open challenge for these backbones.

\begin{table}[t]
\centering\small\setlength{\tabcolsep}{4pt}
\caption{\textbf{target-specific review aggregation with $K$ reviews per business.} Test accuracy (\%) $\uparrow$, mean and standard deviation over eight data seeds. Within each backbone, methods are listed as existing aggregation methods, natural baselines and \method{}; a dash marks a configuration without a complete eight-seed run. Within each backbone, the highest result in each column is shown in \textbf{bold} and the second highest is \underline{underlined}.}
\label{tab:app_yelp}
\begin{tabular}{ll*{3}{c}}
\toprule
Backbone & Method $\downarrow$ / $K$ $\rightarrow$ & 3 & 5 & 7 \\
\midrule
\multirow{7}{*}{BERT} & Mean & 49.58{\footnotesize$\pm$1.3} & 50.69{\footnotesize$\pm$1.1} & 50.43{\footnotesize$\pm$1.1} \\
 & Max & 49.56{\footnotesize$\pm$0.9} & 50.04{\footnotesize$\pm$1.3} & 49.91{\footnotesize$\pm$1.1} \\
 & [CLS]/last token & \underline{50.59}{\footnotesize$\pm$1.2} & 49.89{\footnotesize$\pm$1.9} & 49.75{\footnotesize$\pm$1.1} \\
 & \adapool{} & 49.94{\footnotesize$\pm$1.6} & 50.34{\footnotesize$\pm$1.2} & \underline{50.50}{\footnotesize$\pm$1.5} \\
 & \glot{} & 49.79{\footnotesize$\pm$1.4} & \underline{50.85}{\footnotesize$\pm$1.2} & 50.06{\footnotesize$\pm$1.0} \\
\cmidrule(l){2-5}
 & \lmada{} & \textbf{50.86}{\footnotesize$\pm$1.5} & 50.25{\footnotesize$\pm$1.5} & \textbf{50.98}{\footnotesize$\pm$1.3} \\
\cmidrule(l){2-5}
 & \ours{} & 49.98{\footnotesize$\pm$0.9} & \textbf{51.19}{\footnotesize$\pm$1.8} & 49.18{\footnotesize$\pm$0.8} \\
\midrule
\multirow{7}{*}{RoBERTa} & Mean & 49.96{\footnotesize$\pm$0.5} & 50.65{\footnotesize$\pm$1.9} & 50.90{\footnotesize$\pm$1.3} \\
 & Max & 50.09{\footnotesize$\pm$1.4} & \underline{50.96}{\footnotesize$\pm$1.2} & 49.43{\footnotesize$\pm$1.4} \\
 & [CLS]/last token & 49.73{\footnotesize$\pm$2.1} & 49.96{\footnotesize$\pm$1.6} & 50.41{\footnotesize$\pm$0.8} \\
 & \adapool{} & 50.40{\footnotesize$\pm$1.3} & \textbf{51.30}{\footnotesize$\pm$1.0} & 50.45{\footnotesize$\pm$1.6} \\
 & \glot{} & 52.01{\footnotesize$\pm$4.1} & 50.95{\footnotesize$\pm$1.9} & 52.79{\footnotesize$\pm$2.1} \\
\cmidrule(l){2-5}
 & \lmada{} & \textbf{53.73}{\footnotesize$\pm$8.3} & 49.71{\footnotesize$\pm$1.7} & \underline{53.23}{\footnotesize$\pm$5.2} \\
\cmidrule(l){2-5}
 & \ours{} & \underline{53.46}{\footnotesize$\pm$1.4} & 50.49{\footnotesize$\pm$1.2} & \textbf{57.19}{\footnotesize$\pm$2.1} \\
\midrule
\multirow{7}{*}{SmolLM2} & Mean & 49.26{\footnotesize$\pm$1.6} & 50.58{\footnotesize$\pm$1.4} & 49.88{\footnotesize$\pm$1.3} \\
 & Max & 50.44{\footnotesize$\pm$1.3} & 50.19{\footnotesize$\pm$1.1} & 50.33{\footnotesize$\pm$0.9} \\
 & [CLS]/last token & 49.89{\footnotesize$\pm$1.8} & 50.34{\footnotesize$\pm$1.6} & 49.43{\footnotesize$\pm$1.6} \\
 & \adapool{} & 49.90{\footnotesize$\pm$1.3} & 49.86{\footnotesize$\pm$1.0} & 49.73{\footnotesize$\pm$1.9} \\
 & \glot{} & 49.73{\footnotesize$\pm$1.3} & 50.19{\footnotesize$\pm$1.7} & 49.14{\footnotesize$\pm$1.0} \\
\cmidrule(l){2-5}
 & \lmada{} & \underline{51.03}{\footnotesize$\pm$1.7} & \underline{51.34}{\footnotesize$\pm$1.6} & \underline{50.54}{\footnotesize$\pm$1.3} \\
\cmidrule(l){2-5}
 & \ours{} & \textbf{54.66}{\footnotesize$\pm$4.9} & \textbf{57.41}{\footnotesize$\pm$3.9} & \textbf{57.38}{\footnotesize$\pm$5.9} \\
\midrule
\multirow{7}{*}{TinyLlama} & Mean & 51.26{\footnotesize$\pm$1.8} & 50.76{\footnotesize$\pm$1.8} & 50.80{\footnotesize$\pm$1.1} \\
 & Max & 49.60{\footnotesize$\pm$1.1} & 50.69{\footnotesize$\pm$1.0} & 49.85{\footnotesize$\pm$1.2} \\
 & [CLS]/last token & 50.68{\footnotesize$\pm$1.0} & 49.93{\footnotesize$\pm$2.2} & 49.93{\footnotesize$\pm$1.1} \\
 & \adapool{} & 50.76{\footnotesize$\pm$1.0} & 50.44{\footnotesize$\pm$1.4} & 49.66{\footnotesize$\pm$1.3} \\
 & \glot{} & \underline{66.71}{\footnotesize$\pm$4.7} & \underline{65.19}{\footnotesize$\pm$13.2} & \underline{81.85}{\footnotesize$\pm$5.4} \\
\cmidrule(l){2-5}
 & \lmada{} & 56.45{\footnotesize$\pm$9.2} & 59.31{\footnotesize$\pm$14.5} & 62.78{\footnotesize$\pm$16.1} \\
\cmidrule(l){2-5}
 & \ours{} & \textbf{87.48}{\footnotesize$\pm$1.1} & \textbf{87.83}{\footnotesize$\pm$2.0} & \textbf{89.54}{\footnotesize$\pm$0.6} \\
\midrule
\multirow{7}{*}{LLaMA-3B} & Mean & 50.78{\footnotesize$\pm$1.1} & 50.28{\footnotesize$\pm$1.9} & 49.99{\footnotesize$\pm$1.5} \\
 & Max & 48.70{\footnotesize$\pm$1.5} & 49.90{\footnotesize$\pm$1.3} & 49.48{\footnotesize$\pm$0.8} \\
 & [CLS]/last token & 49.50{\footnotesize$\pm$0.9} & 50.66{\footnotesize$\pm$1.5} & 49.70{\footnotesize$\pm$0.7} \\
 & \adapool{} & 50.76{\footnotesize$\pm$1.8} & 49.46{\footnotesize$\pm$1.4} & 49.65{\footnotesize$\pm$1.4} \\
 & \glot{} & 56.90{\footnotesize$\pm$8.6} & 52.76{\footnotesize$\pm$5.9} & 50.60{\footnotesize$\pm$4.4} \\
\cmidrule(l){2-5}
 & \lmada{} & \underline{72.40}{\footnotesize$\pm$4.1} & \underline{73.90}{\footnotesize$\pm$4.6} & \underline{75.58}{\footnotesize$\pm$1.6} \\
\cmidrule(l){2-5}
 & \ours{} & \textbf{93.04}{\footnotesize$\pm$0.7} & \textbf{92.04}{\footnotesize$\pm$0.8} & \textbf{92.09}{\footnotesize$\pm$0.6} \\
\midrule
\multirow{7}{*}{Mistral-7B} & Mean & 52.93{\footnotesize$\pm$1.9} & 53.41{\footnotesize$\pm$1.5} & 52.56{\footnotesize$\pm$2.2} \\
 & Max & 51.11{\footnotesize$\pm$1.0} & 49.38{\footnotesize$\pm$1.3} & 51.10{\footnotesize$\pm$0.7} \\
 & [CLS]/last token & 51.20{\footnotesize$\pm$2.0} & 51.24{\footnotesize$\pm$1.7} & 51.91{\footnotesize$\pm$1.9} \\
 & \adapool{} & 51.73{\footnotesize$\pm$1.2} & 51.21{\footnotesize$\pm$1.8} & 50.04{\footnotesize$\pm$1.9} \\
 & \glot{} & 50.51{\footnotesize$\pm$1.5} & 51.11{\footnotesize$\pm$1.5} & 53.59{\footnotesize$\pm$10.6} \\
\cmidrule(l){2-5}
 & \lmada{} & \underline{79.35}{\footnotesize$\pm$2.6} & \underline{81.83}{\footnotesize$\pm$1.1} & \underline{83.54}{\footnotesize$\pm$1.2} \\
\cmidrule(l){2-5}
 & \ours{} & \textbf{94.10}{\footnotesize$\pm$1.2} & \textbf{93.59}{\footnotesize$\pm$0.9} & \textbf{94.13}{\footnotesize$\pm$0.7} \\
\bottomrule
\end{tabular}
\end{table}

\textbf{Aspect majority and aspect sentiment.} On aspect majority (Table~\ref{tab:app_mams}), \method{} improves over \glot{} with positive intervals in 15 of 18 settings and over \lmada{} in 16. On aspect sentiment, \method{} achieves the highest accuracy on all six backbones (Table~\ref{tab:app_atsa}).

\begin{table}[t]
\centering\small\setlength{\tabcolsep}{4pt}
\caption{\textbf{Aspect majority over $K$ MAMS sentences.} Test accuracy (\%) $\uparrow$, mean and standard deviation over eight data seeds. Within each backbone, methods are listed as existing aggregation methods, natural baselines and \method{}; a dash marks a configuration without a complete eight-seed run. Within each backbone, the highest result in each column is shown in \textbf{bold} and the second highest is \underline{underlined}.}
\label{tab:app_mams}
\begin{tabular}{ll*{3}{c}}
\toprule
Backbone & Method $\downarrow$ / $K$ $\rightarrow$ & 1 & 3 & 5 \\
\midrule
\multirow{7}{*}{BERT} & Mean & 82.50{\footnotesize$\pm$1.4} & 76.31{\footnotesize$\pm$1.3} & 76.58{\footnotesize$\pm$1.0} \\
 & Max & 80.25{\footnotesize$\pm$1.4} & 72.93{\footnotesize$\pm$1.3} & 71.71{\footnotesize$\pm$1.8} \\
 & [CLS]/last token & 84.05{\footnotesize$\pm$1.0} & 74.10{\footnotesize$\pm$1.6} & 73.54{\footnotesize$\pm$1.2} \\
 & \adapool{} & 82.40{\footnotesize$\pm$2.2} & 74.68{\footnotesize$\pm$1.2} & 74.61{\footnotesize$\pm$1.6} \\
 & \glot{} & \textbf{84.48}{\footnotesize$\pm$1.6} & \underline{77.33}{\footnotesize$\pm$1.9} & \underline{78.11}{\footnotesize$\pm$1.2} \\
\cmidrule(l){2-5}
 & \lmada{} & 83.10{\footnotesize$\pm$1.1} & 73.51{\footnotesize$\pm$2.3} & 73.68{\footnotesize$\pm$1.4} \\
\cmidrule(l){2-5}
 & \ours{} & \underline{84.09}{\footnotesize$\pm$1.9} & \textbf{79.34}{\footnotesize$\pm$1.4} & \textbf{79.83}{\footnotesize$\pm$2.0} \\
\midrule
\multirow{7}{*}{RoBERTa} & Mean & 81.69{\footnotesize$\pm$2.2} & 76.88{\footnotesize$\pm$1.1} & 76.58{\footnotesize$\pm$1.2} \\
 & Max & 76.50{\footnotesize$\pm$1.9} & 71.31{\footnotesize$\pm$1.6} & 69.69{\footnotesize$\pm$1.3} \\
 & [CLS]/last token & 80.89{\footnotesize$\pm$1.5} & 75.41{\footnotesize$\pm$1.6} & 75.23{\footnotesize$\pm$1.0} \\
 & \adapool{} & 81.10{\footnotesize$\pm$2.5} & 73.66{\footnotesize$\pm$1.0} & 72.28{\footnotesize$\pm$2.3} \\
 & \glot{} & \underline{84.93}{\footnotesize$\pm$2.4} & \underline{79.15}{\footnotesize$\pm$0.7} & \underline{79.05}{\footnotesize$\pm$0.9} \\
\cmidrule(l){2-5}
 & \lmada{} & 84.88{\footnotesize$\pm$0.7} & 75.20{\footnotesize$\pm$2.2} & 74.93{\footnotesize$\pm$1.8} \\
\cmidrule(l){2-5}
 & \ours{} & \textbf{85.75}{\footnotesize$\pm$1.7} & \textbf{80.90}{\footnotesize$\pm$1.4} & \textbf{81.38}{\footnotesize$\pm$1.4} \\
\midrule
\multirow{7}{*}{SmolLM2} & Mean & 80.39{\footnotesize$\pm$2.3} & 75.83{\footnotesize$\pm$0.9} & 76.25{\footnotesize$\pm$1.5} \\
 & Max & 78.61{\footnotesize$\pm$1.9} & 70.01{\footnotesize$\pm$1.1} & 69.13{\footnotesize$\pm$2.3} \\
 & [CLS]/last token & 83.35{\footnotesize$\pm$1.6} & 72.93{\footnotesize$\pm$1.1} & 71.00{\footnotesize$\pm$1.0} \\
 & \adapool{} & 83.28{\footnotesize$\pm$1.9} & 75.65{\footnotesize$\pm$1.5} & 74.21{\footnotesize$\pm$1.9} \\
 & \glot{} & 83.23{\footnotesize$\pm$1.4} & 75.59{\footnotesize$\pm$1.5} & \underline{76.85}{\footnotesize$\pm$1.9} \\
\cmidrule(l){2-5}
 & \lmada{} & \underline{84.55}{\footnotesize$\pm$2.3} & \underline{77.04}{\footnotesize$\pm$1.6} & 76.31{\footnotesize$\pm$0.9} \\
\cmidrule(l){2-5}
 & \ours{} & \textbf{85.74}{\footnotesize$\pm$0.9} & \textbf{78.44}{\footnotesize$\pm$1.6} & \textbf{78.96}{\footnotesize$\pm$0.9} \\
\midrule
\multirow{7}{*}{TinyLlama} & Mean & 84.24{\footnotesize$\pm$2.1} & \underline{78.36}{\footnotesize$\pm$1.0} & \underline{78.86}{\footnotesize$\pm$1.4} \\
 & Max & 80.46{\footnotesize$\pm$2.0} & 74.51{\footnotesize$\pm$0.8} & 72.74{\footnotesize$\pm$1.1} \\
 & [CLS]/last token & 83.21{\footnotesize$\pm$1.0} & 74.74{\footnotesize$\pm$1.4} & 72.59{\footnotesize$\pm$1.1} \\
 & \adapool{} & 84.90{\footnotesize$\pm$2.3} & 77.19{\footnotesize$\pm$1.6} & 76.41{\footnotesize$\pm$0.9} \\
 & \glot{} & 85.31{\footnotesize$\pm$2.9} & 78.24{\footnotesize$\pm$1.4} & 78.38{\footnotesize$\pm$1.5} \\
\cmidrule(l){2-5}
 & \lmada{} & \underline{85.43}{\footnotesize$\pm$2.0} & 75.51{\footnotesize$\pm$1.8} & 75.95{\footnotesize$\pm$1.7} \\
\cmidrule(l){2-5}
 & \ours{} & \textbf{86.73}{\footnotesize$\pm$1.8} & \textbf{80.19}{\footnotesize$\pm$1.7} & \textbf{80.19}{\footnotesize$\pm$1.2} \\
\midrule
\multirow{7}{*}{LLaMA-3B} & Mean & 85.36{\footnotesize$\pm$1.9} & 78.01{\footnotesize$\pm$0.8} & 78.24{\footnotesize$\pm$1.3} \\
 & Max & 81.75{\footnotesize$\pm$2.5} & 75.06{\footnotesize$\pm$1.6} & 74.56{\footnotesize$\pm$0.8} \\
 & [CLS]/last token & 83.09{\footnotesize$\pm$2.3} & 75.60{\footnotesize$\pm$1.3} & 73.88{\footnotesize$\pm$1.1} \\
 & \adapool{} & \underline{85.94}{\footnotesize$\pm$2.6} & 78.09{\footnotesize$\pm$1.8} & 77.26{\footnotesize$\pm$1.9} \\
 & \glot{} & 85.20{\footnotesize$\pm$1.1} & \underline{79.24}{\footnotesize$\pm$1.2} & \underline{78.26}{\footnotesize$\pm$1.1} \\
\cmidrule(l){2-5}
 & \lmada{} & 84.14{\footnotesize$\pm$2.1} & 78.16{\footnotesize$\pm$1.4} & 77.09{\footnotesize$\pm$1.3} \\
\cmidrule(l){2-5}
 & \ours{} & \textbf{86.51}{\footnotesize$\pm$1.9} & \textbf{81.00}{\footnotesize$\pm$1.8} & \textbf{81.44}{\footnotesize$\pm$0.9} \\
\midrule
\multirow{7}{*}{Mistral-7B} & Mean & 84.43{\footnotesize$\pm$2.1} & 77.80{\footnotesize$\pm$1.7} & 78.08{\footnotesize$\pm$1.5} \\
 & Max & 83.50{\footnotesize$\pm$2.2} & 75.46{\footnotesize$\pm$1.3} & 75.16{\footnotesize$\pm$0.7} \\
 & [CLS]/last token & 82.10{\footnotesize$\pm$2.5} & 72.34{\footnotesize$\pm$1.5} & 71.61{\footnotesize$\pm$1.6} \\
 & \adapool{} & \underline{84.78}{\footnotesize$\pm$3.4} & 75.91{\footnotesize$\pm$1.5} & 76.05{\footnotesize$\pm$1.5} \\
 & \glot{} & 84.70{\footnotesize$\pm$1.8} & 77.68{\footnotesize$\pm$1.0} & 77.50{\footnotesize$\pm$1.1} \\
\cmidrule(l){2-5}
 & \lmada{} & 83.86{\footnotesize$\pm$3.1} & \underline{77.96}{\footnotesize$\pm$1.7} & \underline{78.38}{\footnotesize$\pm$1.2} \\
\cmidrule(l){2-5}
 & \ours{} & \textbf{87.01}{\footnotesize$\pm$1.9} & \textbf{80.83}{\footnotesize$\pm$1.3} & \textbf{80.89}{\footnotesize$\pm$1.8} \\
\bottomrule
\end{tabular}
\end{table}

\begin{table}[t]
\centering\small\setlength{\tabcolsep}{5pt}
\caption{\textbf{Aspect-term sentiment classification on MAMS.} Test accuracy (\%) $\uparrow$, mean and standard deviation over eight data-order seeds on the official splits. The highest result in each column is shown in \textbf{bold} and the second highest is \underline{underlined}.}
\label{tab:app_atsa}
\begin{tabular}{l*{6}{c}}
\toprule
Method $\downarrow$ / Backbone $\rightarrow$ & BERT & RoBERTa & SmolLM2 & TinyLlama & LLaMA-3B & Mistral-7B \\
\midrule
\tablegroup{7}{Existing Aggregation Methods}
\tablemethod{Mean} & 56.49{\footnotesize$\pm$0.4} & 55.19{\footnotesize$\pm$0.5} & 59.71{\footnotesize$\pm$0.6} & 64.54{\footnotesize$\pm$1.0} & 64.41{\footnotesize$\pm$0.8} & 64.98{\footnotesize$\pm$0.7} \\
\tablemethod{Max} & 53.54{\footnotesize$\pm$0.8} & 53.27{\footnotesize$\pm$0.8} & 54.77{\footnotesize$\pm$0.5} & 58.84{\footnotesize$\pm$0.8} & 61.17{\footnotesize$\pm$0.6} & 59.56{\footnotesize$\pm$1.5} \\
\tablemethod{[CLS]/last token} & 58.36{\footnotesize$\pm$0.3} & 56.39{\footnotesize$\pm$0.8} & 57.43{\footnotesize$\pm$0.7} & 59.26{\footnotesize$\pm$1.1} & 59.83{\footnotesize$\pm$1.1} & 58.30{\footnotesize$\pm$0.7} \\
\tablemethod{\adapool{}} & 72.22{\footnotesize$\pm$0.6} & 72.76{\footnotesize$\pm$1.5} & 66.84{\footnotesize$\pm$0.9} & 71.44{\footnotesize$\pm$0.7} & 69.68{\footnotesize$\pm$0.7} & 70.11{\footnotesize$\pm$0.7} \\
\tablemethod{\glot{}} & 72.79{\footnotesize$\pm$0.5} & 74.68{\footnotesize$\pm$0.7} & 69.27{\footnotesize$\pm$0.5} & 71.53{\footnotesize$\pm$0.6} & 70.67{\footnotesize$\pm$0.9} & 69.66{\footnotesize$\pm$0.8} \\
\midrule
\tablegroup{7}{Natural Baselines}
\tablemethod{\lmada{}} & \underline{75.51}{\footnotesize$\pm$0.5} & \underline{77.59}{\footnotesize$\pm$0.7} & \underline{73.37}{\footnotesize$\pm$0.5} & \underline{74.51}{\footnotesize$\pm$0.9} & \underline{77.45}{\footnotesize$\pm$0.7} & \underline{76.20}{\footnotesize$\pm$0.8} \\
\midrule
\tablemethod{\ours{}} & \textbf{77.49}{\footnotesize$\pm$0.6} & \textbf{78.97}{\footnotesize$\pm$0.6} & \textbf{74.55}{\footnotesize$\pm$1.1} & \textbf{78.66}{\footnotesize$\pm$0.4} & \textbf{79.30}{\footnotesize$\pm$0.5} & \textbf{79.88}{\footnotesize$\pm$1.3} \\
\bottomrule
\end{tabular}
\end{table}

\textbf{Kinship and counting.} On kinship, \method{} achieves the highest accuracy in all 18 settings (Table~\ref{tab:app_clutrr}), improving over \glot{}, which is already strong on this task. On counting, \method{} achieves the highest accuracy in all twelve settings (Table~\ref{tab:app_count}). A reference that classifies each review with a probe and then counts reaches 62.50 to 84.20\% at $K=5$ and 47.40 to 75.60\% at $K=9$, which leaves room for future aggregation methods. For \method{}, validation selects a softmax readout in all twelve settings over a sigmoid readout that sums the weighted tokens.

\begin{table}[t]
\centering\small\setlength{\tabcolsep}{4pt}
\caption{\textbf{Kinship classification on CLUTRR by number of hops.} Test accuracy (\%) $\uparrow$, mean and standard deviation over eight data seeds. Within each backbone, methods are listed as existing aggregation methods, natural baselines and \method{}; a dash marks a configuration without a complete eight-seed run. Within each backbone, the highest result in each column is shown in \textbf{bold} and the second highest is \underline{underlined}.\ The task is same-hop kinship classification from a frozen representation: training and test use different stories with the same number of hops.}
\label{tab:app_clutrr}
\begin{tabular}{ll*{3}{c}}
\toprule
Backbone & Method $\downarrow$ / Hops $\rightarrow$ & 2 & 3 & 4 \\
\midrule
\multirow{7}{*}{BERT} & Mean & 30.74{\footnotesize$\pm$0.6} & 24.37{\footnotesize$\pm$0.6} & 22.64{\footnotesize$\pm$0.2} \\
 & Max & 30.74{\footnotesize$\pm$1.2} & 22.02{\footnotesize$\pm$1.2} & 25.47{\footnotesize$\pm$1.2} \\
 & [CLS]/last token & 24.56{\footnotesize$\pm$0.9} & 19.91{\footnotesize$\pm$0.8} & 19.48{\footnotesize$\pm$0.5} \\
 & \adapool{} & 50.89{\footnotesize$\pm$0.8} & 49.65{\footnotesize$\pm$0.6} & 50.30{\footnotesize$\pm$3.3} \\
 & \glot{} & \underline{91.69}{\footnotesize$\pm$0.8} & \underline{87.80}{\footnotesize$\pm$1.8} & \underline{91.23}{\footnotesize$\pm$1.1} \\
\cmidrule(l){2-5}
 & \lmada{} & 55.30{\footnotesize$\pm$2.2} & 55.61{\footnotesize$\pm$0.8} & 61.78{\footnotesize$\pm$0.5} \\
\cmidrule(l){2-5}
 & \ours{} & \textbf{94.23}{\footnotesize$\pm$1.5} & \textbf{93.64}{\footnotesize$\pm$0.3} & \textbf{94.28}{\footnotesize$\pm$0.4} \\
\midrule
\multirow{7}{*}{RoBERTa} & Mean & 28.21{\footnotesize$\pm$0.2} & 19.99{\footnotesize$\pm$0.2} & 18.41{\footnotesize$\pm$0.6} \\
 & Max & 26.45{\footnotesize$\pm$1.0} & 15.23{\footnotesize$\pm$1.1} & 14.44{\footnotesize$\pm$0.9} \\
 & [CLS]/last token & 23.64{\footnotesize$\pm$0.5} & 15.86{\footnotesize$\pm$0.1} & 17.47{\footnotesize$\pm$0.3} \\
 & \adapool{} & 47.46{\footnotesize$\pm$0.5} & 43.74{\footnotesize$\pm$2.6} & 40.01{\footnotesize$\pm$1.2} \\
 & \glot{} & \underline{81.93}{\footnotesize$\pm$2.1} & \underline{72.04}{\footnotesize$\pm$3.2} & \underline{76.54}{\footnotesize$\pm$1.5} \\
\cmidrule(l){2-5}
 & \lmada{} & 52.91{\footnotesize$\pm$6.7} & 49.90{\footnotesize$\pm$0.5} & 50.75{\footnotesize$\pm$0.7} \\
\cmidrule(l){2-5}
 & \ours{} & \textbf{94.28}{\footnotesize$\pm$2.0} & \textbf{91.01}{\footnotesize$\pm$2.3} & \textbf{91.82}{\footnotesize$\pm$0.8} \\
\midrule
\multirow{7}{*}{SmolLM2} & Mean & 41.22{\footnotesize$\pm$0.3} & 34.94{\footnotesize$\pm$0.5} & 36.28{\footnotesize$\pm$0.6} \\
 & Max & 31.53{\footnotesize$\pm$0.6} & 22.29{\footnotesize$\pm$0.5} & 26.19{\footnotesize$\pm$0.8} \\
 & [CLS]/last token & 43.54{\footnotesize$\pm$0.5} & 32.79{\footnotesize$\pm$0.7} & 30.64{\footnotesize$\pm$0.9} \\
 & \adapool{} & 56.80{\footnotesize$\pm$1.0} & 51.55{\footnotesize$\pm$1.1} & 71.72{\footnotesize$\pm$0.7} \\
 & \glot{} & 64.42{\footnotesize$\pm$1.4} & 72.97{\footnotesize$\pm$2.6} & 85.44{\footnotesize$\pm$2.8} \\
\cmidrule(l){2-5}
 & \lmada{} & \underline{86.44}{\footnotesize$\pm$1.0} & \underline{78.21}{\footnotesize$\pm$0.5} & \underline{88.17}{\footnotesize$\pm$0.5} \\
\cmidrule(l){2-5}
 & \ours{} & \textbf{87.13}{\footnotesize$\pm$1.0} & \textbf{89.53}{\footnotesize$\pm$0.9} & \textbf{92.77}{\footnotesize$\pm$0.7} \\
\midrule
\multirow{7}{*}{TinyLlama} & Mean & 55.18{\footnotesize$\pm$1.0} & 46.24{\footnotesize$\pm$0.5} & 45.53{\footnotesize$\pm$0.9} \\
 & Max & 43.12{\footnotesize$\pm$2.6} & 27.30{\footnotesize$\pm$1.5} & 31.49{\footnotesize$\pm$1.2} \\
 & [CLS]/last token & 50.15{\footnotesize$\pm$1.1} & 40.68{\footnotesize$\pm$0.9} & 36.36{\footnotesize$\pm$0.8} \\
 & \adapool{} & 67.83{\footnotesize$\pm$1.0} & 80.46{\footnotesize$\pm$2.6} & 86.11{\footnotesize$\pm$2.7} \\
 & \glot{} & \underline{83.21}{\footnotesize$\pm$2.1} & \underline{90.66}{\footnotesize$\pm$1.2} & \underline{90.41}{\footnotesize$\pm$0.6} \\
\cmidrule(l){2-5}
 & \lmada{} & 73.94{\footnotesize$\pm$3.7} & 73.65{\footnotesize$\pm$2.1} & 78.13{\footnotesize$\pm$4.6} \\
\cmidrule(l){2-5}
 & \ours{} & \textbf{95.09}{\footnotesize$\pm$2.1} & \textbf{93.46}{\footnotesize$\pm$2.6} & \textbf{92.67}{\footnotesize$\pm$0.9} \\
\midrule
\multirow{7}{*}{LLaMA-3B} & Mean & 60.53{\footnotesize$\pm$1.0} & 45.97{\footnotesize$\pm$1.3} & 47.37{\footnotesize$\pm$1.5} \\
 & Max & 53.97{\footnotesize$\pm$1.3} & 43.14{\footnotesize$\pm$2.0} & 44.36{\footnotesize$\pm$2.3} \\
 & [CLS]/last token & 56.83{\footnotesize$\pm$0.7} & 43.26{\footnotesize$\pm$1.4} & 37.15{\footnotesize$\pm$1.3} \\
 & \adapool{} & 78.65{\footnotesize$\pm$3.6} & 85.60{\footnotesize$\pm$5.0} & 85.34{\footnotesize$\pm$2.5} \\
 & \glot{} & \underline{85.53}{\footnotesize$\pm$2.6} & \underline{88.85}{\footnotesize$\pm$1.3} & \underline{89.76}{\footnotesize$\pm$2.2} \\
\cmidrule(l){2-5}
 & \lmada{} & 55.30{\footnotesize$\pm$1.0} & 41.33{\footnotesize$\pm$0.7} & 64.41{\footnotesize$\pm$5.4} \\
\cmidrule(l){2-5}
 & \ours{} & \textbf{98.74}{\footnotesize$\pm$0.7} & \textbf{94.59}{\footnotesize$\pm$1.0} & \textbf{94.53}{\footnotesize$\pm$1.0} \\
\midrule
\multirow{7}{*}{Mistral-7B} & Mean & 79.61{\footnotesize$\pm$1.0} & 55.69{\footnotesize$\pm$1.2} & 55.72{\footnotesize$\pm$1.0} \\
 & Max & 62.11{\footnotesize$\pm$3.5} & 44.36{\footnotesize$\pm$1.7} & 45.83{\footnotesize$\pm$2.5} \\
 & [CLS]/last token & 61.88{\footnotesize$\pm$1.4} & 46.69{\footnotesize$\pm$1.6} & 43.56{\footnotesize$\pm$1.7} \\
 & \adapool{} & 92.95{\footnotesize$\pm$1.9} & 89.23{\footnotesize$\pm$1.0} & 91.20{\footnotesize$\pm$1.0} \\
 & \glot{} & \underline{94.35}{\footnotesize$\pm$1.1} & \underline{91.41}{\footnotesize$\pm$1.0} & \underline{92.52}{\footnotesize$\pm$1.4} \\
\cmidrule(l){2-5}
 & \lmada{} & 78.92{\footnotesize$\pm$4.1} & 83.99{\footnotesize$\pm$5.3} & 84.44{\footnotesize$\pm$6.0} \\
\cmidrule(l){2-5}
 & \ours{} & \textbf{99.01}{\footnotesize$\pm$0.4} & \textbf{96.32}{\footnotesize$\pm$1.1} & \textbf{96.79}{\footnotesize$\pm$0.5} \\
\bottomrule
\end{tabular}
\end{table}

\begin{table}[t]
\centering\small\setlength{\tabcolsep}{4pt}
\caption{\textbf{Counting positive reviews among at most $K$ reviews.} Test accuracy (\%) $\uparrow$, mean and standard deviation over eight data seeds. Within each backbone, methods are listed as existing aggregation methods, natural baselines and \method{}; a dash marks a configuration without a complete eight-seed run. Within each backbone, the highest result in each column is shown in \textbf{bold} and the second highest is \underline{underlined}.}
\label{tab:app_count}
\begin{tabular}{ll*{2}{c}}
\toprule
Backbone & Method $\downarrow$ / $K$ $\rightarrow$ & 5 & 9 \\
\midrule
\multirow{7}{*}{BERT} & Mean & 40.13{\footnotesize$\pm$1.3} & 24.76{\footnotesize$\pm$0.8} \\
 & Max & 33.10{\footnotesize$\pm$1.3} & 18.43{\footnotesize$\pm$1.1} \\
 & [CLS]/last token & 36.61{\footnotesize$\pm$1.9} & 24.63{\footnotesize$\pm$1.4} \\
 & \adapool{} & 42.86{\footnotesize$\pm$1.3} & 29.66{\footnotesize$\pm$1.5} \\
 & \glot{} & 45.88{\footnotesize$\pm$2.1} & \underline{31.84}{\footnotesize$\pm$1.4} \\
\cmidrule(l){2-4}
 & \lmada{} & \underline{46.39}{\footnotesize$\pm$1.5} & 30.23{\footnotesize$\pm$0.9} \\
\cmidrule(l){2-4}
 & \ours{} & \textbf{55.26}{\footnotesize$\pm$1.2} & \textbf{40.06}{\footnotesize$\pm$1.0} \\
\midrule
\multirow{7}{*}{RoBERTa} & Mean & 42.03{\footnotesize$\pm$1.0} & 27.65{\footnotesize$\pm$0.8} \\
 & Max & 32.35{\footnotesize$\pm$2.0} & 18.93{\footnotesize$\pm$0.8} \\
 & [CLS]/last token & 38.53{\footnotesize$\pm$1.2} & 26.05{\footnotesize$\pm$0.9} \\
 & \adapool{} & 47.66{\footnotesize$\pm$2.4} & 31.06{\footnotesize$\pm$1.9} \\
 & \glot{} & \underline{53.53}{\footnotesize$\pm$1.5} & \underline{37.96}{\footnotesize$\pm$2.3} \\
\cmidrule(l){2-4}
 & \lmada{} & 50.28{\footnotesize$\pm$2.7} & 31.36{\footnotesize$\pm$1.3} \\
\cmidrule(l){2-4}
 & \ours{} & \textbf{59.88}{\footnotesize$\pm$2.0} & \textbf{42.94}{\footnotesize$\pm$1.1} \\
\midrule
\multirow{7}{*}{SmolLM2} & Mean & 39.10{\footnotesize$\pm$1.5} & 24.35{\footnotesize$\pm$1.1} \\
 & Max & 27.21{\footnotesize$\pm$1.4} & 15.64{\footnotesize$\pm$1.2} \\
 & [CLS]/last token & 37.06{\footnotesize$\pm$0.7} & 21.81{\footnotesize$\pm$1.6} \\
 & \adapool{} & 22.60{\footnotesize$\pm$1.1} & 21.16{\footnotesize$\pm$1.4} \\
 & \glot{} & 44.58{\footnotesize$\pm$1.9} & 28.61{\footnotesize$\pm$1.2} \\
\cmidrule(l){2-4}
 & \lmada{} & \underline{49.29}{\footnotesize$\pm$1.8} & \underline{30.86}{\footnotesize$\pm$1.2} \\
\cmidrule(l){2-4}
 & \ours{} & \textbf{51.55}{\footnotesize$\pm$1.2} & \textbf{35.68}{\footnotesize$\pm$1.4} \\
\midrule
\multirow{7}{*}{TinyLlama} & Mean & 45.95{\footnotesize$\pm$0.9} & 28.96{\footnotesize$\pm$1.6} \\
 & Max & 35.91{\footnotesize$\pm$1.3} & 20.58{\footnotesize$\pm$1.4} \\
 & [CLS]/last token & 40.79{\footnotesize$\pm$1.0} & 23.91{\footnotesize$\pm$1.1} \\
 & \adapool{} & 49.79{\footnotesize$\pm$2.3} & 34.09{\footnotesize$\pm$2.0} \\
 & \glot{} & 50.69{\footnotesize$\pm$1.2} & 32.54{\footnotesize$\pm$1.2} \\
\cmidrule(l){2-4}
 & \lmada{} & \underline{57.48}{\footnotesize$\pm$1.8} & \underline{35.26}{\footnotesize$\pm$1.0} \\
\cmidrule(l){2-4}
 & \ours{} & \textbf{60.16}{\footnotesize$\pm$1.1} & \textbf{43.10}{\footnotesize$\pm$1.1} \\
\midrule
\multirow{7}{*}{LLaMA-3B} & Mean & 48.31{\footnotesize$\pm$1.0} & 28.94{\footnotesize$\pm$1.6} \\
 & Max & 40.13{\footnotesize$\pm$1.0} & 23.66{\footnotesize$\pm$1.3} \\
 & [CLS]/last token & 42.59{\footnotesize$\pm$1.6} & 25.59{\footnotesize$\pm$0.7} \\
 & \adapool{} & 53.95{\footnotesize$\pm$1.3} & 38.68{\footnotesize$\pm$1.9} \\
 & \glot{} & 52.73{\footnotesize$\pm$2.1} & 36.39{\footnotesize$\pm$0.6} \\
\cmidrule(l){2-4}
 & \lmada{} & \underline{54.68}{\footnotesize$\pm$2.6} & \underline{40.89}{\footnotesize$\pm$1.0} \\
\cmidrule(l){2-4}
 & \ours{} & \textbf{62.80}{\footnotesize$\pm$2.0} & \textbf{45.63}{\footnotesize$\pm$1.0} \\
\midrule
\multirow{7}{*}{Mistral-7B} & Mean & 50.96{\footnotesize$\pm$2.6} & 33.41{\footnotesize$\pm$1.4} \\
 & Max & 39.76{\footnotesize$\pm$0.7} & 22.33{\footnotesize$\pm$1.8} \\
 & [CLS]/last token & 42.63{\footnotesize$\pm$2.0} & 26.95{\footnotesize$\pm$1.0} \\
 & \adapool{} & 48.98{\footnotesize$\pm$3.0} & 28.84{\footnotesize$\pm$0.7} \\
 & \glot{} & 51.94{\footnotesize$\pm$2.5} & 34.69{\footnotesize$\pm$1.5} \\
\cmidrule(l){2-4}
 & \lmada{} & \underline{53.33}{\footnotesize$\pm$2.0} & \underline{42.00}{\footnotesize$\pm$1.2} \\
\cmidrule(l){2-4}
 & \ours{} & \textbf{62.90}{\footnotesize$\pm$1.8} & \textbf{46.40}{\footnotesize$\pm$1.1} \\
\bottomrule
\end{tabular}
\end{table}

\textbf{Parameter counts.} Table~\ref{tab:app_params} lists the trainable parameters on target-specific reviews. Most of the parameters of \method{} belong to the residual gate, whose projection has $D^2$ entries.

\begin{table}[t]
\centering\small\setlength{\tabcolsep}{6pt}
\caption{\textbf{Trainable parameters on target-specific reviews ($K=3$)}, including the task classifier.}
\label{tab:app_params}
\begin{tabular}{lccc}
\toprule
Method $\downarrow$ / Backbone $\rightarrow$ & TinyLlama & LLaMA-3B & Mistral-7B \\
\midrule
\tablegroup{4}{Existing Aggregation Methods}
\tablemethod{Mean} & 4.1K & 6.1K & 8.2K \\
\tablemethod{Max} & 4.1K & 6.1K & 8.2K \\
\tablemethod{[CLS]/last token} & 4.1K & 6.1K & 8.2K \\
\tablemethod{\adapool{}} & 0.53M & 0.79M & 1.06M \\
\tablemethod{\glot{}} & 0.76M & 1.02M & 1.28M \\
\midrule
\tablegroup{4}{Natural Baselines}
\tablemethod{\lmada{}} & 0.53M & 0.79M & 1.06M \\
\midrule
\tablemethod{\ours{}} & 6.04M & 12.08M & 20.21M \\
\bottomrule
\end{tabular}
\end{table}

\clearpage
\section{Component Comparisons and Layer Weights}\label{app:ablation}
This appendix supports RQ2 and complements Table~\ref{tab:ablation} and Figure~\ref{fig:layers}.

\textbf{Token-specific layer weights over all settings.} \lmglot{} replaces the token-specific weights of \method{} by weights shared by all tokens and inputs, before a relational stage with the same graph network. Table~\ref{tab:app_diff_static} gives the difference for every setting. \method{} is more accurate with positive intervals in all nine target-specific review settings of TinyLlama, LLaMA-3B and Mistral-7B and in three of the six settings of RoBERTa and SmolLM2, and on five of the six backbones for aspect sentiment. On aspect majority, six differences are positive and the other twelve have intervals that include zero.\ Appendix~\ref{app:h_stages} reports the comparison in which shared weights replace the token-specific weights inside the module of \method{}.

\begin{table}[t]
\centering\footnotesize\setlength{\tabcolsep}{1.3pt}
\caption{\textbf{\method{} minus \lmglot{}: the effect of token-specific layer weights.} Difference in test accuracy (points) with its paired 95\% bootstrap interval over eight seeds; the three settings are $K=3,5,7$ reviews per business for target-specific reviews and $K=1,3,5$ sentences for aspect majority, and aspect sentiment has a single setting. Differences whose interval lies above zero are shown in \textbf{bold}. A dash marks a setting without a complete eight-seed run of the baseline.\ Appendix~\ref{app:h_stages} reports the comparison in which shared weights replace the token-specific weights inside the module of \method{}.}
\label{tab:app_diff_static}
\begin{tabular}{ll*{3}{c}}
\toprule
Backbone & Task & Setting 1 & Setting 2 & Setting 3 \\
\midrule
\multirow{3}{*}{BERT} & Target-specific reviews & -- & +1.20 [-0.05, +2.53] & -0.81 [-1.99, +0.50] \\
 & Aspect majority & -0.85 [-1.99, +0.31] & \textbf{+1.89 [+0.98, +2.80]} & \textbf{+2.55 [+1.01, +3.81]} \\
 & Aspect sentiment & \textbf{+3.01 [+2.45, +3.56]} &  &  \\
\midrule
\multirow{3}{*}{RoBERTa} & Target-specific reviews & +3.53 [-1.85, +12.76] & +0.15 [-0.81, +1.26] & \textbf{+7.29 [+0.30, +16.44]} \\
 & Aspect majority & -0.89 [-2.64, +0.94] & \textbf{+1.75 [+0.93, +2.68]} & \textbf{+1.34 [+0.41, +2.20]} \\
 & Aspect sentiment & +0.19 [-0.30, +0.53] &  &  \\
\midrule
\multirow{3}{*}{SmolLM2} & Target-specific reviews & +1.78 [-2.10, +6.04] & \textbf{+6.70 [+1.10, +13.15]} & \textbf{+6.53 [+0.96, +11.81]} \\
 & Aspect majority & +0.01 [-1.17, +1.10] & +0.01 [-1.19, +1.21] & -0.05 [-0.74, +0.71] \\
 & Aspect sentiment & \textbf{+0.52 [+0.08, +1.07]} &  &  \\
\midrule
\multirow{3}{*}{TinyLlama} & Target-specific reviews & \textbf{+18.51 [+15.38, +22.71]} & \textbf{+18.58 [+8.39, +29.01]} & \textbf{+12.25 [+3.55, +22.56]} \\
 & Aspect majority & +0.30 [-0.71, +1.34] & -0.23 [-1.23, +0.66] & -0.34 [-0.99, +0.30] \\
 & Aspect sentiment & \textbf{+1.73 [+1.08, +2.40]} &  &  \\
\midrule
\multirow{3}{*}{LLaMA-3B} & Target-specific reviews & \textbf{+6.90 [+5.69, +8.13]} & \textbf{+5.45 [+3.91, +7.13]} & \textbf{+4.45 [+3.06, +5.91]} \\
 & Aspect majority & -0.81 [-1.70, +0.01] & +0.41 [-0.81, +1.60] & \textbf{+0.58 [+0.18, +0.97]} \\
 & Aspect sentiment & \textbf{+0.77 [+0.26, +1.33]} &  &  \\
\midrule
\multirow{3}{*}{Mistral-7B} & Target-specific reviews & \textbf{+9.34 [+7.62, +10.94]} & \textbf{+5.78 [+4.16, +7.34]} & \textbf{+4.04 [+3.34, +4.71]} \\
 & Aspect majority & \textbf{+1.24 [+0.13, +2.41]} & +0.75 [-0.29, +1.80] & +0.06 [-1.35, +1.48] \\
 & Aspect sentiment & \textbf{+2.15 [+1.19, +3.02]} &  &  \\
\bottomrule
\end{tabular}
\end{table}

\textbf{Layer weights.} The weights in Figures~\ref{fig:layers_tiny} and~\ref{fig:layers_mistral} come from training runs on target-specific reviews with $K=3$ and relation threshold 0.9, with four seeds on TinyLlama and three on Mistral-7B, trained for 40 epochs. For each run, the weights are averaged over heads, tokens and validation batches at the final epoch, and then averaged over seeds. These runs reach 87.58\% (TinyLlama) and 95.47\% (Mistral-7B) test accuracy with temperature 1.0, and 65.65\% and 93.17\% with the initial temperature 0.1. The probe peaks marked in the figure are the most accurate layers of the linear probe of Appendix~\ref{app:protocol} at $K=3$, layer 15 on both backbones. Temperature 1.0 is selected on validation data in all nine decoder settings of target-specific reviews and in eight of twelve decoder settings of the aspect tasks.

\begin{figure}[t]
\centering
\begin{subfigure}{0.325\textwidth}\centering
\includegraphics[width=\linewidth]{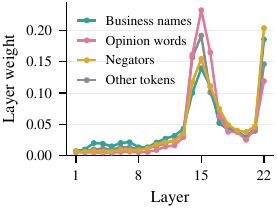}
\caption{Token categories, TinyLlama}\label{fig:tokens_tiny}
\end{subfigure}\hfill
\begin{subfigure}{0.325\textwidth}\centering
\includegraphics[width=\linewidth]{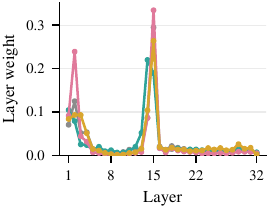}
\caption{Token categories, Mistral-7B}\label{fig:tokens_mistral}
\end{subfigure}\hfill
\begin{subfigure}{0.325\textwidth}\centering
\includegraphics[width=\linewidth]{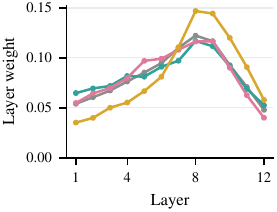}
\caption{Token categories, BERT}\label{fig:tokens_bert}
\end{subfigure}
\par\medskip
\begin{subfigure}{\textwidth}\centering
\includegraphics[width=\linewidth]{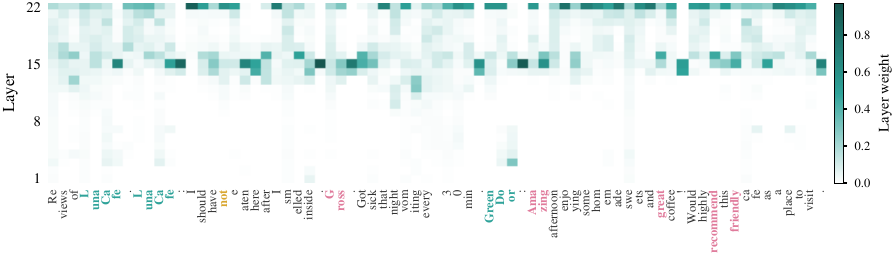}
\caption{Example input, TinyLlama}\label{fig:tokens_ex_tiny}
\end{subfigure}
\par\medskip
\begin{subfigure}{\textwidth}\centering
\includegraphics[width=\linewidth]{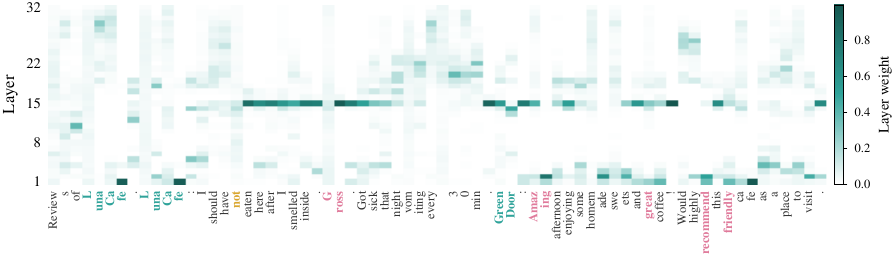}
\caption{Example input, Mistral-7B}\label{fig:tokens_ex_mistral}
\end{subfigure}
\caption{\textbf{Layer weights differ between the tokens of an input.} (a to c) Layer weights $\bar\alpha_{t,\ell}$ of \method{} on target-specific reviews with $K=3$ and temperature 1.0, averaged over the tokens of each category within an input, then over 64 test inputs and the seeds. (d, e) Weights of the individual tokens of one test input, the first that both decoders classify correctly and whose first two reviews contain a negator, shown up to the end of the second review; tick labels are colored by category (business names turquoise, opinion words pink, negators yellow).}
\label{fig:tokens}
\end{figure}

\textbf{Per-token layer weights.} To compare the weights of individual tokens, we repeated the runs of Figures~\ref{fig:layers_tiny} and~\ref{fig:layers_mistral} with the same seeds and configurations, added BERT with seeds 42 to 45, and recorded $\bar\alpha_{t,\ell}$ for every token of the first 64 test inputs after the final epoch. With temperature 1.0, these runs reach 87.08\% (TinyLlama), 95.17\% (Mistral-7B) and 50.68\% (BERT) test accuracy. Figure~\ref{fig:tokens} groups the tokens into business names, opinion words, negators and other tokens, using the business names of the task construction and fixed word lists. On TinyLlama, opinion words place 0.23 of their weight on layer 15 and 0.12 on the final layer, whereas business names place 0.14 on layer 15 and 0.19 on the final layer. On Mistral-7B, opinion words place 0.33 of their weight on layer 15 and business names 0.19, with a peak of 0.22 at layer 14, and every category places less than 0.01 on the final layer. On BERT, which remains at chance level on this task, the four categories receive similar weights. Figures~\ref{fig:tokens_ex_tiny} and~\ref{fig:tokens_ex_mistral} show one test input as a heatmap: each column is a token, each row is a layer, and a darker cell means that the token gives more weight to that layer; the weights of each token sum to one. The input asks for the majority opinion about Luna Cafe, and the part shown contains the query, a negative review of Luna Cafe and a positive review of Green Door. On TinyLlama, 68 of the 73 tokens shown place their largest weight on layer 15, 16 or the final layer. On Mistral-7B, the tokens of the Luna Cafe review place 0.34 of their weight on layers 14 and 15 and 0.10 on layers 1 to 3, whereas the tokens of the Green Door review place 0.29 and 0.34, and the final layer receives almost no weight. Different tokens of the same input therefore draw on different layers, which a layer mixture shared by all tokens cannot express.

\clearpage
\section{Standard Benchmarks}\label{app:standard}
This appendix supports RQ3 and complements Table~\ref{tab:standard}.

\subsection{GLUE and IMDB}\label{app:glue}
For every backbone and task, \method{} is trained on the GLUE training split \citep{wang2018glue} or IMDB \citep{maas2011imdb}. As in \citet{mantri2026glot}, QQP, QNLI and MNLI use a subsample of 20{,}000 training examples, and inputs are truncated at 128 tokens (512 for IMDB). Each entry is the best run of Bayesian hyperparameter searches over settings that include the relation threshold, the initial layer-weighting temperature, the learning rate, weight decay and optimizer, the depth, width and jumping knowledge of the graph network, the projection width, the batch size, and the latent width, number of heads and query and key width of \method{}; most runs train for five epochs, and each entry reports the epoch with the highest score. No separate development split is held out, so the official validation split both selects and reports each entry; \citet{mantri2026glot} likewise report one run per task, whose configuration was chosen by a grid search.\ For IMDB, we use the official training split for training and the official test split for the reported score, as in \glot{} \citep{mantri2026glot}, and the configuration is selected on that split like the GLUE entries. On MNLI mismatched, \method{} reaches 57.66, 57.76 and 59.96\% for BERT, TinyLlama and Mistral-7B, compared with 54.47, 49.34 and 53.22\% reported for \glot{}. The baseline scores are those reported by \citet{mantri2026glot}, obtained with their training and selection procedure; the comparison therefore places \method{} next to the published results. Tables~\ref{tab:glue_a} and~\ref{tab:glue_b} give every task. \method{} improves over \glot{} in 28 of 30 task and backbone pairs, is equal in one, and improves on the average of every backbone, with the largest gains on CoLA, MNLI and SST-2.

\begin{table}[t]
\centering\small\setlength{\tabcolsep}{4pt}
\caption{\textbf{GLUE and IMDB results (part 1).} Scores on a 0 to 100 scale $\uparrow$. Baseline scores are those reported by \citet{mantri2026glot}. \method{} reports the best run of its hyperparameter searches on the official validation split. The highest result in each column is shown in \textbf{bold} and the second highest is \underline{underlined}.}
\label{tab:glue_a}
\begin{tabular}{l*{3}{c}}
\toprule
Method $\downarrow$ / Backbone $\rightarrow$ & BERT & TinyLlama & Mistral-7B \\
\midrule
\tablegroup{4}{CoLA (MCC) $\uparrow$}
\tablemethod{Mean} & 19.55 & 5.93 & 38.61 \\
\tablemethod{Max} & 15.79 & 2.76 & 10.78 \\
\tablemethod{[CLS]/last token} & 22.66 & 8.33 & 38.63 \\
\tablemethod{\adapool{}} & 29.20 & 4.63 & 48.00 \\
\tablemethod{\glot{}} & \underline{47.49} & \underline{17.61} & \underline{54.30} \\
\tablemethod{\ours{}} & \textbf{51.92} & \textbf{55.93} & \textbf{67.74} \\
\midrule
\tablegroup{4}{SST-2 (accuracy) $\uparrow$}
\tablemethod{Mean} & 82.91 & 73.85 & 89.91 \\
\tablemethod{Max} & 80.73 & 70.87 & 85.89 \\
\tablemethod{[CLS]/last token} & 83.83 & 73.85 & 92.55 \\
\tablemethod{\adapool{}} & 87.72 & 59.92 & 93.00 \\
\tablemethod{\glot{}} & \underline{90.25} & \underline{80.73} & \underline{94.38} \\
\tablemethod{\ours{}} & \textbf{92.32} & \textbf{94.27} & \textbf{97.13} \\
\midrule
\tablegroup{4}{STS-B (Spearman) $\uparrow$}
\tablemethod{Mean} & 74.96 & 61.29 & 77.96 \\
\tablemethod{Max} & 74.12 & 63.99 & 70.72 \\
\tablemethod{[CLS]/last token} & 61.08 & 64.63 & 72.36 \\
\tablemethod{\adapool{}} & 80.01 & 69.53 & 79.55 \\
\tablemethod{\glot{}} & \underline{83.86} & \underline{71.77} & \underline{80.51} \\
\tablemethod{\ours{}} & \textbf{84.93} & \textbf{83.85} & \textbf{84.24} \\
\midrule
\tablegroup{4}{MRPC (F1) $\uparrow$}
\tablemethod{Mean} & 80.28 & 80.67 & 77.22 \\
\tablemethod{Max} & 81.64 & 81.45 & 65.61 \\
\tablemethod{[CLS]/last token} & 79.58 & 80.31 & 76.32 \\
\tablemethod{\adapool{}} & 77.99 & 81.04 & 81.12 \\
\tablemethod{\glot{}} & \underline{82.58} & \underline{82.54} & \underline{82.83} \\
\tablemethod{\ours{}} & \textbf{83.01} & \textbf{82.94} & \textbf{83.11} \\
\midrule
\tablegroup{4}{QQP (F1) $\uparrow$}
\tablemethod{Mean} & 29.01 & 41.46 & 57.44 \\
\tablemethod{Max} & 29.58 & 39.64 & 54.39 \\
\tablemethod{[CLS]/last token} & 19.70 & 41.46 & 51.68 \\
\tablemethod{\adapool{}} & 40.15 & 30.17 & 49.07 \\
\tablemethod{\glot{}} & \underline{62.19} & \underline{59.92} & \underline{64.07} \\
\tablemethod{\ours{}} & \textbf{62.44} & \textbf{62.66} & \textbf{66.67} \\
\bottomrule
\end{tabular}
\end{table}

\begin{table}[t]
\centering\small\setlength{\tabcolsep}{4pt}
\caption{\textbf{GLUE and IMDB results (part 2).} Scores on a 0 to 100 scale $\uparrow$. Baseline scores are those reported by \citet{mantri2026glot}. \method{} reports the best run of its hyperparameter searches on the official validation split.\ For IMDB, see Appendix~\ref{app:glue}. The highest result in each column is shown in \textbf{bold} and the second highest is \underline{underlined}.}
\label{tab:glue_b}
\begin{tabular}{l*{3}{c}}
\toprule
Method $\downarrow$ / Backbone $\rightarrow$ & BERT & TinyLlama & Mistral-7B \\
\midrule
\tablegroup{4}{MNLI-m (accuracy) $\uparrow$}
\tablemethod{Mean} & 43.86 & 39.50 & 47.86 \\
\tablemethod{Max} & 38.60 & 36.88 & 38.77 \\
\tablemethod{[CLS]/last token} & 43.86 & 39.33 & 48.18 \\
\tablemethod{\adapool{}} & 48.57 & 42.69 & 50.72 \\
\tablemethod{\glot{}} & \underline{54.39} & \underline{48.04} & \underline{51.66} \\
\tablemethod{\ours{}} & \textbf{56.71} & \textbf{56.50} & \textbf{60.92} \\
\midrule
\tablegroup{4}{QNLI (accuracy) $\uparrow$}
\tablemethod{Mean} & 56.43 & 57.51 & 53.46 \\
\tablemethod{Max} & 53.79 & 55.29 & 58.70 \\
\tablemethod{[CLS]/last token} & 54.75 & 56.19 & 50.82 \\
\tablemethod{\adapool{}} & 58.04 & 57.71 & 55.75 \\
\tablemethod{\glot{}} & \underline{61.08} & \textbf{63.77} & \underline{60.93} \\
\tablemethod{\ours{}} & \textbf{63.34} & \underline{63.23} & \textbf{62.35} \\
\midrule
\tablegroup{4}{RTE (accuracy) $\uparrow$}
\tablemethod{Mean} & 51.62 & 49.58 & 53.07 \\
\tablemethod{Max} & 51.98 & 50.90 & 53.07 \\
\tablemethod{[CLS]/last token} & 50.90 & 47.29 & 50.90 \\
\tablemethod{\adapool{}} & 51.62 & 46.20 & 54.87 \\
\tablemethod{\glot{}} & \underline{59.21} & \underline{57.40} & \underline{59.21} \\
\tablemethod{\ours{}} & \textbf{62.82} & \textbf{61.73} & \textbf{64.62} \\
\midrule
\tablegroup{4}{WNLI (accuracy) $\uparrow$}
\tablemethod{Mean} & 52.11 & 45.07 & 42.25 \\
\tablemethod{Max} & 49.26 & 46.48 & 48.70 \\
\tablemethod{[CLS]/last token} & 45.07 & 45.07 & 40.85 \\
\tablemethod{\adapool{}} & 45.07 & 50.70 & \underline{49.30} \\
\tablemethod{\glot{}} & \underline{54.93} & \underline{53.52} & \textbf{56.34} \\
\tablemethod{\ours{}} & \textbf{59.15} & \textbf{56.34} & \textbf{56.34} \\
\midrule
\tablegroup{4}{IMDB (accuracy) $\uparrow$}
\tablemethod{Mean} & 81.64 & 88.72 & 94.21 \\
\tablemethod{Max} & 60.78 & 75.45 & 64.43 \\
\tablemethod{[CLS]/last token} & 80.23 & 87.27 & 84.86 \\
\tablemethod{\adapool{}} & 85.45 & 92.61 & 95.66 \\
\tablemethod{\glot{}} & \underline{86.93} & \underline{93.38} & \underline{95.95} \\
\tablemethod{\ours{}} & \textbf{92.61} & \textbf{95.84} & \textbf{96.92} \\
\bottomrule
\end{tabular}
\end{table}

\subsection{MTEB}\label{app:mteb}
All five methods are trained on MS MARCO passage pairs \citep{bajaj2016msmarco} with a contrastive objective and a learned output projection, using cached bfloat16 hidden states of the frozen backbone. Each method receives a 32-trial search (40 trials for \method{} on BERT, see below) on 20{,}000 pairs with 128 tokens, followed by a single retraining of the selected configuration on 100{,}000 pairs. The configuration and the epoch are selected on six development tasks (STSBenchmark, SprintDuplicateQuestions, NFCorpus, Banking77Classification, StackOverflowDupQuestions and TwentyNewsgroupsClustering), which are excluded from the reported score. The score averages the twelve CQADupstack subcorpora within one category and then averages uniformly over the remaining 44 evaluation categories \citep{muennighoff2023mteb}. The searches of mean, max and last-token aggregation and \glot{} vary the contrastive temperature $\{0.05,0.07\}$, the batch size $\{32,64,128\}$ and the learning rate (log-uniform in $[10^{-4},6\times10^{-4}]$) with 12 epochs; \glot{} additionally varies the graph width $\{128,256\}$, the depth $\{4,6\}$ and the relation threshold (uniform in $[0.3,0.6]$), with concatenated jumping knowledge. The search of \method{} varies the same temperatures, batch sizes and learning rates, hard negatives (used or not), the latent width $\{256,512\}$ and the graph width and depth as for \glot{}, with 30 epochs on BERT and 12 on the other backbones; its relation threshold stays at 0.3. On BERT, the selected \method{} configuration comes from an earlier 40-trial search with temperatures $\{0.01,0.03,0.05,0.07\}$, batch sizes $\{128,256,512\}$ and learning rates up to $2\times10^{-3}$. Every method uses an output projection of width 256, and the retraining lasts six epochs. The selected \method{} configurations use temperature 0.05 or 0.07 and batch sizes from 64 to 256.\ Hard negatives were part of the search of \method{} on the three backbones, and no selected configuration uses them. Each entry is a single retraining with one seed, so the variability across training seeds is not measured.\ Appendix~\ref{app:h_mteb} reports the final training with three training seeds. Table~\ref{tab:mteb_family} groups the categories by task family, and Tables~\ref{tab:mteb_bert_tiny} and~\ref{tab:mteb_mistral} list every category for BERT and TinyLlama and for Mistral-7B.

\begin{table}[t]
\centering\small\setlength{\tabcolsep}{3.2pt}
\caption{\textbf{MTEB scores by task family.} Average score $\uparrow$ ($\times100$) over BERT, TinyLlama and Mistral-7B for classification, clustering, pair classification, reranking, retrieval, semantic textual similarity and summarization; the number of evaluation categories per family is given in parentheses. \method{} leads on retrieval, semantic similarity and reranking, while mean aggregation leads on classification and clustering. The highest result in each column is shown in \textbf{bold} and the second highest is \underline{underlined}.}
\label{tab:mteb_family}
\begin{tabular}{l*{8}{c}}
\toprule
Method $\downarrow$ / Family $\rightarrow$ & \shortstack{Class.\\(11)} & \shortstack{Clust.\\(10)} & \shortstack{Pair\\(2)} & \shortstack{Rerank.\\(3)} & \shortstack{Retr.\\(8)} & \shortstack{STS\\(9)} & \shortstack{Summ.\\(1)} & \shortstack{All\\(44)} \\
\midrule
\tablegroup{9}{Existing Aggregation Methods}
\tablemethod{\glot{}} & 45.80 & \underline{38.06} & 60.79 & 52.02 & \underline{34.26} & 57.42 & 27.93 & 45.02 \\
\tablemethod{Mean} & \textbf{48.02} & \textbf{39.78} & \textbf{65.50} & \underline{52.33} & 31.63 & \underline{57.79} & \underline{29.43} & \underline{45.83} \\
\tablemethod{Max} & 45.57 & 36.76 & \underline{62.94} & 49.98 & 23.36 & 54.18 & 29.01 & 42.00 \\
\tablemethod{[CLS]/last token} & 43.48 & 34.82 & 55.35 & 48.16 & 17.29 & 45.99 & 27.72 & 37.76 \\
\midrule
\tablemethod{\ours{}} & \underline{46.94} & 37.37 & 62.29 & \textbf{53.25} & \textbf{38.71} & \textbf{62.49} & \textbf{29.85} & \textbf{47.19} \\
\bottomrule
\end{tabular}
\end{table}

\begin{table}[t]
\centering\footnotesize\setlength{\tabcolsep}{2.6pt}
\caption{\textbf{MTEB scores per evaluation category for BERT and TinyLlama.} Score $\uparrow$ ($\times100$). Within each backbone, the highest score in each row is shown in \textbf{bold} and the second highest is \underline{underlined}.}
\label{tab:mteb_bert_tiny}
\begin{tabular}{l*{10}{c}}
\toprule
& \multicolumn{5}{c}{BERT} & \multicolumn{5}{c}{TinyLlama} \\
\cmidrule(lr){2-6} \cmidrule(lr){7-11}
Task $\downarrow$ / Method $\rightarrow$ & \glot{} & Mean & Max & CLS & \shortstack{\method{}\\(Ours)} & \glot{} & Mean & Max & CLS & \shortstack{\method{}\\(Ours)} \\
\midrule
\tablegroup{11}{Classification}
\tablemethod{AmazonCounterfactual} & 56.87 & \textbf{62.16} & \underline{61.41} & 58.02 & 58.07 & 58.07 & \textbf{63.23} & \underline{60.47} & 56.47 & 55.06 \\
\tablemethod{AmazonPolarity} & 60.54 & \underline{64.43} & 63.83 & \textbf{65.79} & 59.08 & 61.15 & \underline{64.67} & 62.73 & \textbf{69.56} & 59.67 \\
\tablemethod{AmazonReviews} & 25.10 & \underline{25.36} & 24.97 & 24.52 & \textbf{25.58} & 28.32 & \textbf{31.76} & 27.07 & \underline{28.55} & 27.49 \\
\tablemethod{Emotion} & \textbf{39.93} & 37.13 & 32.99 & 33.05 & \underline{39.28} & \underline{37.22} & 34.55 & 29.24 & 29.45 & \textbf{38.99} \\
\tablemethod{Imdb} & 58.20 & \underline{59.92} & 57.24 & \textbf{60.64} & 57.15 & \underline{60.18} & \textbf{61.21} & 59.44 & 56.68 & 58.30 \\
\tablemethod{MTOPDomain} & \underline{50.52} & 47.82 & 48.31 & 44.54 & \textbf{53.23} & 64.85 & \underline{67.78} & 65.76 & 50.30 & \textbf{71.07} \\
\tablemethod{MTOPIntent} & \underline{27.28} & 25.20 & 27.10 & 22.70 & \textbf{31.26} & 40.57 & \textbf{45.85} & \underline{43.45} & 25.64 & 41.60 \\
\tablemethod{MassiveIntent} & 19.25 & 16.61 & \underline{19.55} & 15.14 & \textbf{23.29} & 28.13 & 29.49 & \underline{29.72} & 20.48 & \textbf{33.55} \\
\tablemethod{MassiveScenario} & \underline{24.75} & 22.03 & 24.43 & 20.79 & \textbf{28.60} & 34.48 & \underline{36.14} & 34.67 & 28.04 & \textbf{40.65} \\
\tablemethod{ToxicConversations} & \underline{63.90} & \textbf{67.00} & 61.26 & 63.07 & 61.76 & 59.83 & \textbf{62.09} & \underline{60.62} & 60.31 & 59.66 \\
\tablemethod{TweetSentimentExtraction} & 47.44 & \textbf{48.37} & 47.23 & 47.62 & \underline{47.75} & 48.03 & \textbf{51.29} & 47.47 & \underline{49.07} & 47.50 \\
\midrule
\tablegroup{11}{Clustering}
\tablemethod{ArxivClusteringP2P} & 36.41 & \textbf{36.86} & 34.18 & \underline{36.42} & 34.88 & 38.86 & \textbf{46.15} & \underline{42.89} & 26.63 & 41.58 \\
\tablemethod{ArxivClusteringS2S} & \underline{28.73} & \textbf{29.58} & 28.54 & 27.11 & 26.96 & 31.72 & \textbf{36.39} & 33.51 & \underline{35.48} & 34.99 \\
\tablemethod{BiorxivClusteringP2P} & 28.20 & \textbf{30.08} & 29.11 & \underline{30.04} & 28.34 & 31.47 & \textbf{35.05} & \underline{33.44} & 22.54 & 32.00 \\
\tablemethod{BiorxivClusteringS2S} & 24.57 & \textbf{25.64} & \underline{25.28} & 23.86 & 22.57 & 26.91 & \textbf{30.47} & \underline{29.37} & 29.02 & 28.94 \\
\tablemethod{MedrxivClusteringP2P} & \underline{29.03} & \textbf{29.11} & 26.40 & 28.03 & 28.17 & 31.22 & \textbf{33.28} & 31.77 & 21.59 & \underline{31.79} \\
\tablemethod{MedrxivClusteringS2S} & \textbf{26.34} & \underline{26.32} & 25.15 & 23.41 & 25.30 & 27.98 & \underline{29.98} & 28.96 & 25.63 & \textbf{30.47} \\
\tablemethod{Reddit} & \textbf{44.24} & \underline{43.42} & 39.44 & 39.93 & 42.31 & 46.39 & \underline{48.50} & 42.31 & \textbf{49.74} & 48.32 \\
\tablemethod{RedditClusteringP2P} & \textbf{48.25} & \underline{46.53} & 42.30 & 44.44 & 46.47 & 52.05 & \textbf{54.32} & 51.38 & 40.88 & \underline{52.27} \\
\tablemethod{StackExchange} & \underline{52.43} & \textbf{53.16} & 51.97 & 51.81 & 50.44 & 60.17 & \underline{61.21} & 58.27 & \textbf{62.43} & 58.36 \\
\tablemethod{StackExchangeClusteringP2P} & \underline{32.04} & 28.58 & 23.75 & 27.13 & \textbf{32.41} & 34.49 & \underline{34.72} & 28.92 & 26.05 & \textbf{34.84} \\
\midrule
\tablegroup{11}{Pair classification}
\tablemethod{TwitterSemEval2015} & 50.45 & \textbf{56.25} & \underline{54.78} & 53.57 & 52.14 & 40.28 & \textbf{49.70} & \underline{46.73} & 45.55 & 42.13 \\
\tablemethod{TwitterURLCorpus} & \underline{79.38} & 78.42 & 77.59 & 73.61 & \textbf{79.83} & 77.52 & \underline{79.02} & 75.93 & 51.63 & \textbf{79.14} \\
\midrule
\tablegroup{11}{Reranking}
\tablemethod{AskUbuntuDupQuestions} & \underline{51.58} & 49.36 & 47.76 & 46.24 & \textbf{52.58} & \underline{53.82} & 52.64 & 51.90 & 46.49 & \textbf{57.25} \\
\tablemethod{MindSmall} & \textbf{30.80} & 30.41 & \underline{30.49} & 29.92 & 30.45 & \underline{32.30} & \textbf{33.28} & 32.15 & 31.40 & 31.70 \\
\tablemethod{SciDocsRR} & \underline{69.28} & \textbf{70.45} & 67.35 & 63.22 & 68.87 & 70.19 & \underline{73.13} & 67.80 & 68.14 & \textbf{74.16} \\
\midrule
\tablegroup{11}{Retrieval}
\tablemethod{ArguAna} & \textbf{41.39} & 37.72 & 20.08 & 26.87 & \underline{40.47} & 30.43 & \textbf{44.77} & 28.22 & 14.56 & \underline{38.63} \\
\tablemethod{CQADupstack (mean)} & \underline{21.04} & 13.07 & 6.48 & 5.01 & \textbf{23.01} & \underline{24.21} & 20.28 & 11.70 & 4.21 & \textbf{27.69} \\
\tablemethod{FiQA2018} & \underline{14.93} & 7.75 & 3.84 & 4.28 & \textbf{16.45} & \underline{15.92} & 13.28 & 7.30 & 4.16 & \textbf{20.63} \\
\tablemethod{Quora} & \underline{78.91} & 75.73 & 70.24 & 68.43 & \textbf{80.01} & \underline{74.83} & 70.68 & 65.61 & 59.92 & \textbf{80.28} \\
\tablemethod{SCIDOCS} & \underline{10.56} & 7.49 & 4.38 & 3.63 & \textbf{11.63} & 9.32 & \underline{9.65} & 5.61 & 2.15 & \textbf{14.29} \\
\tablemethod{SciFact} & \underline{38.87} & 30.73 & 25.86 & 15.93 & \textbf{45.97} & \underline{44.39} & 41.21 & 29.12 & 10.71 & \textbf{50.37} \\
\tablemethod{TRECCOVID} & 28.04 & \underline{30.76} & 19.23 & 18.18 & \textbf{44.01} & \underline{56.28} & 42.49 & 32.52 & 9.76 & \textbf{67.38} \\
\tablemethod{Touche2020} & \underline{15.88} & 12.17 & 6.19 & 8.30 & \textbf{21.32} & \underline{15.78} & 12.85 & 9.65 & 4.95 & \textbf{19.31} \\
\midrule
\tablegroup{11}{STS}
\tablemethod{BIOSSES} & \underline{69.19} & 62.89 & 66.75 & 57.28 & \textbf{71.85} & 61.09 & \textbf{70.51} & \underline{69.76} & 44.28 & 68.01 \\
\tablemethod{SICK-R} & 64.77 & \textbf{66.51} & 63.87 & 56.22 & \underline{65.29} & 53.28 & 60.60 & \underline{61.17} & 58.88 & \textbf{61.42} \\
\tablemethod{STS12} & \underline{57.41} & 51.44 & 46.87 & 35.93 & \textbf{61.41} & \underline{53.62} & 52.07 & 49.86 & 34.56 & \textbf{60.19} \\
\tablemethod{STS13} & \underline{73.13} & 72.10 & 66.33 & 61.51 & \textbf{76.56} & \underline{67.30} & 65.69 & 63.74 & 53.93 & \textbf{71.39} \\
\tablemethod{STS14} & \underline{62.59} & 61.53 & 56.32 & 47.35 & \textbf{66.65} & \underline{58.99} & 58.61 & 57.30 & 39.13 & \textbf{63.69} \\
\tablemethod{STS15} & 70.59 & \underline{71.16} & 69.95 & 62.10 & \textbf{76.42} & 70.15 & \underline{70.65} & 67.67 & 54.79 & \textbf{75.19} \\
\tablemethod{STS16} & \underline{72.81} & 71.30 & 70.14 & 68.96 & \textbf{73.81} & \underline{68.10} & 66.38 & 66.04 & 64.12 & \textbf{69.18} \\
\tablemethod{STS17} & \textbf{29.64} & 23.73 & 22.06 & 15.95 & \underline{28.04} & \underline{37.79} & 37.50 & 34.72 & 26.55 & \textbf{48.92} \\
\tablemethod{STS22} & \underline{23.44} & 22.97 & 20.66 & 22.73 & \textbf{25.37} & 39.87 & \underline{40.39} & 36.61 & 12.67 & \textbf{47.22} \\
\midrule
\tablegroup{11}{Summarization}
\tablemethod{SummEval} & 29.38 & \textbf{30.73} & 28.27 & \underline{29.69} & 29.60 & 26.67 & \textbf{30.47} & 29.16 & 27.56 & \underline{29.85} \\
\bottomrule
\end{tabular}
\end{table}

\begin{table}[t]
\centering\footnotesize\setlength{\tabcolsep}{2.6pt}
\caption{\textbf{MTEB scores per evaluation category for Mistral-7B.} Score $\uparrow$ ($\times100$). The highest score in each row is shown in \textbf{bold} and the second highest is \underline{underlined}.}
\label{tab:mteb_mistral}
\begin{tabular}{l*{5}{c}}
\toprule
& \multicolumn{5}{c}{Mistral-7B} \\
\cmidrule(lr){2-6}
Task $\downarrow$ / Method $\rightarrow$ & \glot{} & Mean & Max & CLS & \shortstack{\method{}\\(Ours)} \\
\midrule
\tablegroup{6}{Classification}
\tablemethod{AmazonCounterfactual} & 57.63 & \textbf{64.09} & \underline{59.03} & 55.54 & 53.65 \\
\tablemethod{AmazonPolarity} & \underline{63.43} & 60.92 & 62.54 & \textbf{64.71} & 58.24 \\
\tablemethod{AmazonReviews} & 28.91 & \textbf{33.05} & 28.99 & \underline{31.76} & 28.49 \\
\tablemethod{Emotion} & \underline{35.22} & 33.79 & 27.65 & 30.69 & \textbf{36.42} \\
\tablemethod{Imdb} & \underline{61.00} & \textbf{62.06} & 59.67 & 55.00 & 56.72 \\
\tablemethod{MTOPDomain} & 63.17 & \underline{70.87} & 61.82 & 61.19 & \textbf{71.57} \\
\tablemethod{MTOPIntent} & 39.18 & \textbf{48.60} & 41.15 & 34.12 & \underline{41.25} \\
\tablemethod{MassiveIntent} & 28.38 & \underline{33.33} & 31.17 & 26.45 & \textbf{36.65} \\
\tablemethod{MassiveScenario} & 34.83 & \underline{40.62} & 36.81 & 34.53 & \textbf{44.43} \\
\tablemethod{ToxicConversations} & 58.13 & \textbf{62.86} & 58.48 & \underline{60.90} & 56.59 \\
\tablemethod{TweetSentimentExtraction} & 47.06 & \textbf{50.28} & 47.57 & \underline{49.37} & 46.43 \\
\midrule
\tablegroup{6}{Clustering}
\tablemethod{ArxivClusteringP2P} & \underline{43.07} & \textbf{47.49} & 42.99 & 27.81 & 37.42 \\
\tablemethod{ArxivClusteringS2S} & 34.40 & \textbf{39.02} & 33.35 & \underline{37.50} & 33.10 \\
\tablemethod{BiorxivClusteringP2P} & 32.44 & \textbf{35.90} & \underline{34.00} & 24.20 & 31.16 \\
\tablemethod{BiorxivClusteringS2S} & 28.30 & \textbf{31.49} & 29.17 & \underline{30.93} & 28.80 \\
\tablemethod{MedrxivClusteringP2P} & 31.95 & \textbf{34.27} & 31.96 & 23.44 & \underline{32.11} \\
\tablemethod{MedrxivClusteringS2S} & 28.32 & \underline{30.67} & 28.74 & 26.02 & \textbf{30.98} \\
\tablemethod{Reddit} & 51.65 & \underline{52.36} & 45.12 & \textbf{56.79} & 48.48 \\
\tablemethod{RedditClusteringP2P} & \underline{60.55} & \textbf{62.09} & 58.55 & 49.00 & 55.99 \\
\tablemethod{StackExchange} & 64.66 & \underline{64.76} & 61.63 & \textbf{69.99} & 56.12 \\
\tablemethod{StackExchangeClusteringP2P} & 35.05 & \textbf{36.03} & 30.29 & 26.87 & \underline{35.57} \\
\midrule
\tablegroup{6}{Pair classification}
\tablemethod{TwitterSemEval2015} & 39.39 & \underline{49.60} & 45.31 & \textbf{50.70} & 41.77 \\
\tablemethod{TwitterURLCorpus} & 77.70 & \textbf{80.00} & 77.30 & 57.04 & \underline{78.70} \\
\midrule
\tablegroup{6}{Reranking}
\tablemethod{AskUbuntuDupQuestions} & \underline{55.59} & 53.21 & 52.03 & 47.95 & \textbf{56.15} \\
\tablemethod{MindSmall} & 31.88 & \textbf{33.32} & 32.20 & 31.62 & \underline{32.93} \\
\tablemethod{SciDocsRR} & 72.73 & \textbf{75.15} & 68.13 & 68.43 & \underline{75.13} \\
\midrule
\tablegroup{6}{Retrieval}
\tablemethod{ArguAna} & 37.68 & \textbf{49.20} & 34.19 & 16.00 & \underline{41.50} \\
\tablemethod{CQADupstack (mean)} & \underline{26.87} & 22.85 & 12.56 & 5.25 & \textbf{27.25} \\
\tablemethod{FiQA2018} & \underline{20.34} & 17.01 & 8.97 & 7.76 & \textbf{21.27} \\
\tablemethod{Quora} & \underline{77.56} & 74.41 & 67.48 & 72.81 & \textbf{80.62} \\
\tablemethod{SCIDOCS} & \underline{12.26} & 11.15 & 7.03 & 2.41 & \textbf{14.50} \\
\tablemethod{SciFact} & 51.99 & \textbf{53.70} & 35.86 & 13.37 & \underline{53.62} \\
\tablemethod{TRECCOVID} & \underline{58.22} & 47.48 & 39.13 & 30.14 & \textbf{67.80} \\
\tablemethod{Touche2020} & \underline{16.43} & 12.62 & 9.45 & 6.17 & \textbf{20.94} \\
\midrule
\tablegroup{6}{STS}
\tablemethod{BIOSSES} & 67.15 & \textbf{76.57} & \underline{71.05} & 47.63 & 70.54 \\
\tablemethod{SICK-R} & 59.67 & \underline{60.81} & 56.11 & 59.30 & \textbf{62.40} \\
\tablemethod{STS12} & \underline{53.21} & 48.77 & 43.00 & 35.78 & \textbf{57.83} \\
\tablemethod{STS13} & \underline{66.28} & 65.21 & 61.54 & 59.23 & \textbf{72.27} \\
\tablemethod{STS14} & \underline{59.60} & 58.83 & 55.11 & 45.01 & \textbf{63.78} \\
\tablemethod{STS15} & \underline{71.33} & 70.13 & 63.06 & 59.14 & \textbf{73.73} \\
\tablemethod{STS16} & \underline{67.73} & 67.15 & 63.21 & 67.56 & \textbf{67.91} \\
\tablemethod{STS17} & 36.34 & \underline{40.29} & 31.80 & 34.57 & \textbf{56.35} \\
\tablemethod{STS22} & 35.29 & \underline{46.42} & 28.22 & 16.44 & \textbf{51.77} \\
\midrule
\tablegroup{6}{Summarization}
\tablemethod{SummEval} & 27.74 & 27.09 & \underline{29.60} & 25.91 & \textbf{30.08} \\
\bottomrule
\end{tabular}
\end{table}

\subsection{Parameter cost on CoLA}\label{app:cola}
Table~\ref{tab:app_cola} places the Mistral-7B CoLA result of \method{} next to the full fine-tuning, LoRA \citep{hu2022lora} and \glot{} results reported by \citet{mantri2026glot}. Our result comes from a separate search of 128 trials, selected on a development split held out from the training data: the frozen Mistral-7B backbone supplies layers 1 to 32 at a maximum length of 128 tokens, and the selected configuration uses eight heads, latent width 128, query and key width 32, the residual gate, four graph attention layers of width 256 with max jumping knowledge, a width-64 Gaussian projection for edge construction. It trains for five epochs with batch size 64 and AdamW with cosine decay. The selected trial has a development score of 68.18 and a validation score of 66.00, and its 19{,}191{,}716 trainable parameters include the task head.

\begin{table}[t]
\centering\small\setlength{\tabcolsep}{5pt}
\caption{\textbf{Trainable parameters, cost and CoLA accuracy with Mistral-7B.} Matthews correlation coefficient ($\times100$) $\uparrow$; peak GPU memory and runtime of one training batch (batch size 32, frozen backbone with precomputed representations). The rows of existing methods are reported by \citet{mantri2026glot} on an NVIDIA A6000; \ours{} is measured with the same protocol on an NVIDIA RTX 6000 Ada, with the runtime averaged over 10 batches.}
\label{tab:app_cola}
\begin{tabular}{lcccc}
\toprule
Method $\downarrow$ & Trainable parameters $\downarrow$ & Memory (GB) $\downarrow$ & Time per batch (ms) $\downarrow$ & MCC $\uparrow$ \\
\midrule
\tablegroup{5}{Existing Adaptation Methods}
\tablemethod{Full fine-tuning} & 7.11B & 32.59 & 1318.8 & 49.63 \\
\tablemethod{LoRA ($r=64$)} & 167.8M & 33.50 & 1454.6 & 48.23 \\
\midrule
\tablegroup{5}{Existing Aggregation Methods}
\tablemethod{\glot{}} & 8.92M & 0.42 & 13.4 & 53.29 \\
\midrule
\tablemethod{\ours{}} & 19.19M & 4.15 & 61.2 & \textbf{66.00} \\
\bottomrule
\end{tabular}
\end{table}

\clearpage
\section{Implementation Details}\label{app:implementation}
This appendix complements Section~\ref{sec:method}.

\textbf{Configurations.} In all studies, the layer aggregation is computed in the compressed space of width $r$. The relational stage follows \glot{} \citep{mantri2026glot}: it builds the token graph by thresholding cosine similarities, applies graph attention layers with jumping knowledge and aggregates the nodes with a learned attention readout. On the natural-text tasks, the controlled task and the SST-2 paragraphs, \method{} uses four heads, the residual gate, four graph layers and max jumping knowledge, with latent width 64 (or 256 after tuning on the natural-text tasks). On GLUE and IMDB, these settings are part of the search. On MTEB, \method{} uses one head with query and key width equal to the latent width, which is 256, no gate and concatenated jumping knowledge.

\textbf{Natural baselines.} Layer mix computes $\sum_{\ell\in\mathcal S}w_\ell\mathbf h_{t,\ell}$ with $\mathbf w=\mathrm{softmax}(\boldsymbol\lambda)$ and one learned vector $\boldsymbol\lambda\in\mathbb R^{M}$ shared by all tokens and inputs, followed by mean aggregation (\lmmean{}), \adapool{} (\lmada{}) or \lmglot{}.\ In \lmglot{}, the shared scalar weights combine the raw layer states, followed by the same graph network as in \method{}, without the compression, the projections or the gate of \method{}.

\clearpage

\section{Searches and Capacity of the Baselines}\label{app:added}
This appendix supports RQ1 and complements Table~\ref{tab:natural}. It reports searches of the baselines and capacity controls on target-specific reviews on TinyLlama, LLaMA-3B and Mistral-7B, in the format of Appendix~\ref{app:yelp}, in which the query precedes the reviews, with further results on composed polarity and CoLA.

\subsection{Searches of the baselines}\label{app:h_search}
We searched the baselines on target-specific reviews with $K=3$ on TinyLlama and Mistral-7B, with three seeds, selection on validation and the 20 epochs of Appendix~\ref{app:protocol_natural} in every search run: \glot{} over 96 configurations (learning rate $\{5\times10^{-5},10^{-4},2\times10^{-4},5\times10^{-4}\}$ $\times$ jumping knowledge $\{$max, cat$\}$ $\times$ width $\{128,256\}$ $\times$ depth $\{4,6\}$ $\times$ relation threshold $\{0.3,0.5,0.9\}$); \lmada{} over 32, with the layer-weighting temperature $\{0.1,1.0\}$ and the initialization $\{$zeros, initialized toward the upper layers$\}$ (the submitted runs use temperature 1.0 and zeros); the gated layer mix + \adapool{}, which is the depth module of \method{} with shared weights and an \adapool{} readout, over 32; and \adapool{} over its full grid of 8 (learning rate and scorer width). The winners were rerun with eight data seeds on all nine settings under the protocol of Appendix~\ref{app:protocol_natural}; LLaMA-3B uses the winner of Mistral-7B, as in Appendix~\ref{app:protocol_natural}. Table~\ref{tab:app_h_search} reports each baseline with the configuration of Table~\ref{tab:app_yelp} and with the winner of its search, because a winner selected on three seeds is not always above the configuration of Table~\ref{tab:app_yelp} with eight seeds.

\begin{table}[t]
\centering\footnotesize\setlength{\tabcolsep}{2.6pt}
\caption{\textbf{Baseline searches on target-specific reviews.} Test accuracy (\%) $\uparrow$ with $K$ reviews per business, mean over eight data seeds. Each baseline is shown with the configuration of Table~\ref{tab:app_yelp} (for the gated layer mix + \adapool{}, of Table~\ref{tab:app_h_controls}) and with the winner of its search over the stated number of configurations; \method{} searched 32 configurations (Appendix~\ref{app:protocol_natural}). The highest result in each column is shown in \textbf{bold} and the second highest is \underline{underlined}.}
\label{tab:app_h_search}
\begin{tabular}{ll*{9}{c}}
\toprule
 &  & \multicolumn{3}{c}{TinyLlama} & \multicolumn{3}{c}{LLaMA-3B} & \multicolumn{3}{c}{Mistral-7B} \\
\cmidrule(lr){3-5} \cmidrule(lr){6-8} \cmidrule(lr){9-11}
Method $\downarrow$ / $K$ $\rightarrow$ & Configuration & 3 & 5 & 7 & 3 & 5 & 7 & 3 & 5 & 7 \\
\midrule
\adapool{} & Table~\ref{tab:app_yelp} & 50.76 & 50.44 & 49.66 & 50.76 & 49.46 & 49.65 & 51.73 & 51.21 & 50.04 \\
\adapool{} & Winner of 8 & 49.65 & 50.78 & 50.14 & 49.91 & 49.53 & 49.36 & 50.63 & 51.03 & 50.11 \\
\midrule
\glot{} & Table~\ref{tab:app_yelp} & \underline{66.71} & 65.19 & \underline{81.85} & 56.90 & 52.76 & 50.60 & 50.51 & 51.11 & 53.59 \\
\glot{} & Winner of 96 & 64.79 & \underline{74.35} & 78.38 & 49.73 & 49.86 & 49.61 & 51.04 & 64.55 & 68.43 \\
\midrule
\lmada{} & Table~\ref{tab:app_yelp} & 56.45 & 59.31 & 62.78 & 72.40 & 73.90 & 75.58 & 79.35 & 81.83 & 83.54 \\
\lmada{} & Winner of 32 & 51.85 & 60.43 & 56.70 & 74.10 & 75.54 & 84.85 & 72.79 & 79.19 & 87.95 \\
\midrule
Gated layer mix + \adapool{} & Table~\ref{tab:app_h_controls} & 54.16 & 60.58 & 59.91 & 85.98 & \underline{88.04} & \underline{87.81} & \underline{91.21} & \underline{91.69} & \underline{91.35} \\
Gated layer mix + \adapool{} & Winner of 32 & 58.49 & 68.79 & 62.88 & \underline{87.45} & 87.33 & 87.20 & 90.24 & 89.98 & 91.05 \\
\midrule
\ours{} & Table~\ref{tab:app_yelp} & \textbf{87.48} & \textbf{87.83} & \textbf{89.54} & \textbf{93.04} & \textbf{92.04} & \textbf{92.09} & \textbf{94.10} & \textbf{93.59} & \textbf{94.13} \\
\bottomrule
\end{tabular}
\end{table}

\method{} is above both configurations of every baseline of Table~\ref{tab:app_h_search} in all nine settings, with the paired 95\% interval above zero in every comparison. On the two larger decoders the highest baseline is the gated layer mix + \adapool{}, which is 1.9 points or more below \method{} on Mistral-7B and 4.0 or more on LLaMA-3B; on TinyLlama it is \glot{}, 7.7 points or more below \method{}. With temperature and initialization in its search, \lmada{} improves from 83.54 to 87.95 on Mistral-7B and from 75.58 to 84.85 on LLaMA-3B at $K=7$, and it remains 6.2 and 7.2 points below \method{}.

\textbf{Searches on LLaMA-3B.} We also ran the same searches on LLaMA-3B itself and reran the winners with eight seeds (Table~\ref{tab:app_h_search_llama}). \method{} is above each of them, by 2.5 points or more, with the paired interval above zero in all twelve comparisons.

\begin{table}[t]
\centering\small\setlength{\tabcolsep}{6pt}
\caption{\textbf{Baseline searches run on LLaMA-3B.} Test accuracy (\%) $\uparrow$ with $K$ reviews per business; the winner of each search is rerun with eight data seeds. The highest result in each column is shown in \textbf{bold} and the second highest is \underline{underlined}.}
\label{tab:app_h_search_llama}
\begin{tabular}{l*{3}{c}}
\toprule
Method $\downarrow$ / $K$ $\rightarrow$ & 3 & 5 & 7 \\
\midrule
\tablemethod{\adapool{}} & 50.33 & 50.59 & 49.99 \\
\tablemethod{\glot{}} & 50.74 & 50.94 & 49.91 \\
\tablemethod{\lmada{}} & 79.63 & 76.19 & 85.60 \\
\tablemethod{Gated layer mix + \adapool{}} & \underline{90.50} & \underline{86.69} & \underline{88.33} \\
\midrule
\tablemethod{\ours{}} & \textbf{93.04} & \textbf{92.04} & \textbf{92.09} \\
\bottomrule
\end{tabular}
\end{table}

\begin{table*}[t]
\centering\footnotesize\setlength{\tabcolsep}{2.8pt}
\caption{\textbf{Target-specific reviews with re-tuned baselines.} Test accuracy (\%) $\uparrow$ with $K$ reviews per business, mean over eight data seeds. For each baseline, the configuration with the highest validation accuracy in a search at $K=3$ with three seeds is trained again for every $K$; \#C is the number of configurations in the search. The searches were run on TinyLlama, LLaMA-3B and Mistral-7B; LLaMA-3B is also shown with the configurations selected on Mistral-7B. \method{}, also selected in a search (Appendix~\ref{app:protocol_natural}), is repeated from Table~\ref{tab:app_yelp}, which holds \adapool{}, \glot{} and \lmada{} before the search; a searched configuration is not always above the one before the search. The highest result in each column is shown in \textbf{bold} and the second highest is \underline{underlined}.}
\label{tab:retuned}
\begin{tabular}{@{}lc*{12}{c}@{}}
\toprule
Backbone $\rightarrow$ & & \multicolumn{3}{c}{TinyLlama} & \multicolumn{3}{c}{\shortstack{LLaMA-3B, search\\on Mistral-7B}} & \multicolumn{3}{c}{\shortstack{LLaMA-3B, search\\on LLaMA-3B}} & \multicolumn{3}{c}{Mistral-7B} \\
\cmidrule(lr){3-5} \cmidrule(lr){6-8} \cmidrule(lr){9-11} \cmidrule(l){12-14}
Method $\downarrow$ / $K\rightarrow$ & \#C & 3 & 5 & 7 & 3 & 5 & 7 & 3 & 5 & 7 & 3 & 5 & 7 \\
\midrule
\tablegroup{14}{Existing Aggregation Methods}
\tablemethod{\adapool{}} & 8 & 49.65 & 50.78 & 50.14 & 49.91 & 49.53 & 49.36 & 50.33 & 50.59 & 49.99 & 50.63 & 51.03 & 50.11 \\
\tablemethod{\glot{}} & 96 & \underline{64.79} & \underline{74.35} & \underline{78.38} & 49.73 & 49.86 & 49.61 & 50.74 & 50.94 & 49.91 & 51.04 & 64.55 & 68.43 \\
\midrule
\tablemethod{\lmada{}} & 32 & 51.85 & 60.43 & 56.70 & 74.10 & 75.54 & 84.85 & 79.63 & 76.19 & 85.60 & 72.79 & 79.19 & 87.95 \\
\tablemethod{Gated layer mix + \adapool{}} & 32 & 58.49 & 68.79 & 62.88 & \underline{87.45} & \underline{87.33} & \underline{87.20} & \underline{90.50} & \underline{86.69} & \underline{88.33} & \underline{90.24} & \underline{89.98} & \underline{91.05} \\
\midrule
\tablemethod{\ours{}} & 32 & \textbf{87.48} & \textbf{87.83} & \textbf{89.54} & \textbf{93.04} & \textbf{92.04} & \textbf{92.09} & \textbf{93.04} & \textbf{92.04} & \textbf{92.09} & \textbf{94.10} & \textbf{93.59} & \textbf{94.13} \\
\bottomrule
\end{tabular}
\end{table*}

\textbf{Composed polarity.} We searched the baselines with the same sizes on TinyLlama ($u=9$, three seeds, selection on validation) and reran the winners with 16 seeds on the held-out test split (Table~\ref{tab:app_h_search_polarity}). \method{} is above the three baselines of Table~\ref{tab:app_h_search_polarity} in all nine comparisons, by 20.7 points or more. The gated layer mix + \adapool{}, with the configuration selected among 32 on TinyLlama at $u=9$ and trained with the 16 seeds of Table~\ref{tab:controlled}, reaches 99.66, 99.22 and 95.81\% at $u=3$, $5$ and $9$, compared with 99.63, 99.22 and 98.56\% for \method{}: it is level with \method{} at $u=3$ and $u=5$ and below it at $u=9$.

\begin{table}[t]
\centering\small\setlength{\tabcolsep}{6pt}
\caption{\textbf{Baseline searches on composed polarity with TinyLlama.} Test accuracy (\%) $\uparrow$ with $u$ opinion units on the held-out test split; 16 seeds. The highest result in each column is shown in \textbf{bold} and the second highest is \underline{underlined}.}
\label{tab:app_h_search_polarity}
\begin{tabular}{ll*{3}{c}}
\toprule
Method $\downarrow$ / $u$ $\rightarrow$ & Configuration & 3 & 5 & 9 \\
\midrule
\tablemethod{\adapool{}} & Winner of 8 & 76.5 & 71.9 & 68.3 \\
\tablemethod{\glot{}} & Winner of 96 & 77.5 & 71.7 & 67.0 \\
\tablemethod{\lmada{}} & Winner of 32 & \underline{77.8} & \underline{72.0} & \underline{68.6} \\
\midrule
\tablemethod{\ours{}} & Not searched & \textbf{98.5} & \textbf{98.6} & \textbf{95.7} \\
\bottomrule
\end{tabular}
\end{table}

\subsection{Capacity controls}\label{app:h_capacity}
We trained two capacity controls on target-specific reviews under the protocol of Appendix~\ref{app:protocol_natural}: the gated layer mix + \adapool{}, which is the depth module of \method{} with shared weights and an \adapool{} readout, and \glot{} widened to 1024 and 2048 (Table~\ref{tab:app_h_controls}; parameter counts for Mistral-7B, 1.28M for \glot{} in Table~\ref{tab:app_params}). (i) With the same residual gate, the gated layer mix + \adapool{}, with 19.9M trainable parameters on Mistral-7B (\method{}: 20.21M), is below \method{} in all nine settings, with every paired 95\% interval above zero. (ii) The wide \glot{} on the final layer, with 7.9M and with 23.1M parameters, remains at 49 to 52\% on LLaMA-3B and Mistral-7B and at 50 to 55\% on TinyLlama; the same wide \glot{} trains on a validation-selected layer, where it reaches 86 to 92\%. (iii) On a validation-selected intermediate layer, \method{} is 1.65 / 1.36 / 1.69 points above the wide \glot{} on Mistral-7B and 2.01 / 2.04 / 2.25 points above it on LLaMA-3B. The $D\times D$ projection of the residual gate holds the larger part of the parameters of \method{} (Appendix~\ref{app:results}); with the same gate, the baseline remains below \method{} in all nine settings.

\begin{table}[t]
\centering\scriptsize\setlength{\tabcolsep}{2.6pt}
\caption{\textbf{Controls on target-specific reviews.} Test accuracy (\%) $\uparrow$ with $K$ reviews per business, mean over eight data seeds; trainable parameters on Mistral-7B. The gated layer mix + \adapool{} is the depth module of \method{} with shared weights and an \adapool{} readout. The selected layer is chosen per seed on validation among three layers shortlisted by a probe. The transformer rows list the parameters at widths 256 and 768; validation selects the width. The highest result in each column is shown in \textbf{bold} and the second highest is \underline{underlined}.}
\label{tab:app_h_controls}
\begin{tabular}{lc*{9}{c}}
\toprule
 &  & \multicolumn{3}{c}{TinyLlama} & \multicolumn{3}{c}{LLaMA-3B} & \multicolumn{3}{c}{Mistral-7B} \\
\cmidrule(lr){3-5} \cmidrule(lr){6-8} \cmidrule(lr){9-11}
Method $\downarrow$ / $K$ $\rightarrow$ & Parameters & 3 & 5 & 7 & 3 & 5 & 7 & 3 & 5 & 7 \\
\midrule
\tablegroup{11}{Final layer}
\tablemethod{\glot{} (Table~\ref{tab:app_yelp})} & 1.28M & 66.71 & 65.19 & 81.85 & 56.90 & 52.76 & 50.60 & 50.51 & 51.11 & 53.59 \\
\tablemethod{\glot{}, width 1024} & 7.9M & 49.79 & 50.23 & 54.68 & 50.23 & 49.20 & 50.16 & 49.83 & 51.91 & 49.53 \\
\tablemethod{\glot{}, width 2048} & 23.1M & 49.89 & 50.28 & 54.30 & 49.93 & 49.46 & 49.68 & 50.96 & 51.45 & 51.10 \\
\tablemethod{Transformer, two layers} & 2.70M / 17.52M & 50.98 & 49.99 & 50.74 & 51.11 & 49.38 & 49.53 & 50.68 & 52.81 & 58.54 \\
\midrule
\tablegroup{11}{One selected layer}
\tablemethod{\adapool{}} & 1.06M & 81.13 & 85.74 & 85.88 & 84.04 & 85.86 & 86.71 & 86.04 & 86.63 & 87.78 \\
\tablemethod{\glot{}} & 1.28M & 84.05 & \underline{87.90} & \textbf{89.85} & \underline{91.83} & 90.79 & \underline{91.35} & \underline{93.26} & \underline{92.38} & 93.00 \\
\tablemethod{\glot{}, width 2048} & 23.1M & 86.04 & 87.75 & 88.58 & 91.03 & 90.00 & 89.84 & 92.45 & 92.23 & 92.44 \\
\tablemethod{Transformer, two layers} & 2.70M / 17.52M & \underline{86.43} & \textbf{87.91} & 88.36 & 91.30 & \underline{91.23} & 91.13 & 92.61 & 92.34 & 92.65 \\
\midrule
\tablegroup{11}{All layers, shared weights}
\tablemethod{\lmada{} (Table~\ref{tab:app_yelp})} & 1.06M & 56.45 & 59.31 & 62.78 & 72.40 & 73.90 & 75.58 & 79.35 & 81.83 & 83.54 \\
\tablemethod{Gated layer mix + \adapool{}} & 19.9M & 54.16 & 60.58 & 59.91 & 85.98 & 88.04 & 87.81 & 91.21 & 91.69 & 91.35 \\
\tablemethod{\method{} with shared weights} & 20.17M & 84.48 & 87.08 & 88.35 & 90.74 & 88.98 & 89.71 & 92.81 & 92.31 & \underline{93.34} \\
\midrule
\tablegroup{11}{All layers, token-specific weights}
\tablemethod{\method{} without the graph} & 19.98M & 54.66 & 59.50 & 67.39 & 90.10 & 89.74 & 89.39 & 90.06 & 91.43 & 91.78 \\
\tablemethod{\ours{}} & 20.21M & \textbf{87.48} & 87.83 & \underline{89.54} & \textbf{93.04} & \textbf{92.04} & \textbf{92.09} & \textbf{94.10} & \textbf{93.59} & \textbf{94.13} \\
\bottomrule
\end{tabular}
\end{table}

\textbf{CoLA.} On CoLA with Mistral-7B, we reran \glot{}, its two wider variants and \method{} under the development-split protocol of Table~\ref{tab:app_h_glue} (three seeds; trainable parameters of the selected configurations with the task head; the selected configurations of \glot{} use concatenated jumping knowledge). \glot{} with 2.2 and 5.2 times the parameters of \method{} reaches 52.29 and 55.12, and \method{} reaches 62.57 (Table~\ref{tab:app_h_cola}).

\begin{table}[t]
\centering\small\setlength{\tabcolsep}{6pt}
\caption{\textbf{Wider \glot{} on CoLA with Mistral-7B.} Matthews correlation coefficient ($\times100$) $\uparrow$, mean of three seeds under the protocol of Table~\ref{tab:app_h_glue}; trainable parameters of the selected configurations, including the task head.}
\label{tab:app_h_cola}
\begin{tabular}{lcc}
\toprule
Method $\downarrow$ & Trainable parameters $\downarrow$ & MCC $\uparrow$ \\
\midrule
\tablemethod{\glot{}} & 14.37M & 53.29 \\
\tablemethod{\glot{}, width 1024} & 40.94M & 52.29 \\
\tablemethod{\glot{}, width 2048} & 96.55M & 55.12 \\
\midrule
\tablemethod{\ours{}} & 18.61M & 62.57 \\
\bottomrule
\end{tabular}
\end{table}

\section{Components of \method{}, Single-Layer Readouts and Input Formats}\label{app:added_components}
This appendix supports RQ2 and complements Table~\ref{tab:ablation}. Appendices~\ref{app:h_stages} and~\ref{app:h_layer} report controls on target-specific reviews on TinyLlama, LLaMA-3B and Mistral-7B, in the format of Appendix~\ref{app:yelp}, with further results on composed polarity and the aspect tasks; Appendix~\ref{app:h_formats} reports further input formats.

\subsection{The two stages of \method{}}\label{app:h_stages}
Two variants of \method{} are trained on target-specific reviews, on the same eight data seeds as \method{} (Table~\ref{tab:app_h_stages}). In \method{} with shared weights, one learned weight vector per head, shared by all tokens and inputs, replaces the token-specific attention weights, and the normalization, the compression, the values, the output projection, the residual gate, the graph network, the readout and the task head are kept; the query and key projections, whose role is to produce the attention weights, are removed (20.17M trainable parameters, compared with 20.21M for \method{} on Mistral-7B). \method{} without the graph keeps the token-specific layer attention and replaces the graph by the \adapool{} readout.

\begin{table}[t]
\centering\small\setlength{\tabcolsep}{6pt}
\caption{\textbf{The two stages of \method{} on target-specific reviews.} Test accuracy (\%) $\uparrow$ on the same eight data seeds. \method{} with shared weights replaces the token-specific layer weights by weights shared by all tokens and inputs and keeps the rest of \method{}; \method{} without the graph keeps the token-specific weights and replaces the graph by the \adapool{} readout.}
\label{tab:app_h_stages}
\begin{tabular}{llccc}
\toprule
Backbone & $K$ & \shortstack{\method{} with\\shared weights} & \shortstack{\method{} without\\the graph} & \ours{} \\
\midrule
\multirow{3}{*}{TinyLlama} & 3 & 84.48 & 54.66 & 87.48 \\
 & 5 & 87.08 & 59.50 & 87.83 \\
 & 7 & 88.35 & 67.39 & 89.54 \\
\midrule
\multirow{3}{*}{LLaMA-3B} & 3 & 90.74 & 90.10 & 93.04 \\
 & 5 & 88.98 & 89.74 & 92.04 \\
 & 7 & 89.71 & 89.39 & 92.09 \\
\midrule
\multirow{3}{*}{Mistral-7B} & 3 & 92.81 & 90.06 & 94.10 \\
 & 5 & 92.31 & 91.43 & 93.59 \\
 & 7 & 93.34 & 91.78 & 94.13 \\
\bottomrule
\end{tabular}
\end{table}

\method{} is higher than \method{} with shared weights in all nine settings, by 0.75 to 3.06 points. At accuracies of 84 to 94\%, these differences correspond to 6 to 28\% of the errors of \method{} with shared weights. Without the graph, accuracy is 2.16 to 4.04 points lower on LLaMA-3B and Mistral-7B, with the paired 95\% bootstrap interval above zero in all six settings; on TinyLlama the variant rises above random guessing on 1, 2 and 4 of its eight seeds at $K=3$, 5 and 7, whereas \method{} does on all eight; every mean is over all eight seeds. On this task, the graph stage therefore improves over an attention readout once per-token depth is available. Together with the gated layer mix + \adapool{}, which has shared weights and no graph, Tables~\ref{tab:app_h_controls} and~\ref{tab:app_h_stages} contain the four combinations of the two stages, each with its own selected configuration, and \method{} is the highest of the four in all nine settings. Token-specific weights therefore add a consistent improvement on the task in which tokens play different roles: in target-specific reviews, business names and opinion words place their weight on different layers (Figure~\ref{fig:tokens}).

\textbf{Composed polarity and the aspect tasks.} On composed polarity, the variant without the graph is evaluated on the held-out test split (Table~\ref{tab:app_h_nograph_polarity}). \method{} is higher in all eighteen settings, by 1.7 to 22.7 points on LLaMA-3B and Mistral-7B. On the aspect tasks of Table~\ref{tab:ablation} the variant is at the level of \method{} (aspect sentiment: 76.58 and 77.49 on BERT, 80.07 and 79.88 on Mistral-7B; aspect majority at $K=5$: 80.08 and 79.83 on BERT, 80.91 and 80.89 on Mistral-7B).

\begin{table}[t]
\centering\small\setlength{\tabcolsep}{6pt}
\caption{\textbf{\method{} without the graph on composed polarity.} Test accuracy (\%) $\uparrow$ with $u$ opinion units on the held-out test split; 16 seeds, eight for LLaMA-3B at $u=5$.}
\label{tab:app_h_nograph_polarity}
\begin{tabular}{l*{6}{c}}
\toprule
 & \multicolumn{3}{c}{\method{} without the graph} & \multicolumn{3}{c}{\ours{}} \\
\cmidrule(lr){2-4} \cmidrule(lr){5-7}
Backbone $\downarrow$ / $u$ $\rightarrow$ & 3 & 5 & 9 & 3 & 5 & 9 \\
\midrule
BERT & 91.2 & 88.4 & 82.2 & 94.8 & 92.8 & 85.3 \\
RoBERTa & 87.8 & 82.3 & 79.3 & 96.5 & 93.6 & 86.6 \\
SmolLM2 & 72.7 & 70.1 & 65.8 & 86.0 & 76.8 & 69.9 \\
TinyLlama & 98.2 & 92.7 & 83.5 & 98.5 & 98.6 & 95.7 \\
LLaMA-3B & 97.1 & 94.1 & 86.9 & 99.1 & 98.3 & 94.3 \\
Mistral-7B & 97.4 & 90.1 & 71.6 & 99.1 & 97.5 & 94.3 \\
\bottomrule
\end{tabular}
\end{table}

\subsection{Readouts on a selected layer and a transformer}\label{app:h_layer}
Three layers are shortlisted for each backbone and $K$ by a layer probe, and for each seed validation selects among them the layer on which \adapool{} or \glot{} is trained (Table~\ref{tab:app_h_controls}, one selected layer). \adapool{} on the selected layer is 2.1 to 9.0 points below \method{}. \glot{} on the selected layer is 0.7 to 1.3 points below \method{} on LLaMA-3B and Mistral-7B and 3.4 points below it on TinyLlama at $K=3$, and it is at the level of \method{} on TinyLlama at $K=5$ and $K=7$. These results agree with Figure~\ref{fig:layers}: the association is accessible at an intermediate layer, and a relational readout placed on that layer reaches 84 to 93\%. The readout on a selected layer obtains this accuracy through a search: a probe at every layer of the backbone shortlists three layers, the readout is trained on each of them for every seed, and the search is repeated for every backbone and $K$, because the informative layers differ (layers 15 to 18 of 22 on TinyLlama, 12 to 14 of 28 on LLaMA-3B and 14 to 17 of 32 on Mistral-7B). \method{} reaches the same level or a higher one without a probe and without a search over layers: it learns its weights over all layers during training. It is adaptive: every token selects its own depth during training, the weights concentrate on the layers that the probe identifies (Figure~\ref{fig:layers}), and business names and opinion words place their weight on different layers (Figure~\ref{fig:tokens}), which a single selected layer does not allow.

\textbf{Transformer.} We trained a two-layer transformer encoder with an attention readout over the frozen token states, on the final layer and on the validation-selected layer (widths 256 and 768, at the parameter scale of \glot{} and of \method{}: 2.70M and 17.52M trainable parameters on Mistral-7B including the input projection, the readout and the classifier, next to 1.28M for \glot{} and 20.21M for \method{}; validation selects among four candidates, two widths and two learning rates). (i) On the final layer the transformer remains at 49 to 59\% in all nine settings: the result of Table~\ref{tab:natural} is not specific to the cosine-threshold graph. (ii) On the validation-selected layer, \method{} is 0.81 to 1.74 points higher on LLaMA-3B and Mistral-7B; on TinyLlama the transformer is 1.1 points below \method{} at $K=3$, at its level at $K=5$ and 1.2 points below it at $K=7$. Like \glot{} on a selected layer, this row requires the probe and the search over layers, which \method{} does not use.

\textbf{Composed polarity.} On composed polarity with TinyLlama, whose probe peaks at layer 2 (Figure~\ref{fig:layers_probe}), we trained \glot{} and \adapool{} on an early layer, selected on validation among the three that the probe shortlists ($u=9$, held-out test split, eight seeds; Table~\ref{tab:app_h_layer_polarity}). \glot{} on the selected layer is 14.7 points above \glot{} on the final layer, and for \adapool{} the shortlisted early layers are below the final layer (55.1 and 68.0). \method{} is 12.1 points above \glot{} on the selected layer on the same seeds, with the paired interval above zero.

\begin{table}[t]
\centering\small\setlength{\tabcolsep}{6pt}
\caption{\textbf{Readouts on a selected layer for composed polarity with TinyLlama.} Test accuracy (\%) $\uparrow$ at $u=9$ on the held-out test split; eight seeds.}
\label{tab:app_h_layer_polarity}
\begin{tabular}{llc}
\toprule
Method $\downarrow$ & Layers read & Accuracy \\
\midrule
\tablemethod{\adapool{}} & Final layer & 68.0 \\
\tablemethod{\adapool{}} & Selected layer & 55.1 \\
\tablemethod{\glot{}} & Final layer & 69.3 \\
\tablemethod{\glot{}} & Selected layer & 84.0 \\
\midrule
\tablemethod{\ours{}} & All layers & 96.1 \\
\bottomrule
\end{tabular}
\end{table}

\subsection{Input formats}\label{app:h_formats}
We trained every method in three further formats of target-specific reviews at $K=3$ and $K=7$: the query after the reviews; a prompt that ends with ``Question: Is the overall opinion about $X$ positive or negative? Answer:''; and the query both before and after the reviews (Table~\ref{tab:app_h_formats}). The accuracy of the last token depends on the position of the query: with the query next to the position where it reads, it leaves random guessing and reaches 62.0 to 87.8\%. \method{} remains above it in every cell of the table: by 3.7 to 19.7 points with the query after the reviews and with the prompt, and by 21 to 28 points with the query both before and after the reviews. In the former two formats, \method{} is also above each of the nine other methods that we trained, at both values of $K$.

\begin{table}[t]
\centering\small\setlength{\tabcolsep}{6pt}
\caption{\textbf{Input formats of target-specific reviews.} Test accuracy (\%) $\uparrow$; eight data seeds, six for Mistral-7B with the prompt at $K=7$; the first three rows repeat Table~\ref{tab:app_yelp}.}
\label{tab:app_h_formats}
\begin{tabular}{llcccc}
\toprule
 & & \multicolumn{2}{c}{$K=3$} & \multicolumn{2}{c}{$K=7$} \\
\cmidrule(lr){3-4} \cmidrule(lr){5-6}
Format & Backbone & Last token & \ours{} & Last token & \ours{} \\
\midrule
\multirow{3}{*}{Query first} & TinyLlama & 50.68 & 87.48 & 49.93 & 89.54 \\
 & LLaMA-3B & 49.50 & 93.04 & 49.70 & 92.09 \\
 & Mistral-7B & 51.20 & 94.10 & 51.91 & 94.13 \\
\midrule
\multirow{3}{*}{Query after the reviews} & TinyLlama & 71.65 & 83.63 & 72.20 & 80.18 \\
 & LLaMA-3B & 68.63 & 88.36 & 71.46 & 89.50 \\
 & Mistral-7B & 83.45 & 91.45 & 84.84 & 92.40 \\
\midrule
\multirow{3}{*}{Prompt with answer slot} & TinyLlama & 68.61 & 82.69 & 68.55 & 85.84 \\
 & LLaMA-3B & 83.99 & 89.49 & 84.06 & 89.38 \\
 & Mistral-7B & 87.45 & 91.48 & 87.83 & 91.50 \\
\midrule
\multirow{3}{*}{Query before and after} & TinyLlama & 61.96 & 87.89 & 62.45 & 89.98 \\
 & LLaMA-3B & 66.95 & 93.15 & 71.79 & 92.81 \\
 & Mistral-7B & 72.80 & 94.73 & 71.23 & 93.96 \\
\bottomrule
\end{tabular}
\end{table}

\section{Evaluation Protocols}\label{app:added_protocols}
This appendix supports RQ1 and RQ3 and complements Tables~\ref{tab:controlled} and~\ref{tab:standard}. It reports the standard benchmarks with three training seeds and with a development split, an initialization of the layer mix on composed polarity, \sstagg{} with one batch size, and further initializations.

\subsection{MTEB with three training seeds}\label{app:h_mteb}
We repeated the final training of the selected configurations of Table~\ref{tab:standard} with three training seeds and with hard negatives off for every method (100{,}000 pairs, six epochs; Table~\ref{tab:app_h_mteb}). On BERT and TinyLlama, \method{} is first in every seed, and its differences with mean aggregation are 2.29 and 1.84 points. On Mistral-7B, the averages are 48.66 $\pm$ 0.15 for mean aggregation and 48.20 $\pm$ 0.35 for \method{}: mean aggregation is 0.46 points higher on this backbone. The average combines two effects that are consistent across the three backbones (Table~\ref{tab:app_h_mteb_family}): \method{} is higher on retrieval and on STS, and mean aggregation is higher on clustering, as Table~\ref{tab:mteb_family} shows for the single-seed runs of Appendix~\ref{app:mteb}.

\begin{table}[t]
\centering\small\setlength{\tabcolsep}{6pt}
\caption{\textbf{MTEB with three training seeds.} Average score $\uparrow$ ($\times100$) over the 44 evaluation categories of Table~\ref{tab:standard}, mean and standard deviation over three training seeds. The final training is identical for every method (100{,}000 pairs, six epochs, hard negatives off), and the six development tasks are excluded. The highest result in each column is shown in \textbf{bold} and the second highest is \underline{underlined}.}
\label{tab:app_h_mteb}
\begin{tabular}{l*{3}{c}}
\toprule
Method $\downarrow$ / Backbone $\rightarrow$ & BERT & TinyLlama & Mistral-7B \\
\midrule
\tablemethod{[CLS]/last token} & 37.89{\footnotesize$\pm$0.13} & 35.97{\footnotesize$\pm$0.06} & 39.63{\footnotesize$\pm$0.13} \\
\tablemethod{Max} & 39.58{\footnotesize$\pm$0.03} & 43.14{\footnotesize$\pm$0.08} & 43.15{\footnotesize$\pm$0.10} \\
\tablemethod{Mean} & 42.18{\footnotesize$\pm$0.05} & \underline{46.74}{\footnotesize$\pm$0.06} & \textbf{48.66}{\footnotesize$\pm$0.15} \\
\tablemethod{\glot{}} & \underline{43.24}{\footnotesize$\pm$0.16} & 45.22{\footnotesize$\pm$0.16} & 46.77{\footnotesize$\pm$0.51} \\
\midrule
\tablemethod{\ours{}} & \textbf{44.47}{\footnotesize$\pm$0.30} & \textbf{48.58}{\footnotesize$\pm$0.29} & \underline{48.20}{\footnotesize$\pm$0.35} \\
\bottomrule
\end{tabular}
\end{table}

\begin{table}[t]
\centering\small\setlength{\tabcolsep}{5pt}
\caption{\textbf{Mean aggregation and \method{} by task family.} Score $\uparrow$ ($\times100$), mean over the three training seeds of Table~\ref{tab:app_h_mteb}; the number of evaluation categories is given in parentheses.}
\label{tab:app_h_mteb_family}
\begin{tabular}{l*{6}{c}}
\toprule
 & \multicolumn{2}{c}{BERT} & \multicolumn{2}{c}{TinyLlama} & \multicolumn{2}{c}{Mistral-7B} \\
\cmidrule(lr){2-3} \cmidrule(lr){4-5} \cmidrule(lr){6-7}
Family (categories) & Mean & \ours{} & Mean & \ours{} & Mean & \ours{} \\
\midrule
Retrieval (8) & 26.42 & 34.95 & 32.04 & 39.98 & 36.44 & 40.53 \\
STS (9) & 55.98 & 60.62 & 58.03 & 63.08 & 59.55 & 62.92 \\
Reranking (3) & 50.09 & 50.63 & 52.97 & 54.52 & 54.00 & 54.30 \\
Summarization (1) & 30.51 & 29.07 & 30.09 & 30.78 & 27.11 & 29.50 \\
Classification (11) & 43.32 & 43.95 & 50.01 & 49.43 & 50.97 & 48.05 \\
Pair classification (2) & 67.16 & 66.97 & 64.21 & 62.25 & 65.06 & 61.15 \\
Clustering (10) & 34.91 & 33.31 & 41.05 & 38.74 & 43.38 & 38.72 \\
\midrule
All 44 & 42.18 & 44.47 & 46.74 & 48.58 & 48.66 & 48.20 \\
\bottomrule
\end{tabular}
\end{table}

\textbf{The search on BERT.} We reran the search of \method{} on BERT inside the space of the baselines (32 trials, 12 epochs, batch size $\{32,64,128\}$), retrained and scored it: its average over the 44 categories is 44.54 $\pm$ 0.10 with three training seeds, compared with 44.47 $\pm$ 0.30 for the configuration of Table~\ref{tab:standard}.

\subsection{GLUE and IMDB with a development split}\label{app:h_glue}
We reran GLUE and IMDB under one procedure for every method: a development split held out from the training data selects the configuration and the epoch, and the official validation split (the test split for IMDB) is scored once. Mean aggregation, \glot{} and \method{} are rerun on the six backbones with three seeds and one batch size, and the two graph methods have the same search of four configurations (learning rate $\times$ jumping knowledge); max aggregation, [CLS]/last token and \adapool{} are rerun in the same way on BERT, RoBERTa, SmolLM2, TinyLlama and LLaMA-3B (Table~\ref{tab:app_h_glue}). Among the methods of Table~\ref{tab:app_h_glue}, which covers six methods on these five backbones and mean aggregation, \glot{} and \method{} on Mistral-7B, \method{} has the highest average over the ten tasks on all six backbones: it is above \glot{} by 0.8 to 3.3 points on the average, and on 50 of the 60 task and backbone pairs. Table~\ref{tab:standard} gives the averages of all seven methods; there, \lmada{} is above \method{} on SmolLM2. \method{} is above \glot{} on all six backbones on CoLA (by 3.3 to 9.3 points), SST-2, MNLI (by 0.7 to 9.1), QNLI and IMDB. On RTE, MRPC and WNLI the methods are at or near the majority-class level (52.7\% accuracy, 81.2 F1 and 56.3\% accuracy; the methods reach 47.4 to 59.3, 78.7 to 82.4 and 38.5 to 55.4).

\begin{table}[t]
\centering\scriptsize\setlength{\tabcolsep}{3pt}
\caption{\textbf{GLUE and IMDB with a development split.} Task score $\uparrow$ ($\times100$; MCC for CoLA, Spearman correlation for STS-B, F1 for MRPC and QQP, accuracy otherwise) and its average over the ten tasks; mean of three seeds. Max aggregation, [CLS]/last token and \adapool{} are shown for five backbones. Within each backbone, the highest result in each column is shown in \textbf{bold} and the second highest is \underline{underlined}.}
\label{tab:app_h_glue}
\begin{tabular}{ll*{11}{c}}
\toprule
Backbone & Method & CoLA & SST-2 & STS-B & MRPC & QQP & MNLI & QNLI & RTE & WNLI & IMDB & Average \\
\midrule
\multirow{6}{*}{BERT} & Max & 35.47 & 83.72 & 78.87 & \underline{81.94} & 59.33 & 49.24 & 58.91 & 52.47 & \textbf{52.58} & 80.93 & 63.34 \\
 & [CLS]/last token & 39.61 & 86.16 & 73.09 & \textbf{81.96} & 53.68 & 51.37 & 58.34 & \textbf{58.60} & 46.01 & 85.84 & 63.47 \\
 & \adapool{} & 44.48 & \underline{89.56} & \underline{82.69} & 81.19 & 58.02 & \underline{53.12} & 61.08 & 51.74 & 44.60 & 91.31 & 65.78 \\
 & Mean & 39.13 & 85.21 & 79.47 & 81.75 & 54.17 & 51.90 & 60.80 & \underline{56.68} & 45.54 & 87.19 & 64.18 \\
 & \glot{} & \underline{45.99} & 88.26 & 82.68 & 81.91 & \underline{60.46} & 53.09 & \underline{61.36} & 53.91 & 45.07 & \underline{91.69} & \underline{66.44} \\
 & \ours{} & \textbf{50.12} & \textbf{90.21} & \textbf{84.03} & 80.19 & \textbf{62.38} & \textbf{54.68} & \textbf{61.98} & 54.03 & \underline{49.77} & \textbf{92.22} & \textbf{67.96} \\
\midrule
\multirow{6}{*}{RoBERTa} & Max & 37.02 & 82.57 & 76.40 & 81.49 & 55.32 & 48.82 & 58.74 & 51.26 & 49.77 & 81.14 & 62.25 \\
 & [CLS]/last token & 0.00 & 80.73 & 78.93 & 81.45 & 38.11 & 47.97 & 57.16 & 55.23 & \underline{52.58} & 86.43 & 57.86 \\
 & \adapool{} & 52.00 & \underline{92.05} & \underline{84.56} & \textbf{82.25} & 58.34 & 53.29 & 61.27 & \textbf{57.04} & 50.70 & 93.77 & 68.53 \\
 & Mean & 42.89 & 85.97 & 80.97 & 81.55 & 53.57 & 52.13 & 61.66 & 54.87 & \underline{52.58} & 89.69 & 65.59 \\
 & \glot{} & \underline{53.91} & 91.86 & \textbf{84.98} & 82.03 & \textbf{62.66} & \underline{56.17} & \underline{61.71} & \underline{56.44} & 50.23 & \underline{94.28} & \underline{69.43} \\
 & \ours{} & \textbf{57.19} & \textbf{92.16} & 84.08 & \underline{82.13} & \underline{62.42} & \textbf{56.83} & \textbf{61.97} & 55.35 & \textbf{55.40} & \textbf{94.51} & \textbf{70.20} \\
\midrule
\multirow{6}{*}{SmolLM2} & Max & 15.44 & 76.80 & 70.85 & 81.99 & 59.02 & 45.80 & 57.80 & 53.43 & 51.17 & 77.29 & 58.96 \\
 & [CLS]/last token & 23.40 & 83.98 & 70.58 & \textbf{82.40} & 58.63 & 48.55 & 56.92 & \textbf{55.11} & \textbf{53.99} & 85.19 & 61.88 \\
 & \adapool{} & 29.32 & 86.62 & \underline{76.86} & 81.94 & 59.05 & \underline{51.60} & \underline{60.02} & \textbf{55.11} & \textbf{53.99} & \underline{92.62} & \underline{64.71} \\
 & Mean & 21.06 & 82.72 & 74.69 & \underline{82.16} & 56.92 & 49.42 & 60.00 & 53.79 & \underline{52.58} & 88.72 & 62.21 \\
 & \glot{} & \underline{33.86} & \underline{87.77} & 75.57 & 81.75 & \textbf{61.12} & 51.23 & 59.51 & \underline{53.91} & 46.95 & 92.21 & 64.39 \\
 & \ours{} & \textbf{41.75} & \textbf{91.36} & \textbf{80.74} & 81.17 & \underline{60.85} & \textbf{54.40} & \textbf{61.32} & 52.47 & 42.72 & \textbf{93.86} & \textbf{66.06} \\
\midrule
\multirow{6}{*}{TinyLlama} & Max & 31.34 & 84.59 & 78.47 & 81.06 & 60.90 & 45.25 & 57.12 & 51.99 & \underline{48.83} & 87.21 & 62.68 \\
 & [CLS]/last token & 42.87 & 89.79 & 70.39 & 81.38 & \underline{63.24} & 51.58 & 56.87 & \textbf{58.48} & 38.50 & 90.10 & 64.32 \\
 & \adapool{} & 42.05 & \underline{91.67} & \underline{82.31} & 81.61 & 62.17 & \underline{52.69} & 58.69 & 53.67 & \textbf{49.77} & 95.03 & \underline{66.97} \\
 & Mean & 42.90 & 89.45 & 80.99 & 81.59 & 61.87 & 52.43 & \underline{59.37} & \underline{55.11} & \textbf{49.77} & 93.23 & 66.67 \\
 & \glot{} & \underline{43.62} & 91.36 & 81.73 & \textbf{82.18} & 60.59 & 52.49 & 59.35 & 51.50 & 46.48 & \underline{95.28} & 66.46 \\
 & \ours{} & \textbf{52.53} & \textbf{93.31} & \textbf{82.51} & \underline{81.73} & \textbf{63.76} & \textbf{57.12} & \textbf{62.22} & \underline{55.11} & 47.42 & \textbf{95.79} & \textbf{69.15} \\
\midrule
\multirow{6}{*}{LLaMA-3B} & Max & 35.19 & 86.74 & 76.74 & 81.44 & 61.11 & 45.82 & 58.26 & 53.79 & 47.42 & 90.24 & 63.68 \\
 & [CLS]/last token & 50.19 & 92.35 & 75.29 & 81.32 & 62.95 & 51.77 & 55.82 & \textbf{59.33} & 41.78 & 92.37 & 66.32 \\
 & \adapool{} & 33.62 & \underline{92.85} & \underline{82.20} & \underline{81.59} & 63.30 & \underline{53.51} & \underline{60.28} & 54.03 & \textbf{54.93} & 96.22 & 67.25 \\
 & Mean & 48.22 & 89.76 & 80.37 & 81.51 & \underline{63.32} & 51.44 & 59.73 & \underline{57.64} & \underline{49.30} & 94.36 & 67.56 \\
 & \glot{} & \underline{54.03} & 92.51 & 81.54 & 81.31 & 62.66 & 53.40 & 55.76 & 54.39 & 46.01 & \underline{96.38} & \underline{67.80} \\
 & \ours{} & \textbf{60.22} & \textbf{94.72} & \textbf{83.04} & \textbf{81.89} & \textbf{64.74} & \textbf{59.19} & \textbf{61.90} & \textbf{59.33} & 47.42 & \textbf{96.50} & \textbf{70.89} \\
\midrule
\multirow{3}{*}{Mistral-7B} & Mean & \underline{53.45} & 91.48 & 79.92 & 78.70 & \underline{62.90} & 51.24 & \underline{58.47} & \underline{51.99} & \underline{42.25} & 94.70 & 66.51 \\
 & \glot{} & 53.29 & \underline{93.04} & \underline{80.95} & \underline{79.07} & \underline{62.90} & \underline{51.82} & 57.70 & 47.41 & \textbf{50.70} & \underline{96.00} & \underline{67.29} \\
 & \ours{} & \textbf{62.57} & \textbf{96.41} & \textbf{81.52} & \textbf{81.61} & \textbf{65.73} & \textbf{60.94} & \textbf{61.51} & \textbf{58.72} & 39.91 & \textbf{96.71} & \textbf{70.56} \\
\bottomrule
\end{tabular}
\end{table}

\subsection{Initialization of the layer mix and \sstagg{} with one batch size}\label{app:h_sst2}
\textbf{Initialization of the layer mix on SmolLM2.} On composed polarity with SmolLM2 at $u=9$, \lmada{} is also trained with its weights initialized toward the upper layers and temperature 0.1, and it is evaluated on the held-out test split with 16 seeds (Table~\ref{tab:app_h_smollm_init}). \method{} is 3.7 points above the re-initialized layer mix, with the paired interval above zero.

\begin{table}[t]
\centering\small\setlength{\tabcolsep}{6pt}
\caption{\textbf{Initialization of the layer mix on SmolLM2.} Test accuracy (\%) $\uparrow$ on composed polarity at $u=9$, on the held-out test split; 16 seeds.}
\label{tab:app_h_smollm_init}
\begin{tabular}{llc}
\toprule
Method $\downarrow$ & Configuration & Accuracy \\
\midrule
\tablemethod{\adapool{}} & Final layer & 59.3 \\
\tablemethod{\lmada{}} & Default initialization & 57.9 \\
\tablemethod{\lmada{}} & Initialized toward the upper layers & 66.2 \\
\midrule
\tablemethod{\ours{}} & & 69.9 \\
\bottomrule
\end{tabular}
\end{table}

\textbf{\sstagg{}.} On LLaMA-3B and Mistral-7B, mean aggregation, \glot{} and \method{} are rerun with batch size 32 and 16, and the four remaining methods, which used these batch sizes, are repeated from Table~\ref{tab:app_sst2agg} (Table~\ref{tab:app_h_sst2}). At the common batch size, \method{} is above every method, and the paired interval is above zero in all twelve comparisons with \glot{} and mean aggregation.

\begin{table}[t]
\centering\small\setlength{\tabcolsep}{6pt}
\caption{\textbf{\sstagg{} at one batch size per backbone.} Test accuracy (\%) $\uparrow$ with $K$ sentences; 16 data draws. The highest result in each column is shown in \textbf{bold} and the second highest is \underline{underlined}.}
\label{tab:app_h_sst2}
\begin{tabular}{l*{6}{c}}
\toprule
 & \multicolumn{3}{c}{LLaMA-3B} & \multicolumn{3}{c}{Mistral-7B} \\
\cmidrule(lr){2-4} \cmidrule(lr){5-7}
Method $\downarrow$ / $K$ $\rightarrow$ & 3 & 5 & 9 & 3 & 5 & 9 \\
\midrule
\tablegroup{7}{Repeated from Table~\ref{tab:app_sst2agg}}
\tablemethod{Max} & 69.23 & 66.95 & 63.15 & 67.64 & 66.43 & 63.14 \\
\tablemethod{[CLS]/last token} & 70.81 & 67.00 & 64.64 & 68.14 & 64.94 & 62.04 \\
\tablemethod{\adapool{}} & 71.91 & 69.74 & 68.65 & 73.35 & 72.20 & 68.48 \\
\tablemethod{\lmada{}} & 73.89 & 70.81 & 68.83 & 74.19 & 70.89 & 70.24 \\
\midrule
\tablegroup{7}{Trained at the batch size of these rows}
\tablemethod{Mean} & \underline{74.93} & \underline{73.44} & \underline{72.89} & 74.14 & \underline{73.53} & \underline{71.85} \\
\tablemethod{\glot{}} & 73.70 & 70.91 & 69.06 & \underline{74.29} & 70.64 & 69.38 \\
\tablemethod{\ours{}} & \textbf{77.10} & \textbf{75.78} & \textbf{75.45} & \textbf{77.76} & \textbf{76.63} & \textbf{75.41} \\
\bottomrule
\end{tabular}
\end{table}

\subsection{Initialization and intervals that repeat the selection}\label{app:h_seeds}
\textbf{Initialization.} We trained \method{}, the gated layer mix + \adapool{} and \method{} with shared weights with two further initializations at $K=3$ and $K=7$ on TinyLlama, LLaMA-3B and Mistral-7B, with eight data seeds (Table~\ref{tab:app_h_init}). Across the three initializations the mean of \method{} moves by 0.2 to 1.4 points. In the 18 single cells (backbone, $K$ and initialization), \method{} is above the gated layer mix + \adapool{} in all 18, with the paired interval above zero in 18, and above \method{} with shared weights in all 18, with the interval above zero in 16. With the initializations and both $K$ pooled, \method{} is higher than \method{} with shared weights on the three backbones, and the paired 95\% bootstrap interval, which resamples the data seeds, is above zero on each.

\begin{table}[t]
\centering\small\setlength{\tabcolsep}{6pt}
\caption{\textbf{Three initializations on target-specific reviews.} Test accuracy (\%) $\uparrow$, mean over $K=3$ and $K=7$, the three initializations and the eight data seeds.}
\label{tab:app_h_init}
\begin{tabular}{lccc}
\toprule
Method $\downarrow$ / Backbone $\rightarrow$ & TinyLlama & LLaMA-3B & Mistral-7B \\
\midrule
\tablemethod{Gated layer mix + \adapool{}} & 58.45 & 88.28 & 91.23 \\
\tablemethod{\method{} with shared weights} & 84.42 & 90.24 & 92.78 \\
\midrule
\tablemethod{\ours{}} & 88.01 & 92.83 & 94.39 \\
\bottomrule
\end{tabular}
\end{table}

\textbf{Selection inside the bootstrap.} The paired intervals of Appendix~\ref{app:protocol_natural} condition on the selected configurations. Table~\ref{tab:app_h_selection} reports intervals that repeat the validation-based selection inside every resample, for both methods of each comparison and within the recorded candidates. No interval changes sign, and the six that now include zero are on the aspect tasks.

\begin{table}[t]
\centering\small\setlength{\tabcolsep}{6pt}
\caption{\textbf{Paired intervals with the selection repeated inside the bootstrap.} Number of paired 95\% intervals above zero among the 279 comparisons on TinyLlama, LLaMA-3B and Mistral-7B.}
\label{tab:app_h_selection}
\begin{tabular}{lccc}
\toprule
Task & Comparisons & \shortstack{Above zero,\\configurations fixed} & \shortstack{Of these, above zero\\with the selection repeated} \\
\midrule
Target-specific reviews & 81 & 81 & 81 \\
Aspect sentiment & 27 & 23 & 21 \\
Aspect majority & 81 & 57 & 53 \\
Kinship & 54 & 54 & 54 \\
Review counting & 36 & 36 & 36 \\
\midrule
All & 279 & 251 & 245 \\
\bottomrule
\end{tabular}
\end{table}

\section{End-to-End Cost}\label{app:h_cost}
We measured the end-to-end cost, which includes the forward pass of the backbone that every method needs, on Mistral-7B with batch size 32 and 128 tokens, with the backbone computed on the fly (Table~\ref{tab:app_h_cost}). Relative to \glot{}, inference with \method{} takes 3.8\% longer and a training step without cache 10\% longer; peak memory is 36\% higher at inference, and 28.3 GB next to 15.6 GB in training, because the states of all layers are held for the current batch. The factors of 4.6 in time and of about 10 in memory of Table~\ref{tab:app_cola} (61.2 ms and 13.4 ms; 4.15 GB and 0.42 GB) are those of the module on cached states, which are the relevant numbers when the states are precomputed; with the backbone in the measurement, the factors in training are 1.1 and 1.8. The computation and the memory increase linearly with the number of accessed layers $M$. A cache of all layers, as used for the MTEB training of Appendix~\ref{app:mteb}, is $M$ times as large as a cache of the final layer; it is optional, and every run on the tasks of Appendix~\ref{app:protocol_natural} computes the backbone on the fly. For retrieval use, the index stores one vector per document, of the same width for every method (256 in our MTEB protocol), and nothing is cached at inference.

\begin{table}[t]
\centering\small\setlength{\tabcolsep}{4pt}
\caption{\textbf{End-to-end cost on Mistral-7B.} Batch size 32, 128 tokens, backbone computed on the fly; one NVIDIA RTX 6000 Ada.}
\label{tab:app_h_cost}
\begin{tabular}{l*{6}{c}}
\toprule
Method $\downarrow$ & \shortstack{Backbone\\forward (ms)} & \shortstack{Module\\(ms)} & \shortstack{Inference,\\end to end (ms)} & \shortstack{Peak memory,\\inference (GB)} & \shortstack{Training\\step (ms)} & \shortstack{Peak memory,\\training (GB)} \\
\midrule
\tablemethod{Mean} & 539.8 & 0.4 & 549.6 & 15.3 & 1109 & 15.4 \\
\tablemethod{\glot{}} & 541.7 & 5.5 & 550.9 & 15.5 & 1133 & 15.6 \\
\midrule
\tablemethod{\ours{}} & 539.7 & 22.0 & 571.7 & 21.1 & 1243 & 28.3 \\
\bottomrule
\end{tabular}
\end{table}

On the smaller backbones (Table~\ref{tab:app_h_cost_small}), the module is a larger share of the cost: relative to \glot{}, inference with \method{} takes 13\% longer on TinyLlama and 10\% longer on BERT, a training step 39\% and 21\% longer, and peak memory in training is 9.9 GB and 3.0 GB, compared with 2.8 GB and 1.0 GB.

\begin{table}[t]
\centering\small\setlength{\tabcolsep}{5pt}
\caption{\textbf{End-to-end cost on TinyLlama and BERT.} Batch size and length as in Table~\ref{tab:app_h_cost}; one NVIDIA RTX 3090.}
\label{tab:app_h_cost_small}
\begin{tabular}{ll*{4}{c}}
\toprule
Backbone & Method & \shortstack{Inference,\\end to end (ms)} & \shortstack{Peak memory,\\inference (GB)} & \shortstack{Training\\step (ms)} & \shortstack{Peak memory,\\training (GB)} \\
\midrule
\multirow{2}{*}{TinyLlama} & \glot{} & 162.7 & 2.7 & 336 & 2.8 \\
 & \ours{} & 183.3 & 5.1 & 468 & 9.9 \\
\midrule
\multirow{2}{*}{BERT} & \glot{} & 64.4 & 0.7 & 164 & 1.0 \\
 & \ours{} & 70.6 & 1.4 & 198 & 3.0 \\
\bottomrule
\end{tabular}
\end{table}

\section{A Prompted Model}\label{app:h_prompted}
We sent the test sets of five tasks to the prompted model Jev 1.14 (served model \texttt{typesafe/jev-1.14-20261014}), zero-shot (66{,}845 calls). Each call contains the text of one test example and one typed question with a criterion for every answer (Table~\ref{tab:app_h_jev_questions}). We compare the model with \method{} trained on each task over a frozen Mistral-7B (Table~\ref{tab:app_h_jev}). \method{} is 13 to 46 points above the prompted model on kinship, 24 points above it on aspect sentiment, 7 to 15 points above it on review counting and 1.3 to 2.4 points above it on aspect majority, and the two are at the same level on target-specific reviews. On aspect sentiment, three quarters of the errors of the prompted model are on the neutral class: it assigns a polarity to 441 of the 607 aspects that a sentence mentions without an opinion. The comparison is between a trained aggregation and a zero-shot model and does not rank deployments: it shows that a frozen backbone with a trained aggregation is at the level of the prompted model or above it on these tasks.

\begin{table}[t]
\centering\small\setlength{\tabcolsep}{6pt}
\caption{\textbf{A prompted model and \method{} on five tasks.} Accuracy (\%) $\uparrow$ on the test sets. Jev 1.14 is prompted zero-shot; \method{} is trained on each task over a frozen Mistral-7B (Tables~\ref{tab:app_yelp} to~\ref{tab:app_count}).}
\label{tab:app_h_jev}
\begin{tabular}{lcc}
\toprule
Task & Jev 1.14, zero-shot & \ours{}, frozen Mistral-7B \\
\midrule
Kinship (two, three and four hops) & 85.6 / 60.5 / 50.3 & 99.0 / 96.3 / 96.8 \\
Aspect sentiment & 56.0 & 79.9 \\
Review counting ($K=5,9$) & 48.1 / 39.7 & 62.9 / 46.4 \\
Aspect majority ($K=1,3,5$) & 85.4 / 79.6 / 78.5 & 87.0 / 80.8 / 80.9 \\
Target-specific reviews ($K=3,5,7$) & 94.4 / 93.9 / 93.3 & 94.1 / 93.6 / 94.1 \\
\bottomrule
\end{tabular}
\end{table}

\begin{table}[t]
\centering\small\setlength{\tabcolsep}{5pt}
\caption{\textbf{Questions and criteria sent to the prompted model.} $X$ is the queried business or aspect, and $A$ and $B$ are the two queried names of a story; each call contains the text of one test example, the question and one criterion per answer.}
\label{tab:app_h_jev_questions}
\begin{tabular}{@{}>{\raggedright\arraybackslash}p{.15\linewidth}>{\raggedright\arraybackslash}p{.41\linewidth}>{\raggedright\arraybackslash}p{\dimexpr.44\linewidth-4\tabcolsep\relax}@{}}
\toprule
Task & Question & Criteria \\
\midrule
Target-specific reviews & The text contains reviews of several businesses. Considering only the reviews of $X$, is the overall opinion about $X$ positive or negative? & More of the reviews about $X$ are positive than negative.\newline More of the reviews about $X$ are negative than positive. \\
\midrule
Aspect majority & These are restaurant review sentences, each mentioning one or more aspects (food, service, price, ambience, \ldots). Across all aspects mentioned, are more aspects described positively or negatively? & More aspects are described positively than negatively.\newline More aspects are described negatively than positively. \\
\midrule
Aspect sentiment & What is the sentiment expressed toward the aspect '$X$' in the sentence? & The sentence is positive about $X$.\newline The sentence is negative about $X$.\newline The sentence mentions $X$ without a positive or negative opinion. \\
\midrule
Kinship & Based only on the family relations stated or implied in the story, what is $B$ to $A$? Choose the relation such that '$B$ is $A$'s $\langle$relation$\rangle$'. & $B$ is $A$'s $r$.\ \ (one criterion for each relation $r$: aunt, brother, daughter, daughter-in-law, father, father-in-law, granddaughter, grandfather, grandmother, grandson, mother, mother-in-law, nephew, niece, sister, son, son-in-law, uncle) \\
\midrule
Review counting & The text is a sequence of short restaurant reviews. How many of these reviews express a positive opinion? & Exactly $i$ of the reviews are positive.\ \ (one criterion for each $i$ from zero to $K$) \\
\bottomrule
\end{tabular}
\end{table}

\end{document}